\documentclass[11pt]{article}

\usepackage[margin=1in]{geometry}
\usepackage[T1]{fontenc}
\usepackage{lmodern}
\usepackage{amsmath,amssymb,amsthm,mathtools}
\usepackage{enumitem}
\usepackage{bm}
\usepackage{booktabs,tabularx,graphicx,tikz}
\usepackage{placeins,needspace,pdflscape}
\usepackage[font=small,labelfont=bf,labelsep=period]{caption}
\usepackage{float}
\floatstyle{ruled}
\newfloat{algorithm}{tbp}{loa}
\floatname{algorithm}{Algorithm}
\usepackage{microtype}
\usepackage{xcolor}
\usepackage{xurl}
\usepackage[round,authoryear]{natbib}

\usepackage[hyperfootnotes=false]{hyperref}
\usepackage{aliascnt}
\usepackage[nameinlink,capitalize,noabbrev]{cleveref}

\hypersetup{
  pdftitle={Learning Robust Allocations from Incomplete Payoff Matrices},
  pdfauthor={Li Chen and Zhongyuan Lyu},
  pdfsubject={Decision-aware learning from incomplete low-rank payoff matrices},
  pdfkeywords={robust allocation, matrix completion, low-rank estimation, decision-focused learning, data-driven decision making},
  colorlinks=true,
  linkcolor=blue!55!black,
  citecolor=blue!55!black,
  urlcolor=blue!55!black
}
\setlist{leftmargin=0.25in}

\allowdisplaybreaks
\newtheorem{theorem}{Theorem}[section]
\newaliascnt{proposition}{theorem}
\newtheorem{proposition}[proposition]{Proposition}
\aliascntresetthe{proposition}
\newaliascnt{corollary}{theorem}
\newtheorem{corollary}[corollary]{Corollary}
\aliascntresetthe{corollary}
\newaliascnt{lemma}{theorem}
\newtheorem{lemma}[lemma]{Lemma}
\aliascntresetthe{lemma}
\theoremstyle{definition}
\newaliascnt{definition}{theorem}
\newtheorem{definition}[definition]{Definition}
\aliascntresetthe{definition}
\newaliascnt{assumption}{theorem}
\newtheorem{assumption}[assumption]{Assumption}
\aliascntresetthe{assumption}
\newaliascnt{example}{theorem}
\newtheorem{example}[example]{Example}
\aliascntresetthe{example}
\theoremstyle{remark}
\newaliascnt{remark}{theorem}
\newtheorem{remark}[remark]{Remark}
\aliascntresetthe{remark}

\crefname{theorem}{Theorem}{Theorems}
\Crefname{theorem}{Theorem}{Theorems}
\crefname{proposition}{Proposition}{Propositions}
\Crefname{proposition}{Proposition}{Propositions}
\crefname{corollary}{Corollary}{Corollaries}
\Crefname{corollary}{Corollary}{Corollaries}
\crefname{lemma}{Lemma}{Lemmas}
\Crefname{lemma}{Lemma}{Lemmas}
\crefname{definition}{Definition}{Definitions}
\Crefname{definition}{Definition}{Definitions}
\crefname{remark}{Remark}{Remarks}
\Crefname{remark}{Remark}{Remarks}
\crefname{assumption}{Assumption}{Assumptions}
\Crefname{assumption}{Assumption}{Assumptions}
\crefname{example}{Example}{Examples}
\Crefname{example}{Example}{Examples}
\crefname{algorithm}{Algorithm}{Algorithms}
\Crefname{algorithm}{Algorithm}{Algorithms}

\DeclareMathOperator*{\argmin}{arg\,min}
\DeclareMathOperator*{\argmax}{arg\,max}

\newcommand{\R}{\mathbb R}
\newcommand{\E}{\mathbb E}
\newcommand{\Pp}{\mathbb P}
\newcommand{\KL}{\operatorname{KL}}
\newcommand{\TV}{\operatorname{TV}}
\newcommand{\ind}{\mathsf 1}
\newcommand{\Reg}{\operatorname{Reg}}

\title{Learning Robust Allocations from\\Incomplete Payoff Matrices}
\author{Li Chen\thanks{Email: \href{mailto:li.chen@sydney.edu.au}{\texttt{li.chen@sydney.edu.au}}.}%
        \enspace and\enspace Zhongyuan Lyu\thanks{Email: \href{mailto:zhongyuan.lyu@sydney.edu.au}{\texttt{zhongyuan.lyu@sydney.edu.au}}.}\\[4pt]
        \normalsize\textit{The University of Sydney Business School}}
\date{}
\begin{document}
\maketitle
\begingroup
  \renewcommand{\thefootnote}{}
  \footnotetext{Author names are sorted alphabetically.}
\endgroup
\vspace{-1.2em}

\begin{abstract}
Organizations allocate resources among actions before knowing the scenario
that determines their payoffs. A robust allocation maximizes the worst-case
expected payoff over an ambiguity set of scenario distributions. We study
how to learn such an allocation from incomplete and noisy observations of
the action--scenario payoff matrix. Our procedure learns a common action
subspace to pool evaluations across actions. To select the projection rank, we compare payoff estimates across different projection ranks, including the unprojected estimate, using thresholds calibrated by resampling. Our finite-sample regret bound matches the unprojected bound up to a universal constant and can improve when a low-dimensional action subspace can be estimated accurately. The ambiguity set enters through two complexity measures, which we
bound for common classes. The procedure is minimax optimal up to logarithmic factors for a class of low-rank allocation problems with ambiguity sets generated by uniform distributions over disjoint scenario clusters.  Regret can vanish even when evaluations are too sparse to consistently recover the payoff matrix and  evaluations of the relevant scenarios alone are insufficient to learn a robust allocation. In synthetic experiments, our procedure
generally outperforms the unprojected estimator, with the largest gains when
each action has few relevant evaluations but the action subspace can be
estimated accurately.
\end{abstract}


\section{Introduction}
\label{sec:intro}

Many organizations allocate resources among several actions before knowing which scenario will occur. Examples include distributing workloads among service providers, allocating land among crop varieties, and assigning staffing configurations across sites. In these settings, the payoff of each action depends on the realized scenario, and the distribution over future scenarios is uncertain. To hedge against this uncertainty, a \emph{robust allocation} maximizes the worst-case expected payoff over a set of candidate scenario distributions \citep{bental2013uncertain}. In practice, payoffs may be only partially observed, with evaluations available for a limited number of action--scenario pairs \citep{polo2024tiny,jarquin2020sparse}.

\begin{figure}[t]
  \centering
  \includegraphics[width=\linewidth]{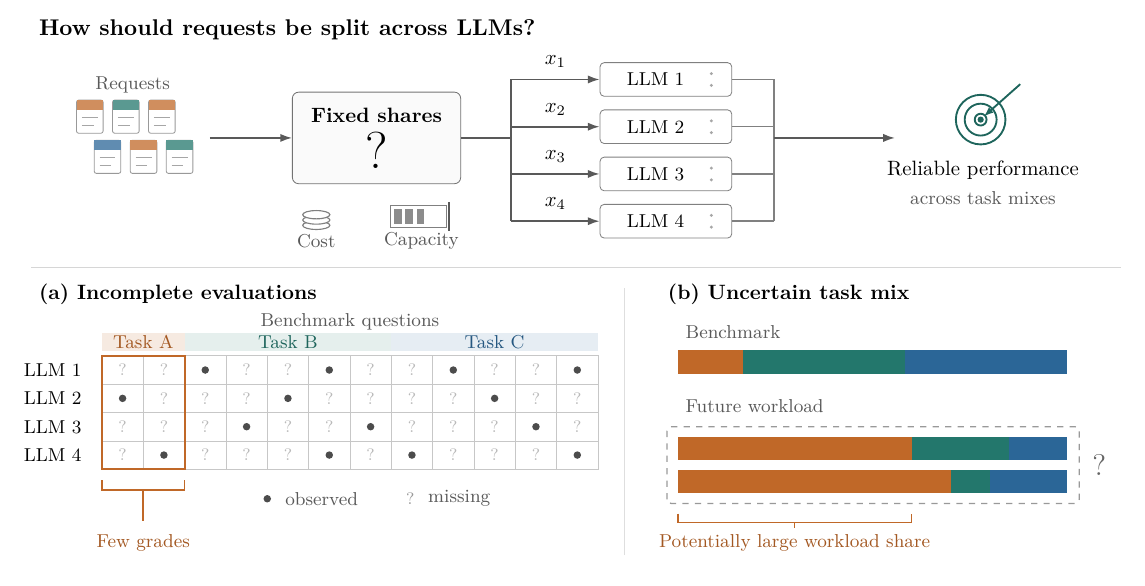}
  \caption{Traffic allocation among LLMs with incomplete
  evaluations and an uncertain task mix. LLM shares are chosen in
  advance, accounting for costs and capacity limits, and requests are
  assigned independently of their content. The allocation should perform
  well across plausible task mixtures. A task with few benchmark
  questions may account for a large share of future requests.}
  \label{fig:motivating-llm-allocation}
\end{figure}

A motivating application is traffic allocation among large language models
(LLMs) \citep{ding2024hybrid,ong2025routellm,tsiourvas2025causal,
guo2026congestion}. An organization serves incoming requests using multiple
LLMs. Before a planning period, it determines the share of requests assigned
to each LLM, subject to cost and capacity constraints, and randomly routes
requests according to these shares. The allocation is based on benchmark
evaluations, each of which grades an LLM's response to a question.
LLMs correspond to actions, questions to scenarios, and the task mix
determines the scenario distribution. Two features complicate the allocation
problem (Figure~\ref{fig:motivating-llm-allocation}). First, evaluating every
LLM on every question is costly, leaving many grades unobserved. Second,
the future task mix is uncertain and may differ from that in the benchmark.
A task category with few benchmark questions may account for a large share
of future requests. Thus, the worst-case performance of an allocation may
depend heavily on scenarios for which few evaluations are available.

Crop variety allocation and staffing configuration also share these two features. A seed company
allocates planting acreage across crop varieties based on field trials in
which each variety is evaluated at only a subset of locations and seasons
\citep{smith2001variety,jarquin2020sparse}. Climate projections may disagree
on the frequency of hot and dry seasons, which are underrepresented in
historical trials. A service operator allocates staffing configurations
across sites based on simulations of historical demand scenarios. Evaluating
every configuration under every scenario is costly \citep{atlason2004staffing},
and the frequency of each demand regime may change over time
\citep{liao2013distributionally}. In both applications, scenarios with limited
evaluations may receive substantial weight in the worst-case distribution.
The seed company may seek protection against a set of climate projections,
while the service operator may guard against bounded shifts in demand
regime frequencies.

Motivated by these applications, we study how to learn a robust
allocation from an incomplete payoff matrix. Its entries are the expected
payoffs of actions (rows) under scenarios (columns). We observe noisy
evaluations for a randomly sampled subset of entries. We assume that a set of candidate scenario
distributions, called the \emph{ambiguity set}, is given. An allocation
specifies the share of resources assigned to each action, subject to
application-specific constraints. Its \emph{robust value} is the worst-case
expected payoff over the ambiguity set, accounting for allocation costs
\citep{bental2013uncertain}. We measure allocation quality by \emph{regret}:
the difference between the optimal robust value under full knowledge of
the payoff matrix and the robust value of the learned allocation.

A natural approach is to estimate the payoff matrix and then solve the
allocation problem using the estimated payoffs. When payoffs are governed
by a small number of common factors, the matrix admits a low-rank structure
that can be exploited for estimation
\citep{candes2009exact,mazumder2010spectral,koltchinskii2011nuclear,
fang2018maxnorm,chen2020noisy}. However, recovering the entire matrix
can be difficult when most scenarios have few observations.
From a decision-making perspective, full matrix recovery is unnecessary.
The robust value of an allocation depends only on the expected payoff
of each action under the distributions in the ambiguity set.
Accurate estimation of these expected payoffs is sufficient to achieve
small regret, as suggested by the predict-then-optimize framework
\citep{honguyen2022risk}. One could therefore estimate the expected
payoffs directly by averaging the observed payoffs of each action.
However, a distribution in the ambiguity set may assign substantial probability to
a small subset of scenarios, leaving few relevant observations for
each action. Neither matrix completion nor direct averaging may then
provide accurate estimates. This raises the following question:

\begin{center}
\textbf{(Q)}\quad
\emph{Can allocation regret vanish when payoff evaluations are
insufficient for both matrix recovery and direct estimation of
expected payoffs?}
\end{center}

Our key insight is that, when scenarios greatly outnumber actions,
learning the common \emph{action subspace} can be much easier than
recovering the entire payoff matrix \citep{cai2021subspace}.
Under the low-rank structure, the payoff vectors of all scenarios
lie in this subspace, which can be estimated by pooling observations
across scenarios. The estimated subspace allows us to use observations
of other actions to improve the expected payoff estimate of a given
action. In the LLM example, evaluations across benchmark questions
reveal relationships among the performances of different LLMs.
These relationships help us estimate each model's performance on sparsely evaluated tasks.
However, projection onto an inaccurate subspace may introduce
estimation bias. Our procedure therefore compares candidate projected
payoff maps to determine how much to rely on the estimated subspace.

Our contributions are as follows.
\begin{enumerate}
\item \emph{A decision-aware adaptive estimator.} We estimate the payoff map by cross-fitted projection onto an estimated action subspace. To choose the projection rank, we compare candidate payoff maps across different ranks (including the unprojected estimate) in the worst-case error over the ambiguity set, with noise radii calibrated from the data by a paired half-sample bootstrap (\cref{sec:method}).

\item \emph{Regret guarantees.} We establish a finite-sample oracle inequality showing that our selection rule attains the best trade-off between projection bias and sampling error up to a universal constant (\cref{thm:pathwise-oracle}). Under the low-rank model, the regret is bounded by the minimum of the unprojected and projection-based bounds. Projection can reduce the sampling error by a factor up to the square root of the ratio between the number of actions and the rank of the payoff matrix (\cref{thm:adaptive-projected}).

\item \emph{{Minimax optimality and separation from matrix recovery.}}
For a class of low-rank allocation problems with uniform profiles on disjoint scenario clusters, we establish a minimax regret lower bound, and show our procedure attains this rate up to logarithmic factors (\cref{thm:joint-minimax,cor:joint-minimax-match}). The rate reflects
two sources of statistical information: observations used to estimate
cluster-level payoffs and observations used to learn the action
subspace. We further identify sparse regimes in which allocation
regret vanishes despite the impossibility of consistent matrix
recovery. In these regimes, when the ambiguity set is supported on at
most the order of $n$ scenarios, where $n$ is the number of actions,
neither the observations on these scenarios nor those on the remaining
scenarios alone suffice to achieve vanishing regret. These results answer
\textbf{(Q)} affirmatively and establish the statistical benefit of
combining observations across scenarios
(\cref{thm:decision-separation-main}).

\item \emph{The role of the ambiguity set.} We identify two complexity measures of the ambiguity set that govern the sampling error in the regret bound. We characterize these measures for convex hulls of finitely many scenario distributions and for Kullback--Leibler and Pearson neighborhoods of cluster mixtures (\cref{sec:ambiguity-library}). { When uncertainty is restricted to cluster probabilities, averaging within clusters reduces estimation error even when the divergence radius is fixed.} For Pearson neighborhoods, our bounds further characterize how a fixed budget of benchmark questions should be allocated across tasks when their future proportions are uncertain.

\item \emph{Numerical experiments.}
Using synthetic payoff matrices for which regret can be computed
exactly (\cref{sec:synthetic}), we examine the contribution of each
component of our method and compare its performance with unprojected
estimates, sample means, and matrix completion. The ablation studies
generally support the use of diagonal deletion in the Gram matrix,
bootstrap calibration of the noise radii, and adaptive projection rank
selection. Projection yields the largest gains when each action has
few observations per cluster but the shared action subspace can be
estimated accurately. As the number of scenarios increases,
allocation quality approaches that of the known-subspace estimator,
with diminishing gains. The experiments also identify settings
in which other estimators remain competitive.

\end{enumerate}

\subsection{Related literature}
\label{subsec:introduction-literature}

\Needspace{3\baselineskip}
\noindent\textbf{Low-rank matrix completion.}
Matrix completion seeks to recover an unknown matrix from partial
observations, with guarantees for factorization
\citep{hastie2015matrix}, leverage-aware sampling
\citep{chen2014coherent}, convex recovery
\citep{chen2015incoherence}, and convex methods under noise
\citep{koltchinskii2011nuclear,klopp2014noisy,chen2020noisy}.
Entry-specific results address nonuniform sampling and, in special
models, arbitrary observation patterns
\citep{xi2024entryspecific,chen2025networkflows}.
\citet{chernozhukov2023lowrank} study inference for linear combinations
of the entries and show that dense averages can be estimated in settings
where entrywise consistency cannot be guaranteed.
For matrix linear forms, \citet{xia2021linearforms} obtain
asymptotically normal estimates through debiasing and projection,
starting from an entrywise-consistent matrix estimate. We control
payoff averages uniformly over an ambiguity set without requiring
such an initial estimate.

Our subspace construction builds on \citet{cai2021subspace}, who
establish spectral and rowwise guarantees for diagonal-deleted PCA
of unbalanced incomplete matrices, including regimes where the
subspace is estimable but the matrix is not, and
\citet{kim2020recommendation}, who study column-space recovery
under a fixed budget per column. \citet{zhang2026onesided} recover the row space of a tall matrix with too few observations per row for matrix completion. We use HeteroPCA to reconstruct
the signal Gram diagonal \citep{zhang2022hetero} and apply the
rowwise results of \citet{yan2024hetero}, estimating the reconstruction
rank within each fold. { We connect subspace estimation to allocation regret through cross-fitted
projection and uniform error bounds over the ambiguity set. Our
{projection rank selection} rule builds on Lepski-type pairwise comparison methods
\citep{lepski1991adaptive,goldenshluger2011bandwidth,lehericy2018state}, while
allowing for projection bias that need not decrease monotonically with
{the projection rank}.}

\Needspace{3\baselineskip}
\noindent\textbf{Decision-focused learning.}
Decision-focused learning aligns estimation with downstream decision
quality \citep{sadana2025survey,liu2026decisionfocused}.
Related prescriptive methods develop decision-aware losses,
generalization bounds, distribution estimates, and misspecification
analyses
\citep{ban2019bignewsvendor,bertsimas2020predictive,elmachtoub2022smart,elbalghiti2023generalization,qi2026integrated,elmachtoub2025misspecification}.
\citet{gupta2021smalldata} study small-data, large-scale linear
optimization, in which each uncertain coefficient has few noisy
observations, and \citet{gupta2024debiasing} debias in-sample policy
performance in this regime. \citet{gupta2022pooling} pool data across many
stochastic optimization problems. { In our setting, we observe noisy evaluations for a subset of entries in a payoff matrix, and the
ambiguity set determines which payoff averages must be estimated to compare
feasible allocations. The
resulting worst-case objective is related to robust randomized assortment and
pricing \citep{wang2024randomized,guan2026randomized}, to distributionally
robust selection of the best alternative \citep{fan2020robustselection}, and to
learning under the worst-case mixture of known groups
\citep{mohri2019agnostic,sagawa2020group}. We take the ambiguity set as given, complementing work on constructing or calibrating uncertainty sets from data \citep{bertsimas2018datadriven,hong2021learning}. We draw on KL support
duality and the variance interpretation of Pearson divergence
\citep{hu2012kl,kocuk2021,duchi2016variance} to obtain uniform error bounds over
structured ambiguity sets.}

\Needspace{3\baselineskip}
\noindent\textbf{Low-rank estimation for downstream decisions.}
Incomplete evaluations arise in multiagent learning
\citep{rowland2019multiagent,du2021alpharank}.
Low-rank structure also supports bandit learning
\citep{bayati2026coldstart,duan2026online}, contextual-bandit policy
evaluation and selection \citep{jedra2024lowrank}, and offline
policy evaluation \citep{xi2023offline}. { In contrast, we consider passive Bernoulli sampling of an action-by-scenario
payoff matrix and choose a single allocation across scenarios. By pooling
across both actions and scenarios, our procedure targets the payoff averages
indexed by the ambiguity set directly, enabling vanishing allocation regret in
sparse regimes where consistent recovery of the payoff matrix is impossible.}

\Needspace{3\baselineskip}
\noindent\textbf{Evaluation and routing of LLMs.}
Empirical studies identify low-dimensional structure in LLM
benchmark performance. Item-response models predict benchmark
scores from a small sample of evaluated questions
\citep{polo2024tiny,kipnis2025metabench}, while latent capabilities
explain performance across benchmarks
\citep{ruan2024observational}. Routing and cascading methods select
models using request features or intermediate answers
\citep{ding2024hybrid,ong2025routellm,chen2024frugalgpt};
\citet{hu2024routerbench} benchmark these methods, and
\citet{moslem2026dynamic} survey them. \citet{dann2025mixtures} route each
request when the mixture of source domains is unknown.
\citet{khosravi2026budgeted} certify when a budgeted assignment of LLMs to
workloads remains optimal under uncertain evaluations. We learn fixed traffic shares
from an incomplete matrix of benchmark grades, controlling payoff-estimation error uniformly
over the task mixes in the ambiguity set.

\paragraph{Notation.}
Bold letters denote vectors and matrices. Write \([N]:=\{1,\ldots,N\}\)
and let \(\Delta_N:=\{\boldsymbol v\in\mathbb R_+^N:\mathbf1_N^\top\boldsymbol v=1\}\)
denote the probability simplex. The norms
\(\|\cdot\|_{\max}\), \(\|\cdot\|_F\), and
\(\|\cdot\|_{\rm op}\) are the largest absolute entry, the Frobenius norm,
and the operator norm; \(\|\mathbf H\|_{2,\infty}\) is the largest
Euclidean norm of a row of \(\mathbf H\); and \(\boldsymbol e_i\) is a
coordinate vector.
Column restrictions are \(\mathbf H_{\cdot,I}\) and \(\boldsymbol q_I\),
and \(\operatorname{offdiag}\) deletes the diagonal of a square matrix.
For a symmetric matrix $\mathbf N\in\R^{n\times n}$ and an integer
$1\le r\le n$, let $\mathcal H_{r}(\mathbf N)$
retain its $r$ largest eigenvalues and their
eigenvectors, with ties broken by a fixed rule.
The operator $\operatorname{diag}$ keeps the diagonal of a square
matrix and sets its off-diagonal entries to zero.
For integers \(N'\le N\), \(\mathbb O_{N,N'}:=\{\mathbf H\in\R^{N\times N'}:
\mathbf H^\top\mathbf H=\mathbf I_{N'}\}\) is the set of matrices with
orthonormal columns.
Universal constants \(C,c>0\) may change between
displays, and \([z]_+:=\max\{z,0\}\). The symbols
\(\lesssim,\gtrsim,\asymp\) compare nonnegative quantities up to constant
factors. The notation \(\widetilde O\) suppresses constants and
polylogarithmic factors in the stated dimensions and confidence
parameters.

\paragraph{Organization.}
\Cref{sec:problem} formulates the robust allocation problem and
the observation model, and illustrates them with three applications.
\Cref{sec:method} develops the adaptive
estimation procedure. \Cref{sec:general-results} establishes
regret guarantees, specializes them to structured
ambiguity sets, and analyzes minimax optimality and the separation
between decision learning and matrix recovery.
\Cref{sec:synthetic} evaluates the method through
a synthetic study, and \cref{sec:conclusion} concludes.
The appendices provide proofs and additional results.

\section{Robust allocation from incomplete payoff matrices}
\label{sec:problem}

In this section, we formulate the robust allocation problem and
describe the incomplete, noisy payoff evaluations available for
learning. We specify the low-rank structure of the unknown payoff
matrix $\mathbf M$ and  identify the payoff error measure that controls the
regret of an allocation.  We then specialize the model to three applications.

\subsection{The robust allocation problem}

We represent the \emph{payoffs} of \(n\) actions across \(m\) scenarios by a matrix \(\mathbf M\in\mathbb R^{n\times m}\), with \(M_{ij}\) denoting the expected payoff of action \(i\) under scenario \(j\). Before the scenario is realized, we choose an allocation \(\boldsymbol x\in\mathcal X\subseteq\Delta_n\), where \(x_i\) is the fraction of the resource assigned to action \(i\).

We describe uncertainty about the scenario distribution through an ambiguity set \(\Pi\subseteq\Delta_m\), where each \emph{profile} \(\boldsymbol q\in\Pi\) assigns probability \(q_j\) to scenario \(j\). Under profile \(\boldsymbol q\), allocation \(\boldsymbol x\) yields an expected payoff of \(\boldsymbol x^\top\mathbf M\boldsymbol q\), to which we add a known function \(h(\boldsymbol x,\boldsymbol q)\) accounting for costs or other components that require no estimation. We assume that both \(\mathcal X\) and \(\Pi\) are nonempty, compact, and convex, and that \(h\) is continuous, concave in \(\boldsymbol x\), and convex in \(\boldsymbol q\). For a payoff matrix \(\mathbf H\), we define the robust value of an allocation as its worst-case expected payoff:
\begin{align*}
    V_{\mathbf H}(\boldsymbol x):=\inf_{\boldsymbol q\in\Pi}
\left\{\boldsymbol x^\top\mathbf H\boldsymbol q
+h(\boldsymbol x,\boldsymbol q)\right\},
\end{align*}
and measure the regret of a chosen allocation by its loss in robust value relative to an optimal allocation under the true matrix \(\mathbf M\):
\begin{align*}
\operatorname{Reg}_{\mathbf M}(\widehat{\boldsymbol x})
:=\sup_{\boldsymbol x\in\mathcal X}V_{\mathbf M}(\boldsymbol x)
-V_{\mathbf M}(\widehat{\boldsymbol x}).
\end{align*}
The objective depends on the unknown matrix \(\mathbf M\) only through the payoff map \(\mathcal T(\boldsymbol q):=\mathbf M\boldsymbol q\) restricted to \(\Pi\),  whose \(i\)th coordinate is the expected payoff of action \(i\) under profile \(\boldsymbol q\).  The structure of \(\Pi\) determines the difficulty of estimating this map, as it determines which weighted averages of the payoffs we need to learn. For example, if \(\Pi\) contains only the uniform profile, it suffices to estimate  the row means \(m^{-1}\sum_{j=1}^m M_{ij}\), which can be substantially easier than estimating the individual payoffs \(M_{ij}\).

\subsection{{Observation model and low-rank structure}}
\label{sec:profile-compression}
We formalize the allocation problem in terms of the unknown matrix \(\mathbf M\), where we observe only noisy evaluations
of a random subset of its entries. In particular, we record them in a
data matrix \(\mathbf X:=(X_{ij})\in\mathbb{R}^{n\times m}\) with
\begin{equation}
X_{ij}:=\omega_{ij}Y_{ij},\qquad
Y_{ij}=M_{ij}+\varepsilon_{ij},\qquad \omega_{ij}\stackrel{\rm ind}{\sim}\operatorname{Bernoulli}(p), \qquad p\in(0,1].
\label{eq:observation-model}
\end{equation}
We  denote  the observation mask matrix by  \(\boldsymbol\Omega:=(\omega_{ij})\in\{0,1\}^{n\times m}\), where \(\omega_{ij}=1\) means that action \(i\) is evaluated under
scenario \(j\). The sampling scheme in \eqref{eq:observation-model} is standard in noisy matrix
completion \citep{candes2010matrix,chen2020noisy}, with entries
missing completely at random (MCAR)
\citep{rubin1976inference,little2019statistical}. The  sampling probability
\(p\) reflects the evaluation design, with small \(p\) corresponding to cases where evaluating
every action--scenario pair is costly. We impose the following conditions on the evaluation errors and
the payoff magnitudes.
\begin{assumption}[Noise and bounded payoffs]
\label{assm:noise}
The errors $\{\varepsilon_{ij}\}$ are mutually independent,
independent of $\boldsymbol\Omega$, and have mean zero.
For some $\sigma\ge0$ and $B\ge0$,
\begin{equation}
\begin{aligned}
\E e^{t\varepsilon_{ij}}
&\le e^{t^2\sigma^2/2},
&& t\in\R,\quad i\in[n],\ j\in[m], \qquad
\|\mathbf M\|_{\max}\le B.
\end{aligned}
\label{eq:subgaussian-noise}
\end{equation}
\end{assumption}
For a nonzero payoff matrix $\mathbf M$, let
$r_\star:=\operatorname{rank}(\mathbf M)$ be the true rank and write
\begin{equation}
\mathbf M=\mathbf U\mathbf A,\qquad
\mathbf U\in\mathbb O_{n,r_\star},\quad
\mathbf A\in\R^{r_\star\times m}.
\label{eq:factor-model}
\end{equation}
The columns of $\mathbf U$ form an orthonormal basis for the
\emph{action subspace}, and column $j$ of $\mathbf A$ gives
the coordinates of the payoff vector under scenario $j$.
When $r_\star$ is small relative to $n$, this representation describes
payoffs driven by a small number of common factors, as in
low-rank bandit models
\citep{sen2017contextual,bayati2026coldstart,jedra2024lowrank}.
Since both the scenario payoff vectors and their weighted averages
\(\mathcal T(\boldsymbol q)=\mathbf U\mathbf A\boldsymbol q\)
lie in this subspace, we can use the shared structure to combine
evaluations across actions when estimating the expected payoffs
needed for the allocation problem.

\subsection{{Payoff-map error and allocation regret}}
\label{sec:structured-ambiguity}
The allocation objective depends on the unknown payoffs through
their weighted averages over $\Pi$. For a matrix
$\mathbf H\in\R^{n\times m}$ and a linear map
$\mathcal S:\R^m\to\R^n$, define
\begin{align}\label{def:seminorm}
\mathcal T_{\mathbf H}(\boldsymbol q)
:=\mathbf H\boldsymbol q,\qquad
\|\mathcal S\|_{\Pi,\infty}
:=\sup_{\boldsymbol q\in\Pi}
  \|\mathcal S(\boldsymbol q)\|_\infty.
\end{align}
For a matrix $\mathbf H$, we also write
$\|\mathbf H\|_{\Pi,\infty}:=\|\mathcal T_{\mathbf H}\|_{\Pi,\infty}$.
Applied to the difference between an estimated payoff map and
$\mathcal T$, this seminorm measures the largest error in an
action's expected payoff over the ambiguity set. Since every
feasible allocation is a convex combination of actions, it also
bounds the payoff error of every feasible allocation.

Let $\widehat{\boldsymbol x}$ solve the allocation problem with
a linear map $\mathcal S$ in place of $\mathcal T$.
Since $\mathcal X\subseteq\Delta_n$, replacing $\mathcal T$
by $\mathcal S$ changes the robust value of any feasible
allocation by at most $\|\mathcal S-\mathcal T\|_{\Pi,\infty}$. Comparing the estimated
values of $\widehat{\boldsymbol x}$ and a true optimal allocation
therefore gives
\begin{equation}
\Reg_{\mathbf M}(\widehat{\boldsymbol x})
\le2\|\mathcal S-\mathcal T\|_{\Pi,\infty}.
\label{eq:score-space-transfer}
\end{equation}
A formal proof appears in \cref{lem:optimizer-transfer}.
As in \citet{honguyen2022risk}, the bound relates decision loss
to prediction loss. Here, accurate estimates of the payoff averages over
$\Pi$ suffice to control allocation regret even when individual payoffs
are difficult to estimate accurately.
\begin{remark}[Computation of the seminorm]\label{rem:semi-compute}
    To compute the seminorm in \eqref{def:seminorm}, let \(\vartheta_\Pi(\boldsymbol z):=\sup_{\boldsymbol q\in\Pi}
\boldsymbol z^\top\boldsymbol q\) be the support function of \(\Pi\).
Then $\|\mathcal S\|_{\Pi,\infty}
=\max_{i\in[n]}
 \max\{\vartheta_\Pi(\mathcal S^*\boldsymbol e_i),
       \vartheta_\Pi(-\mathcal S^*\boldsymbol e_i)\}$,
where \(\mathcal S^*:\R^n\to\R^m\) is the adjoint.
Thus the seminorm of any specified map can be computed with \(2n\) support-function
evaluations, even when \(\Pi\) contains infinitely many profiles.
\end{remark}

\subsection{Operational examples}
\label{subsec:operational-examples}
We specialize the model to the three applications introduced in
\cref{sec:intro}. In each case, the allocation is chosen before the scenario
is realized, and external records or forecasts specify the scenario profiles
independently of the payoff evaluations. The known term depends only on the
allocation, so we write $h(\boldsymbol x)$.

For traffic allocation among LLMs and staffing configuration, we model
uncertainty about the proportions of known components. Let
$\mathbf Q:=[\boldsymbol q^{(1)},\ldots,\boldsymbol q^{(K)}]$
have columns in $\Delta_m$, where $\boldsymbol q^{(k)}$ is the scenario
distribution within component $k\in[K]$, such as a task type or a demand regime.
Let $\boldsymbol\pi_0\in\Delta_K$ have positive coordinates. We call
$\boldsymbol\pi_0$ the \emph{reference proportions} and
$\boldsymbol q_0:=\mathbf Q\boldsymbol\pi_0$ the reference profile. Both
$\mathbf Q$ and $\boldsymbol\pi_0$ are specified independently of the
evaluations. In the two neighborhoods below, the radius $\rho\ge0$ limits
departures from the reference proportions while keeping the component
profiles fixed. At $\rho=0$, both reduce to $\{\boldsymbol q_0\}$.

\begin{example}[Traffic allocation among LLMs]\label{ex:routing}
An organization commits traffic shares $\boldsymbol x\in\Delta_n$ to $n$ LLMs, with caps
$\boldsymbol x\le\overline{\boldsymbol x}$ for capacity, quotas or provider exposure. Each
observation grades model $i$ on question $j$. The $K$ disjoint benchmarks $\mathcal G_k$ have $s_k$
questions of task type $k$ and uniform profiles $\boldsymbol q^{(k)}$. Logs or forecasts give
positive reference proportions $\boldsymbol\pi_0$. The deployed task mix lies in the Pearson neighborhood
\begin{equation}
 \Pi_{\chi^2}(\rho;\mathbf Q)
 :=\{\mathbf Q\boldsymbol\pi:\boldsymbol\pi\in\Delta_K,
                  \ \chi^2(\boldsymbol\pi\Vert\boldsymbol\pi_0)\le\rho\},
 \label{eq:pearson-mixture-class}
\end{equation}
where $\chi^2(\boldsymbol\pi\Vert\boldsymbol\pi_0)
:=\sum_{k\in[K]}(\pi_k-\pi_{0k})^2/\pi_{0k}$.
A core task can have a small benchmark and a large traffic share.
At typical request length, a model's price converts to a
grade-equivalent cost $\tau_i$, giving $h(\boldsymbol x):=-\boldsymbol\tau^\top\boldsymbol x$.
\end{example}
\begin{example}[Crop variety allocation]\label{ex:planting}
A seed company assigns acreage shares $\boldsymbol x\in\mathcal X_{\rm crop}:=\{\boldsymbol
x\in\Delta_n:\boldsymbol x\le\overline{\boldsymbol x}\}$ across varieties, with seed-stock caps and
per-hectare seed costs $h(\boldsymbol x):=-\boldsymbol\tau^\top\boldsymbol x$. An observation is the
crop price times adjusted mean yield in a location--season trial
\citep{smith2001variety,jarquin2020sparse}. Weather records partition environments into classes,
including a scarce hot, dry class. Each forecast $k$ assigns a probability to each weather class and distributes that probability uniformly among the environments in the class, producing a profile $\boldsymbol q^{(k)}$.
We protect against all $K$ forecasts by taking
\begin{equation}
\Pi:=\operatorname{conv}\{\boldsymbol q^{(1)},\ldots,
\boldsymbol q^{(K)}\}.
\label{eq:finite-profile-pi}
\end{equation}
\end{example}

\begin{example}[Staffing configuration]\label{ex:staffing}
A service operator assigns configuration $i$ to a (relaxed) share $x_i$ of sites, with $\boldsymbol
x\in\Delta_n$, average staffing budget $\boldsymbol\tau^\top\boldsymbol x\le\bar\tau$ and $h(\boldsymbol x):=0$.
We assume comparable site sizes and call mixes, with no transfers between sites,
so expected aggregate service is linear in the configuration shares.
A simulation evaluates a configuration under the inputs of a historical day, for example by its
timely-answer rate less an abandonment penalty \citep{atlason2004staffing}. Operating records
partition days into $K$ demand regimes of sizes $s_k$.
Motivated by distributionally robust staffing under uncertain arrival rates
\citep{liao2013distributionally}, we consider uncertain regime frequencies.
With uniform profiles within regimes, we choose the KL neighborhood
\citep{hu2012kl} around $\boldsymbol\pi_0>0$
\begin{equation}
 \Pi_{\KL}(\rho;\mathbf Q)
 :=\{\mathbf Q\boldsymbol\pi:\boldsymbol\pi\in\Delta_K,
                  \ \KL(\boldsymbol\pi\Vert\boldsymbol\pi_0)\le\rho\},
 \label{eq:kl-mixture-class}
\end{equation}
where $\KL(\boldsymbol\pi\Vert\boldsymbol\pi_0)
:=\sum_{k\in[K]}\pi_k\log(\pi_k/\pi_{0k})$, with $0\log0:=0$.
Rare surge days may receive substantial worst-case weight.
\end{example}

\section{Adaptive payoff estimation}
\label{sec:method}
In this section, we develop an adaptive estimator of  the payoff map
$\mathcal T(\boldsymbol q)=\mathbf M\boldsymbol q$ from incomplete
and noisy evaluations, {combining action subspace estimation by HeteroPCA
(\cref{subsec:heteropca-construction}), cross-fitted payoff estimation
(\cref{subsec:cross-fitted-maps}), and projection rank selection with
bootstrap calibration (\cref{subsec:dimension-selection}).}

\subsection{Action subspace estimation by HeteroPCA}
\label{subsec:heteropca-construction}

We first consider the estimation of the common action subspace $\operatorname{col}(\mathbf U)$.
We split the columns into two folds $I_1$ and $I_2$ by assigning
each column to either fold with probability $1/2$, independently of the data. We project each fold's observations onto the subspace estimated
from the other fold. This separates the data used for subspace estimation
from those used for payoff averaging. Similar rationales underlie sample splitting in matrix estimation
and inference \citep{xia2021linearforms,borgs2022iterative,chen2024entrywise}.

Specifically, we denote
$\mathbf X_f:=\mathbf X_{\cdot,I_f}$ and
$\mathbf M_f:=\mathbf M_{\cdot,I_f}$ for $f\in\{1,2\}$.
In fold $f$, the $(i,u)$ entry of $\mathbf X_f\mathbf X_f^\top$
has expectation $p^2(\mathbf M_f\mathbf M_f^\top)_{iu}$ for
$i\ne u$. These off-diagonal entries contain information about
the common action subspace. The diagonal entries have a different
expectation and include observation-noise variances, which may
differ across actions. This heteroskedasticity can distort the
eigenspace obtained by applying PCA directly to
$\mathbf X_f\mathbf X_f^\top$.
We therefore use HeteroPCA \citep{zhang2022hetero,yan2024hetero},
which keeps the off-diagonal entries fixed and iteratively
reconstructs the diagonal using the low-rank structure of $p^2\mathbf M_f\mathbf M_f^\top$.

In particular, we initialize with   $\mathbf G_f^{(0)}:=\operatorname{offdiag}(\mathbf X_f\mathbf X_f^\top)$, which partially removes the bias introduced by heteroskedasticity but also discards the signal diagonal $p^2\operatorname{diag}(\mathbf M_f\mathbf M_f^\top)$. To fill in these missing entries, we compute the rank-$r$ approximation
$\mathcal H_{r}(\mathbf G_f^{(t)})$ and use its diagonal
$\operatorname{diag}\big(\mathcal H_{r}(\mathbf G_f^{(t)})\big)$ as the next
estimate of the signal diagonal. Each update combines this estimate with the original off-diagonal entries, keeping $\operatorname{offdiag}(\mathbf G_f^{(t)})=\mathbf G_f^{(0)}$ throughout.  \Cref{alg:heteropca-reconstruction} gives the full procedure.

\begin{algorithm}[t]
\caption{HeteroPCA with pre-specified {reconstruction rank} $r$}
\label{alg:heteropca-reconstruction}
\linespread{1.0}\selectfont
\setlength{\abovedisplayskip}{4pt}
\setlength{\belowdisplayskip}{4pt}
\textbf{Input:} evaluation block $\mathbf X_f\in\R^{n\times|I_f|}$,
{reconstruction rank} $r\in\{1,\ldots,n\}$, and iteration count $T$.
\begin{enumerate}
\item Initialize $\mathbf G_f^{(0)}
:=\operatorname{offdiag}(\mathbf X_f\mathbf X_f^\top)$.
\item For $t=0,\ldots,T-1$, update
$\mathbf G_f^{(t+1)}:=\mathbf G_f^{(0)}
+\operatorname{diag}\big(\mathcal H_{r}(\mathbf G_f^{(t)})\big)$.
\item Set $\widehat{\mathbf G}_f:=\mathbf G_f^{(T)}$.
\end{enumerate}
\textbf{Output:} $\widehat{\mathbf G}_f$.
\end{algorithm}

We run HeteroPCA once per fold and obtain a nested family of
projectors. Here we distinguish between the
fold-specific \emph{reconstruction rank} $\check r_f$, used in
\cref{alg:heteropca-reconstruction} to estimate the missing diagonal, and
the candidate \emph{projection rank} $R\in\{1,\ldots,R_{\max}\}$ (for a
chosen $1\le R_{\max}\le n$), which is the subspace dimension used to
estimate $\mathbf M\boldsymbol q$.

Let $a_{f,j}:=[\lambda_j(\mathbf G_f^{(0)})]_+$, with eigenvalues in
decreasing order, and set $a_{f,n+1}:=0$. Write $d:=n\vee m$,
$m_f:=|I_f|$, and $d_f:=n\vee m_f$. Let $\widehat p_f$ be the fraction of observed
entries in a nonempty fold $f$. If $a_{f,1}=0$ (including an empty
fold), set $\check r_f:=1$. Otherwise take the smallest rank attaining
the largest regularized relative eigengap,
\begin{equation}
 \check r_f:=\argmax_{1\le j\le R_{\max}}
 \frac{a_{f,j}-a_{f,j+1}}{a_{f,j+1}+t_f},
 \qquad
 t_f:=\min\!\left\{\frac{a_{f,1}}{16\log^2 d},\,
             2\widehat p_f\sqrt{n d_f}\,\|\mathbf X_f\|_{\max}^2\right\}.
\label{eq:reconstruction-rank}
\end{equation}
Here $\|\mathbf X_f\|_{\max}$ is the largest absolute observed payoff
in the fold. The ridge $t_f$ stabilizes ratios with small denominators.
Its second term uses the observed payoffs to bound the first
eigenvalue beyond the signal rank up to a logarithmic factor
(\cref{lem:observable-noise-edge}). Adjacent eigenvalue ratios have also been used to
select factor dimensions \citep{ahn2013eigenvalue,xia2015number}.
Under the conditions of \cref{thm:adaptive-projected}, the largest
regularized relative eigengap occurs at $r_\star$ with high probability
(\cref{lem:leading-prefix-pca}).
We then obtain $\widehat{\mathbf G}_f$ by applying
\cref{alg:heteropca-reconstruction} with
$r=\check r_f$ for $T=\lceil C\log d\rceil$ iterations,
where $C$ is a sufficiently large universal constant.

For a candidate projection rank $R$, let
$\widehat{\mathbf U}_{f,1:R}\in\R^{n\times R}$ contain the
first $R$ orthonormal eigenvectors of $\widehat{\mathbf G}_f$,
ordered by decreasing eigenvalue with ties broken by a fixed rule, and define
\begin{equation*}
\widehat{\mathbf P}_{f,R}
:=\widehat{\mathbf U}_{f,1:R}\widehat{\mathbf U}_{f,1:R}^\top,
\qquad 1\le R\le R_{\max}.
\end{equation*}
By construction, the estimated subspaces are nested within each fold, namely $\operatorname{col}(\widehat{\mathbf U}_{f,1:1})\subset\operatorname{col}(\widehat{\mathbf U}_{f,1:2})\subset\cdots\subset\operatorname{col}(\widehat{\mathbf U}_{f,1:R_{\max}})$ for $f\in\{1,2\}$.

\subsection{{Cross-fitted payoff estimation}}
\label{subsec:cross-fitted-maps}

{Using these projectors, we form the cross-fitted payoff estimate for each candidate projection rank $R\in[R_{\max}]$ by projecting each fold's weighted observations onto the subspace learned from the other fold:}
\begin{equation}\label{eq:def-hatTRq}
\widehat{\mathcal T}_R(\boldsymbol q)
:=\frac1{\widehat p}\sum_{f=1}^2
\widehat{\mathbf P}_{f^c,R}\mathbf X_f\boldsymbol q_f,
\end{equation}
where $f^c:=3-f$, $\boldsymbol q_f:=\boldsymbol q_{I_f}$ and $\widehat p:=\bigl\{(\sum_{i=1}^n\sum_{j=1}^m\omega_{ij})\vee 1\bigr\}/(nm)$ is the empirical observation rate. Setting $\widehat{\mathbf P}_{f,n}:=\mathbf I_n$ adds the
unprojected estimate $\widehat{\mathcal T}_n(\boldsymbol q)=\mathbf X\boldsymbol q/\widehat p$
to the candidate list $\mathcal R:=[R_{\max}]\cup\{n\}$.

Since $\widehat{\mathbf P}_{f,R}$ is an orthogonal projector, its $i$th
diagonal entry $(\widehat{\mathbf P}_{f,R})_{ii}$ equals the squared
$\ell_2$ norm of row $i$, i.e., the leverage score of action $i$. When this
entry is close to one, action $i$ borrows almost no information from other
actions and projection yields little variance reduction. We therefore screen
out overly concentrated projections and keep the candidate set
\begin{equation}
\widehat{\mathcal R}
:=\{R\in[R_{\max}]:\widehat L_R\le\bar L\}\cup\{n\},
\label{eq:retained-candidates}
\end{equation}
where $\widehat L_R:=n\max_{f\in\{1,2\},\,i\in[n]}(\widehat{\mathbf P}_{f,R})_{ii}$, $\bar L:=\min\{n,R_{\max}\Lambda\}$,
and $\Lambda:=\log(16n(R_{\max}+2)/\delta)$ for a confidence level
$\delta\in(0,1)$. Note that  $\widehat L_R/R$ is the larger of the two subspace incoherence parameters
\citep{candes2009exact,cai2021subspace}.

\subsection{{Projection rank selection and bootstrap calibration}}
\label{subsec:dimension-selection}

Choosing the projection rank from $\widehat{\mathcal R}$
requires balancing projection bias and sampling variance.
Lower ranks pool more information across actions but may
obscure payoff differences, whereas higher ranks preserve
more payoff variation but provide less noise reduction. We
select $\widehat R\in\widehat{\mathcal R}$ by comparing the candidate payoff
maps directly in the decision seminorm $\|\cdot\|_{\Pi,\infty}$, following the
Goldenshluger--Lepski method
\citep{lepski1991adaptive,goldenshluger2011bandwidth}.

Given a noise radius $\widehat\psi_R\ge0$  measuring the sampling error of
$\widehat{\mathcal T}_R$, we construct a data-driven proxy for the
projection bias at each $R\in\widehat{\mathcal R}$ by comparing
$\widehat{\mathcal T}_R$ with every $R'\ge R$ and
subtracting both noise radii,
\begin{equation}
 \widehat\phi_R
 :=\max_{\substack{R'\in\widehat{\mathcal R}\\R'\ge R}}
 \bigl[\|\widehat{\mathcal T}_{R'}-\widehat{\mathcal T}_R\|_{\Pi,\infty}
       -\widehat\psi_R-\widehat\psi_{R'}\bigr]_+.
\label{eq:comparison-statistic}
\end{equation}
A large discrepancy indicates that pooling at rank $R$ may obscure payoff differences captured at a larger rank. Balancing this bias proxy against the noise
radius $\widehat\psi_R$, we select
\begin{equation*}
 \widehat R
 :=\argmin_{R\in\widehat{\mathcal R}}
   \{\widehat\phi_R+\widehat\psi_R\}.
\end{equation*}
Ties are broken in favor of the smallest rank.

\paragraph{Paired half-sample bootstrap.}
To calibrate $\widehat\psi_R$ from the data, we assign each entry
$(i,j)$ an i.i.d.\ Rademacher sign ($\pm1$ with equal probability) for each
bootstrap draw $b=1,\ldots,N_{\rm boot}$. Each draw splits the observed evaluations into two disjoint half-samples. With
$\widehat{\mathbf P}_{f,R}$ and $\widehat p$ fixed in \eqref{eq:def-hatTRq},
we double the $+1$ entries (zeroing the rest) to form
$\widehat{\mathcal T}_R^{(b,+)}$, and symmetrically double the $-1$ entries to
form $\widehat{\mathcal T}_R^{(b,-)}$. By construction, $\widehat{\mathcal T}_R$ is the midpoint of
$\widehat{\mathcal T}_R^{(b,+)}$ and $\widehat{\mathcal T}_R^{(b,-)}$. Then for $r\le R$ and a level $\zeta_{\rm boot}\in(0,1)$, we
compute the empirical $(1-\zeta_{\rm boot})$ quantile of the average distance from
$\widehat{\mathcal T}_r$ to this rank-$R$ pair,
\begin{equation}
 Q_{r,R}:=\operatorname{quantile}_{1-\zeta_{\rm boot},\,b}\!\left(
 \frac{\|\widehat{\mathcal T}_R^{(b,+)}-\widehat{\mathcal T}_r\|_{\Pi,\infty}
       +\|\widehat{\mathcal T}_R^{(b,-)}-\widehat{\mathcal T}_r\|_{\Pi,\infty}}{2}
 \right).
\label{eq:resampled-comparison}
\end{equation}
Comparing the half-samples against every $r\le R$ serves two roles. At
$r=R$, both half-samples lie at the same distance from their midpoint
$\widehat{\mathcal T}_R$, so $Q_{R,R}$ measures the resampling variability
of $\widehat{\mathcal T}_R$. At $r<R$, convexity of $\|\cdot\|_{\Pi,\infty}$
implies that the average distance to the pair is at least the distance to its
midpoint in every draw, so taking a quantile preserves
$Q_{r,R}\ge\|\widehat{\mathcal T}_R-\widehat{\mathcal T}_r\|_{\Pi,\infty}$.

\paragraph{Adaptive radius with an upper bound.}
To cap the bootstrap radius, we use two complexity measures of the ambiguity
set that control uniform weighted sums of independent noise.

\begin{definition}[Profile complexities]
\label{def:profile-complexities}
For a compact convex set $\Pi\subseteq\Delta_m$,
an \emph{$\ell_2$ profile complexity} $K_{\Pi,2}(t)$ and
an \emph{$\ell_\infty$ profile complexity} $K_{\Pi,\infty}(t)$, $t\ge1$, are
finite nonnegative deterministic functions determined by $\Pi$
with the following property.
For all $a,b\ge0$ and every random vector
$\boldsymbol w=(w_1,\ldots,w_m)^\top\in\R^m$ with independent centered coordinates
satisfying
\begin{equation}
\log\E e^{\lambda w_j}
\le\frac{a^2\lambda^2}{2(1-b|\lambda|/2)},
\qquad b|\lambda|<2,
\label{eq:bernstein-coordinate-model}
\end{equation}
the pair obeys, for every $t\ge1$,
\begin{equation}
\Pp\left\{
\sup_{\boldsymbol q\in\Pi}|\boldsymbol q^\top\boldsymbol w|
>2\left[aK_{\Pi,2}(t)
+bK_{\Pi,\infty}(t)\right]
\right\}
\le8e^{-t}.
\label{eq:profile-complexity-tail-bound}
\end{equation}
We refer to $(K_{\Pi,2},K_{\Pi,\infty})$ as the
\emph{profile complexities} of $\Pi$.
\end{definition}
Intuitively, $K_{\Pi,2}$ reflects the variance scale of weighted averages over
$\Pi$ and $K_{\Pi,\infty}$ reflects the largest weight placed on a single
scenario. Explicit bounds on
$(K_{\Pi,2},K_{\Pi,\infty})$ for several common ambiguity sets are derived in
\cref{sec:ambiguity-library}.

\begin{figure}[!tbp]
\centering
\begingroup
\colorlet{pairPaper}{white}
\definecolor{pairInk}{HTML}{23332D}
\definecolor{pairSage}{HTML}{517465}
\definecolor{pairMist}{HTML}{E4EDE8}
\definecolor{pairClay}{HTML}{A64B31}
\definecolor{pairRule}{HTML}{C9CEC9}
\resizebox{\linewidth}{!}{%
\begin{tikzpicture}[x=1cm,y=1.10cm,>=stealth,
  every node/.style={font=\footnotesize\sffamily,text=pairInk,inner sep=0pt},
  paneltitle/.style={font=\fontsize{10.5}{12}\selectfont\rmfamily\bfseries,anchor=west},
  sublabel/.style={font=\footnotesize\sffamily\bfseries,anchor=west,text=pairInk!85},
  trace/.style={line width=1.2pt,line cap=round},
  guide/.style={draw=pairRule,line width=.6pt,dash pattern=on 1.6pt off 1.6pt},
  comparison/.style={draw=pairClay,line width=.95pt,dash pattern=on 3.2pt off 1.8pt},
  ticklabel/.style={anchor=north,font=\footnotesize}]
\path[use as bounding box] (0,0) rectangle (16.6,6.35);

% Reusable point markers
\newcommand{\pairedend}[2]{\draw[pairSage,fill=pairPaper,line width=1.1pt]
  (#1,#2) circle[radius=.085cm];}
\newcommand{\fullfit}[2]{\draw[pairInk,line width=1.25pt] (#1,#2-.13)--(#1,#2+.13);}
\newcommand{\smallfit}[2]{\fill[pairClay]
  (#1-.11,#2)--(#1,#2+.11)--(#1+.11,#2)--(#1,#2-.11)--cycle;}

% Vertical panel divider
\draw[pairRule,line width=.5pt] (8.15,.25)--(8.15,6.15);

% ==================== PANEL (a) ====================
\node[paneltitle] at (.15,5.95) {(a) Paired half-sample distances};

% Compact legend inside panel (a)
\fullfit{.35}{5.42}
\node[anchor=west,font=\scriptsize\sffamily] at (.55,5.42) {$\widehat{\mathcal T}_R$};
\pairedend{1.65}{5.42}
\node[anchor=west,font=\scriptsize\sffamily] at (1.87,5.42) {$\widehat{\mathcal T}_R^{(b,-)},\widehat{\mathcal T}_R^{(b,+)}$};
\smallfit{4.45}{5.42}
\node[anchor=west,font=\scriptsize\sffamily] at (4.68,5.42) {$\widehat{\mathcal T}_r\ (r<R)$};

% --- Row 1: Same rank r = R ---
\node[sublabel] at (.15,4.78) {Same rank ($r=R$)};
\draw[pairRule,line width=.65pt] (.25,3.88)--(4.63,3.88);
\def\xlo{1.35}\def\xmid{2.55}\def\xhi{3.75}
% Equal-distance brackets above line
\draw[pairSage,line width=.8pt] (\xlo,4.16)--(\xlo,4.28)--(\xmid-.04,4.28)--(\xmid-.04,4.16);
\draw[pairSage,line width=.8pt] (\xmid+.04,4.16)--(\xmid+.04,4.28)--(\xhi,4.28)--(\xhi,4.16);
\node[font=\scriptsize\sffamily,text=pairSage,anchor=south] at (1.95,4.36) {$d_b$};
\node[font=\scriptsize\sffamily,text=pairSage,anchor=south] at (3.15,4.36) {$d_b$};
\pairedend{\xlo}{3.88}\fullfit{\xmid}{3.88}\pairedend{\xhi}{3.88}
\node[font=\scriptsize\sffamily,anchor=north] at (\xlo,3.66) {$\widehat{\mathcal T}_R^{(b,-)}$};
\node[font=\scriptsize\sffamily,anchor=north] at (\xmid,3.66) {$\widehat{\mathcal T}_R$};
\node[font=\scriptsize\sffamily,anchor=north] at (\xhi,3.66) {$\widehat{\mathcal T}_R^{(b,+)}$};
% Arrow to quantile
\draw[pairInk!70,line width=.65pt,->] (4.78,3.88)--(5.33,3.88);
\node[anchor=west,font=\scriptsize\sffamily,align=left] at (5.48,3.96)
  {quantile $\Rightarrow Q_{R,R}$\\[2pt]{\color{pairSage}floor $Q_{R,R}/2$}};

\draw[pairRule!70,line width=.4pt] (.15,3.10)--(7.85,3.10);

% --- Row 2: Smaller rank r < R ---
\node[sublabel] at (.15,2.85) {Smaller rank ($r<R$)};
\draw[pairRule,line width=.65pt] (.25,1.52)--(5.65,1.52);
\def\xfit{5.15}
% Two distances to the pair (clean stacked flat bars, no arches)
\draw[pairClay!85,line width=.8pt] (\xhi,1.80)--(\xhi,1.92)--(\xfit,1.92)--(\xfit,1.80);
\node[font=\scriptsize\sffamily,text=pairClay,anchor=south] at (4.45,1.97) {$d_b^{(+)}$};
\draw[pairSage,line width=.8pt] (\xlo,2.31)--(\xlo,2.43)--(\xfit,2.43)--(\xfit,2.31);
\node[font=\scriptsize\sffamily,text=pairSage,anchor=south] at (3.75,2.49) {$d_b^{(-)}$};
\pairedend{\xlo}{1.52}\fullfit{\xmid}{1.52}\pairedend{\xhi}{1.52}\smallfit{\xfit}{1.52}
\node[font=\scriptsize\sffamily,anchor=north] at (\xlo,1.30) {$\widehat{\mathcal T}_R^{(b,-)}$};
\node[font=\scriptsize\sffamily,anchor=north] at (\xmid,1.30) {$\widehat{\mathcal T}_R$};
\node[font=\scriptsize\sffamily,anchor=north] at (\xhi,1.30) {$\widehat{\mathcal T}_R^{(b,+)}$};
\node[font=\scriptsize\sffamily,text=pairClay,anchor=north] at (\xfit,1.30) {$\widehat{\mathcal T}_r$};
% Arrow to quantile (matching Row 1)
\draw[pairInk!70,line width=.65pt,->] (5.80,1.60)--(6.25,1.60);
\node[anchor=west,font=\scriptsize\sffamily,align=left] at (6.36,1.60)
  {quantile\\[2pt]$\Rightarrow Q_{r,R}$};
% Midpoint lower bound note neatly centered inside panel (a)
\draw[pairInk!65,line width=.75pt] (\xmid,.82)--(\xmid,.70)--(\xfit,.70)--(\xfit,.82);
\node[font=\scriptsize\sffamily,anchor=north] at (3.85,.56)
  {$\|\widehat{\mathcal T}_R-\widehat{\mathcal T}_r\|_{\Pi,\infty}
   \le \tfrac12\bigl(d_b^{(-)}+d_b^{(+)}\bigr)$ in every draw};

% ==================== PANEL (b) ====================
\node[paneltitle] at (8.55,5.95) {(b) Calibrating $\widehat\psi_R:=\min\{U_R,V_R\}$};

\pgfmathdeclarefunction{allow}{1}{\pgfmathparse{#1+.90*sqrt(#1)}}
\begin{scope}[shift={(9.30,1.25)},x=4.45cm,y=1.94cm]
  % Active feasible band [Q_{R,R}/2, U_R]
  \fill[pairMist!60!white] plot[domain=.24:1.0,samples=36]
    (\x,{allow(\x)})--(1.0,0)--(.24,0)--cycle;

  % Axes
  \draw[pairInk!75,line width=.65pt,->] (0,0)--(1.34,0)
    node[anchor=west,font=\footnotesize] {$w$};
  \draw[pairInk!75,line width=.65pt,->] (0,0)--(0,2.42);
  \node[anchor=south west,font=\scriptsize\sffamily,text=pairInk!80] at (.04,2.24)
    {level $Q_{r,R}$};

  % Vertical guides at floor and cap
  \draw[guide] (.24,0)--(.24,{allow(.24)}) (1.0,0)--(1.0,{allow(1.0)});

  % Curve w + U_r sqrt(w/U_R)
  \draw[pairSage!45,line width=.8pt] plot[domain=0:.24,samples=30,variable=\t]
    ({\t*\t/.24},{allow(\t*\t/.24)});
  \draw[trace,pairSage] plot[domain=.24:1.0,samples=40] (\x,{allow(\x)});
  \draw[pairSage!70,line width=.85pt,dash pattern=on 2pt off 1.8pt]
    plot[domain=1.0:1.26,samples=16] (\x,{allow(\x)});
  \node[font=\scriptsize\sffamily,text=pairSage,anchor=south,rotate=26]
    at (.68,{allow(.68)+.20}) {$w+U_r\sqrt{w/U_R}$};

  % Case (1): Low Q_{r,R} -> keep Q_{R,R}/2
  \pgfmathsetmacro{\yone}{.48}
  \draw[comparison] (0,\yone)--(1.24,\yone);
  \node[font=\scriptsize\sffamily,text=pairClay,anchor=west] at (1.27,\yone)
    {(1) low};

  % Case (2): Mid Q_{r,R} -> widen to crossing V_R
  \pgfmathsetmacro{\xmidval}{.62}
  \pgfmathsetmacro{\ytwo}{allow(\xmidval)}
  \draw[comparison] (0,\ytwo)--(1.24,\ytwo);
  \node[font=\scriptsize\sffamily,text=pairClay,anchor=west] at (1.27,\ytwo)
    {(2) mid};
  \draw[pairInk!65,line width=.65pt,dash pattern=on 2pt off 1.6pt]
    (\xmidval,0)--(\xmidval,\ytwo);
  \draw[draw=pairClay,fill=pairPaper,line width=1.0pt]
    (\xmidval,\ytwo) circle[radius=2.2pt];

  % Case (3): High Q_{r,R} -> cap at U_R
  \pgfmathsetmacro{\xhighval}{1.18}
  \pgfmathsetmacro{\ythree}{allow(\xhighval)}
  \draw[comparison] (0,\ythree)--(1.24,\ythree);
  \node[font=\scriptsize\sffamily,text=pairClay,anchor=west] at (1.27,\ythree)
    {(3) high};
  \draw[draw=pairClay,fill=pairPaper,line width=1.0pt]
    (\xhighval,\ythree) circle[radius=2.2pt];
  \draw[pairInk!65,line width=.65pt,dash pattern=on 2pt off 1.6pt]
    (\xhighval,{.20})--(\xhighval,\ythree);
  \draw[pairInk!80,line width=.75pt,->] (\xhighval,.18)--(1.02,.18);

  % Ticks and three resulting radii on w-axis
  \draw[pairSage,line width=1.5pt] (.24,-.06)--(.24,.06);
  \draw[pairInk!80,line width=1.0pt] (1.0,-.06)--(1.0,.06);
  \fill[pairInk] (.24,0) circle[radius=2.3pt];
  \fill[pairInk] (\xmidval,0) circle[radius=2.3pt];
  \fill[pairInk] (1.0,0) circle[radius=2.3pt];

  \node[ticklabel] at (.24,-.11) {$Q_{R,R}/2$};
  \node[ticklabel] at (\xmidval,-.11) {$V_R$};
  \node[ticklabel] at (1.0,-.11) {$U_R$};

  % Outcome tags neatly aligned underneath
  \node[font=\scriptsize\sffamily,text=pairInk!80,anchor=north] at (.24,-.32) {(1) floor};
  \node[font=\scriptsize\sffamily,text=pairInk!80,anchor=north] at (\xmidval,-.32) {(2) crossing};
  \node[font=\scriptsize\sffamily,text=pairInk!80,anchor=north] at (1.0,-.32) {(3) cap};
\end{scope}
\end{tikzpicture}}
\endgroup
\caption{Calibrating the radius $\widehat\psi_R:=\min\{U_R,V_R\}$ in
\eqref{eq:resampled-radius}. (a) In each sign draw $b$, the half-sample pair
$(\widehat{\mathcal T}_R^{(b,-)},\widehat{\mathcal T}_R^{(b,+)})$ is centered
at $\widehat{\mathcal T}_R$. At $r=R$, the equal distances $d_b$ yield the
quantile $Q_{R,R}$ and baseline $Q_{R,R}/2$; at $r<R$, convexity ensures that
the mean distance $\tfrac12(d_b^{(-)}+d_b^{(+)})$ to the pair dominates
$\|\widehat{\mathcal T}_R-\widehat{\mathcal T}_r\|_{\Pi,\infty}$ in every draw,
so $Q_{r,R}\ge\|\widehat{\mathcal T}_R-\widehat{\mathcal T}_r\|_{\Pi,\infty}$.
(b) Solving $w+U_r\sqrt{w/U_R}\ge Q_{r,R}$ on $[Q_{R,R}/2,U_R]$ yields three
outcomes depending on the level of $Q_{r,R}$ (dashed lines): keep the floor
$Q_{R,R}/2$ when $Q_{r,R}$ is low (1), widen to the crossing $V_R$ when
$Q_{r,R}$ is moderate (2), or stop at the upper bound $U_R$ when $Q_{r,R}$
exceeds the curve at $U_R$ (3).}
\label{fig:algorithm-overview}
\end{figure}
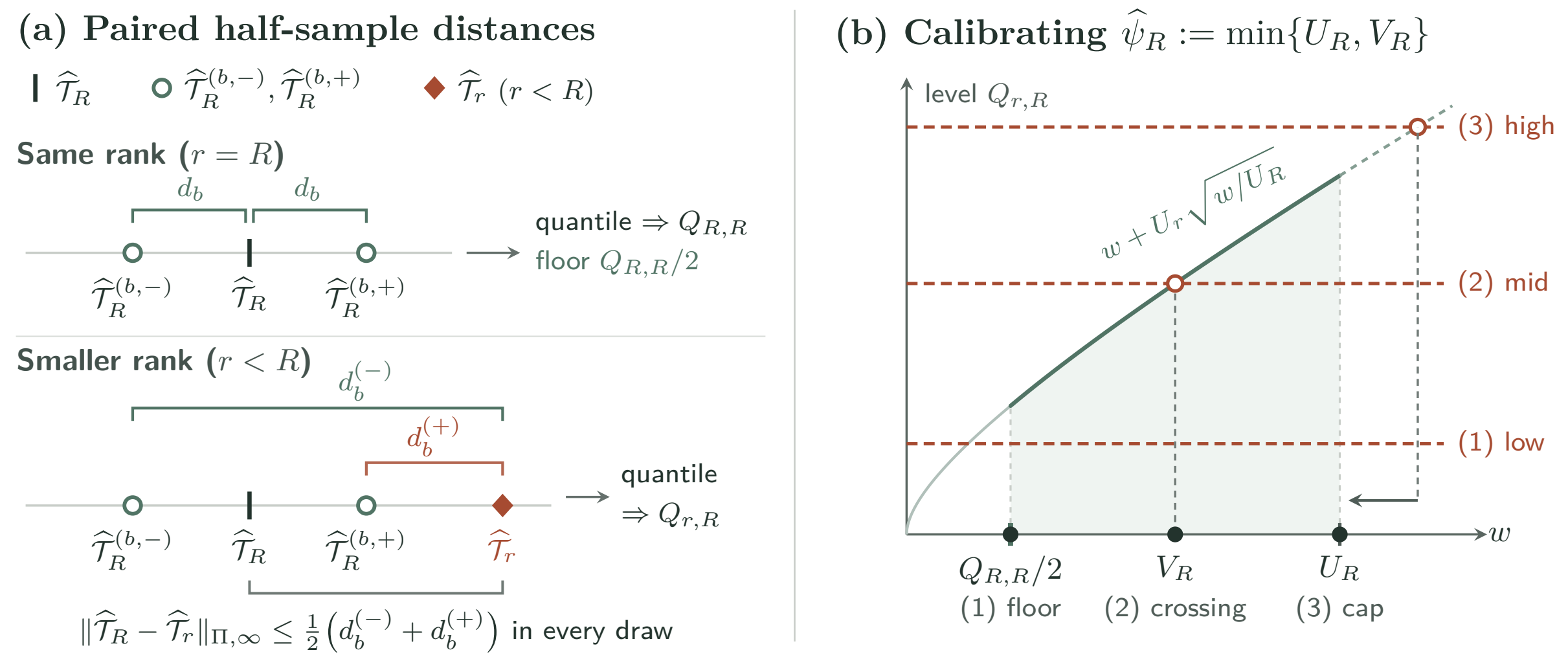

Given a scale bound $\Gamma\ge B+\sigma$ and the profile complexities
$K_{\Pi,2},K_{\Pi,\infty}$, define
\begin{equation}
U_R:=4\Gamma\left\{
  \sqrt{\frac{2\widehat L_R}{\widehat p n}}\,K_{\Pi,2}(\Lambda)
  +\frac{\widehat L_R}{\widehat p n}\,K_{\Pi,\infty}(\Lambda)\right\}.
\label{eq:reference-envelope}
\end{equation}
 We then define the calibrated radius $\widehat\psi_R$ by
\begin{equation}
\begin{aligned}
V_R
 &:=\min\left\{w: w\ge Q_{R,R}/2, ~
       w+U_r\sqrt{w/U_R}\ge Q_{r,R}
       \text{ for every }r\in\widehat{\mathcal R},\ r<R\right\},\\
 \widehat\psi_R&:=\min\{U_R, V_R\}.
\end{aligned}
\label{eq:resampled-radius}
\end{equation}
This construction is both adaptive in finite samples and valid without asymptotic bootstrap assumptions. Unlike analytical Lepski penalties,
$\widehat\psi_R$ adapts to the resampling noise level of the data. When
$w\ll U_R$, the cross-rank term $U_r\sqrt{w/U_R}$ shrinks along with
$w/U_R$ instead of using the worst-case bound $U_r$. At the same time, the upper bound $U_R$ prevents a biased lower rank
$r<R$ from inflating $\widehat\psi_R$ beyond $U_R$, so large differences still
appear in the bias proxy $\widehat\phi_r$ in \eqref{eq:comparison-statistic}.
\Cref{fig:algorithm-overview} illustrates the three cases.

\Needspace{5\baselineskip}
\paragraph{{Computing the robust allocation.}}
With $\widehat R$ fixed, the allocation and the worst-case
profile solve the primal and dual problems
\begin{equation}
\widehat{\boldsymbol x}
\in\argmax_{\boldsymbol x\in\mathcal X}
\min_{\boldsymbol q\in\Pi}
\bigl\{\boldsymbol x^\top\widehat{\mathcal T}_{\widehat R}(\boldsymbol q)
+h(\boldsymbol x,\boldsymbol q)\bigr\},
\qquad
\widehat{\boldsymbol q}
\in\argmin_{\boldsymbol q\in\Pi}
\max_{\boldsymbol x\in\mathcal X}
\bigl\{\boldsymbol x^\top\widehat{\mathcal T}_{\widehat R}(\boldsymbol q)
+h(\boldsymbol x,\boldsymbol q)\bigr\}.
\label{eq:estimated-allocation}
\end{equation}
\Cref{alg:leverage-safe-projection} summarizes the procedure.
\begin{remark}[Computational tractability]
{When the support function of $\Pi$ can be evaluated efficiently
\citep{bental2013uncertain}, the seminorm comparisons remain tractable even
for infinite ambiguity sets. On fold $f$, the adjoint
$[\widehat{\mathcal T}_R^*(\boldsymbol x)]_{I_f}
=\widehat p^{-1}\mathbf X_f^\top\widehat{\mathbf P}_{f^c,R}\boldsymbol x$
needs only the stored eigenvectors and a sparse matrix--vector product, and
the same holds for the half-sample maps. Each seminorm in
\eqref{eq:comparison-statistic} and \eqref{eq:resampled-comparison} therefore
takes $2n$ evaluations of the support function $\vartheta_\Pi$
(\cref{rem:semi-compute}). In \eqref{eq:resampled-radius}, the equation
$w+U_r\sqrt{w/U_R}=Q_{r,R}$ is a quadratic in $\sqrt{w}$ for each $r<R$, so
$V_R$ and $\widehat\psi_R$ admit closed-form expressions. Finally, when $h$
depends only on $\boldsymbol x$, the maximin problem in
\eqref{eq:estimated-allocation} reduces to the single-level convex program
$\max_{\boldsymbol x\in\mathcal X}\{h(\boldsymbol x)-\vartheta_\Pi(-\widehat{\mathcal T}_{\widehat R}^*\boldsymbol x)\}$.}
\end{remark}

\begin{algorithm}[!tp]
\caption{Adaptive robust allocation}
\label{alg:leverage-safe-projection}
\linespread{1.0}\selectfont
\setlength{\abovedisplayskip}{4pt}
\setlength{\belowdisplayskip}{4pt}

\textbf{Input:} data $\mathbf X$ and mask $\boldsymbol\Omega$, sets
$\mathcal X$, $\Pi$, adjustment $h$, scale bound $\Gamma$, {projection rank cap}
$R_{\max}$, confidence parameter $\delta$, profile complexities
$K_{\Pi,2},K_{\Pi,\infty}$ (\cref{def:profile-complexities}),
number of sign draws $N_{\rm boot}$ and quantile level $1-\zeta_{\rm boot}$.
\begin{enumerate}[label=\arabic*.,leftmargin=1.7em,itemsep=3pt,parsep=0pt,topsep=4pt]
\item \textbf{Subspace estimation.} Randomly split the columns into
two folds $I_1,I_2$. In each fold $f\in\{1,2\}$, run
\cref{alg:heteropca-reconstruction} with {reconstruction rank} $\check r_f$ from
\eqref{eq:reconstruction-rank} to obtain $\widehat{\mathbf G}_f$, and form
the nested projectors
$\widehat{\mathbf P}_{f,R}:=\widehat{\mathbf U}_{f,1:R}\widehat{\mathbf U}_{f,1:R}^\top$
for $R\in[R_{\max}]$ together with $\widehat{\mathbf P}_{f,n}:=\mathbf I_n$.
\item \textbf{Cross-fitted payoff estimation.} Set
$\widehat p:=\bigl\{(\sum_{i\in[n],\,j\in[m]}\omega_{ij})\vee 1\bigr\}/(nm)$ and, for each
$R\in[R_{\max}]\cup\{n\}$,
\[
\widehat{\mathcal T}_R(\boldsymbol q)
:=\frac1{\widehat p}\sum_{f=1}^2
 \widehat{\mathbf P}_{f^c,R}\mathbf X_f\boldsymbol q_f,
\qquad f^c:=3-f.
\]
\item \textbf{{Adaptive projection rank selection.}} Screen high-leverage
projectors to retain $\widehat{\mathcal R}:=\{R\in[R_{\max}]:\widehat L_R\le\bar L\}\cup\{n\}$
as in \eqref{eq:retained-candidates}. Using $N_{\rm boot}$ shared draws of
i.i.d.\ Rademacher signs, form the paired half-sample maps
$(\widehat{\mathcal T}_R^{(b,+)},\widehat{\mathcal T}_R^{(b,-)})$, compute
$Q_{r,R}$ via \eqref{eq:resampled-comparison}, and set
$\widehat\psi_R:=\min\{U_R,V_R\}$ using \eqref{eq:reference-envelope} and
\eqref{eq:resampled-radius}. Select the smallest rank $\widehat R\in\widehat{\mathcal R}$ minimizing
$\widehat\phi_R+\widehat\psi_R$, where
\[
\widehat\phi_R
:=\max_{\substack{R'\in\widehat{\mathcal R}\\R'\ge R}}
 \bigl[\|\widehat{\mathcal T}_{R'}-\widehat{\mathcal T}_R\|_{\Pi,\infty}
       -\widehat\psi_R-\widehat\psi_{R'}\bigr]_+.
\]
\item  \textbf{Robust allocation.} Solve
\[
\widehat{\boldsymbol x}
\in\argmax_{\boldsymbol x\in\mathcal X}
\min_{\boldsymbol q\in\Pi}
\bigl\{\boldsymbol x^\top\widehat{\mathcal T}_{\widehat R}(\boldsymbol q)
+h(\boldsymbol x,\boldsymbol q)\bigr\},
\quad
\widehat{\boldsymbol q}
\in\argmin_{\boldsymbol q\in\Pi}
\max_{\boldsymbol x\in\mathcal X}
\bigl\{\boldsymbol x^\top\widehat{\mathcal T}_{\widehat R}(\boldsymbol q)
+h(\boldsymbol x,\boldsymbol q)\bigr\}.
\]
\end{enumerate}
\textbf{Output:} $\widehat{\boldsymbol x}$, $\widehat{\boldsymbol q}$,
and $\widehat R$.

\end{algorithm}

\section{{Regret guarantees and statistical limits}}
\label{sec:general-results}

We now study the regret of the allocation constructed in
\cref{sec:method}. The main question is how much can be gained by
estimating the payoff averages required for the decision, rather than
the individual entries of $\mathbf M$. We first establish an oracle
inequality for the selected {projection rank}, then quantify the reduction in
sampling error obtained from the low-rank action structure. {We then
evaluate, for three classes of ambiguity sets, the two profile complexities
that determine the sampling error in these bounds.} For
convex hulls of uniform cluster profiles, a matching regret lower bound identifies
when this reduction is statistically attainable and when the unprojected estimator is preferable. We also identify a regime in which expected regret vanishes
uniformly even though consistent recovery is impossible for the
columns that enter the objective.

\subsection{{An oracle inequality for adaptive projection rank selection}}
\label{sec:oracle-inequality}
To assess our selection rule, consider an oracle that knows both $p$
and $\mathbf M$ and evaluates each $R\in\widehat{\mathcal R}$
by its population sampling-error bound and its projection bias. At the true observation rate $p$, the sampling-error bound is
\begin{equation}
\psi_R:=\Gamma\left\{
 \sqrt{\frac{\widehat L_R}{pn}}\,K_{\Pi,2}(\Lambda)
 +\frac{\widehat L_R}{pn}\,K_{\Pi,\infty}(\Lambda)
 \right\},
\label{eq:population-path-radius}
\end{equation}
which matches the empirical bound $U_R$ in \eqref{eq:reference-envelope} up to
universal constants and the replacement of $\widehat p$ by $p$. For the projection bias, note that adding an eigenvector reduces
$\ell_2$ error across actions but need not decrease the entrywise $\ell_\infty$
error monotonically. We therefore take the monotone envelope over all retained
ranks at or above $R$,
\begin{equation*}
\beta_R(\mathbf M)
:=\max_{\substack{R'\in\widehat{\mathcal R}\\R'\ge R}}
 \sup_{\boldsymbol q\in\Pi}
 \left\|\sum_{f=1}^2 (\widehat{\mathbf P}_{f^c,R'}-\mathbf I_n)
 \mathbf M_f\boldsymbol q_f\right\|_\infty.
\end{equation*}
In particular, $\beta_n(\mathbf M)=0$ because $\widehat{\mathbf P}_{f,n}=\mathbf I_n$,
whereas a smaller rank can achieve a better trade-off whenever the reduction
in $\psi_R$ outweighs $\beta_R(\mathbf M)$. The following finite-sample oracle inequality shows that our selection rule attains the best trade-off between projection bias and sampling error over the candidate ranks, up to a universal constant.

\begin{theorem}[Adaptive oracle inequality]
\label{thm:pathwise-oracle}
Assume the model \eqref{eq:observation-model}
and \Cref{assm:noise} with $\Gamma\ge B+\sigma$. Let \(\Pi\subseteq\Delta_m\) be compact and
convex, with profile complexities
\((K_{\Pi,2},K_{\Pi,\infty})\), and let \(\widehat R,\widehat{\boldsymbol x}\)
be the outputs of \cref{alg:leverage-safe-projection}. Suppose
\begin{equation}
p\ge C\frac{\log d}{nm}
\label{eq:oracle-sampling-condition}
\end{equation}
for a sufficiently large universal constant $C>0$. With probability at least
\(1-\delta-Cd^{-12}\) over the data and the column split, the following bound
holds for every number of sign draws $N_{\rm boot}\ge1$, every
$0<\zeta_{\rm boot}<1$, and every realization of the signs:
\begin{equation}
\Reg_{\mathbf M}(\widehat{\boldsymbol x})
\lesssim\inf_{R\in\widehat{\mathcal R}}
 \{\beta_R(\mathbf M)+\psi_R\}.
\label{eq:pathwise-regret-oracle}
\end{equation}
\end{theorem}
Condition \eqref{eq:oracle-sampling-condition} is mild, as it only
needs $O(\log d)$ expected observations so that
$\widehat p$ estimates $p$ within a constant factor. Note that the analytical bound $U_R$ itself can achieve the same oracle rate,
but it is too conservative in finite samples (\cref{sec:synthetic}). A
standard bootstrap radius can be much tighter, yet its oracle guarantee
usually depends on asymptotic validity. In contrast, our paired half-sample
rule \eqref{eq:resampled-radius} adapts $\widehat\psi_R$ to the empirical
noise level and retains the finite-sample oracle bound without such
asymptotic assumptions.

\subsection{Regret under low-rank structure}
\label{sec:learned-subspace}
Let $\boldsymbol a_j$ denote column $j$ of $\mathbf A$ in
\eqref{eq:factor-model}. Since $\mathbf U^\top\mathbf U=\mathbf I_{r_\star}$,
$\mathbf M$ and $\mathbf A$ have the same nonzero singular values,
with $\sigma_1(\mathbf A)\ge\cdots\ge\sigma_{r_\star}(\mathbf A)>0$.
We measure how widely the signal is distributed and how unequal its
singular values are by
\begin{equation}
\begin{aligned}
\mu(\mathbf M)
:=\max\left\{
\frac n{r_\star}\|\mathbf U\|_{2,\infty}^2,
\frac m{r_\star}\max_{j\in[m]}\boldsymbol a_j^\top
 (\mathbf A\mathbf A^\top)^{-1}\boldsymbol a_j,
\frac{nm\|\mathbf U\mathbf A\|_{\max}^2}{\|\mathbf A\|_F^2}
\right\},\quad \kappa(\mathbf M)&:=\frac{\sigma_1(\mathbf A)}{\sigma_{r_\star}(\mathbf A)}.
\end{aligned}
\label{eq:full-matrix-geometry}
\end{equation}
The three components of $\mu(\mathbf M)$ control concentration on
actions, scenarios, and individual entries, respectively, and
$\kappa(\mathbf M)$ prevents a weak action direction from being
overwhelmed by the strongest one. For brevity, we assume $\mu(\mathbf M)\vee \kappa(\mathbf M) \lesssim  1$, and general results can be found in \Cref{app:general-subspace,cor:full-library-guarantee}
with explicit dependence on $\mu(\mathbf M)$ and $\kappa(\mathbf M)$. Similar incoherence conditions are widely
used in low-rank matrix literature
\citep{ma2020implicit,chen2020noisy,cai2021subspace, lyu2023estimation, lyu2026clustering}.

\begin{theorem}[Low-rank regret bound]
\label{thm:adaptive-projected}
Assume  the model in
\cref{sec:problem} and \Cref{assm:noise} with \(\Gamma\ge B+\sigma\), the factorization in
\eqref{eq:factor-model}, and \(r_\star\le R_{\max}\le n\).
Suppose that \(\mu(\mathbf M)\) and \(\kappa(\mathbf M)\) are bounded by
fixed constants. Let $(K_{\Pi,2},K_{\Pi,\infty})$ be profile
complexities of $\Pi$ (\cref{def:profile-complexities}), and let
\(\widehat{\boldsymbol x}\) be the allocation from
\cref{alg:leverage-safe-projection}. If
$n\ge Cr_\star\log^2 d$, $m\ge Cr_\star\log^4 d$, and
\begin{equation}
p\ge C\left(r_\star+\frac{nm\sigma^2}{\sigma_{r_\star}^2(\mathbf A)}\right)
\max\left\{
\frac{\log^2 d}{\sqrt{nm}},\frac{\log^3 d}{m}\right\},
\label{eq:main-pca-sampling}
\end{equation}
then with probability at least \(1-\delta-Cd^{-10}\), both reconstruction ranks
satisfy \(\check r_f=r_\star\), {projection rank} \(r_\star\) is retained, and
for every realization of the bootstrap signs,
\begin{equation}
\Reg_{\mathbf M}(\widehat{\boldsymbol x})
\lesssim\min\left\{
\Gamma\left[\frac{K_{\Pi,2}(\Lambda)}{\sqrt p}
                  +\frac{K_{\Pi,\infty}(\Lambda)}p\right],
\Gamma\left[\sqrt{\frac{r_\star}{pn}}K_{\Pi,2}(\Lambda)
                  +\frac{r_\star K_{\Pi,\infty}(\Lambda)}{pn}\right]
 +\varepsilon_{\mathbf M}B_\Pi\sqrt{\bar L}\right\}.
\label{eq:main-adaptive-regret}
\end{equation}
Here
\begin{align}
\varepsilon_{\mathbf M}:={}&
\frac{r_\star\log d}{p\sqrt{nm}}
+\sqrt{\frac{r_\star\log d}{pm}}
+\frac{\sigma^2}{\sigma_{r_\star}^2(\mathbf A)}
 \frac{\sqrt{nm}\log d}{p}
+\frac{\sigma}{\sigma_{r_\star}(\mathbf A)}
 \sqrt{\frac{n\log d}{p}},
\label{eq:main-pca-error}
\end{align}
and
\[
B_\Pi:=\frac1{\sqrt n}\sup_{\boldsymbol q\in\Pi}
 \sum_{f=1}^2\|\mathbf M_f\boldsymbol q_f\|_2\le B.
\]
The constant \(C\) is sufficiently large and depends only on the
incoherence and condition-number bounds.
\end{theorem}
We make two comments on the condition
\eqref{eq:main-pca-sampling}. First, $r_\star$ accounts for fluctuations
from missing evaluations, while
$nm\sigma^2/\sigma_{r_\star}^2(\mathbf A)$ reflects noise relative to
the weakest action direction. The condition matches the
subspace recovery condition of
\citet[Theorem~1]{cai2021subspace} up to logarithmic factors, whereas
our stronger logarithmic margins ensure reliable
estimation of HeteroPCA's reconstruction rank.
Second, if $r_\star$ and $nm\sigma^2/\sigma_{r_\star}^2(\mathbf A)$ remain
bounded and $m\gg n\log^4 d$, the condition allows $p\ll1/n$:
each scenario column receives fewer than one evaluation on
average, yet observations across scenarios can still identify
the common action subspace.
\citet{cai2021subspace} established this distinction between
subspace estimation and matrix recovery. Our result translates
the subspace guarantee into vanishing allocation regret when
the profile-dependent sampling terms and projection cost in
\eqref{eq:main-adaptive-regret} vanish.

Regarding the two terms inside the minimum in the regret bound \eqref{eq:main-adaptive-regret}, the first term is the bound for the unprojected estimate, and the second
is the bound for the projected estimate at rank $r_\star$, which projects
onto the estimated rank-$r_\star$ action subspace. When $K_{\Pi,\infty}(\Lambda)
\lesssim\sqrt p\,K_{\Pi,2}(\Lambda)$, pooling information
across actions reduces the sampling component of the bound
by a factor of order $\sqrt{n/r_\star}$. The additional term
$B_\Pi\varepsilon_{\mathbf M}\sqrt{\bar L}$ accounts for estimation error of the subspace $\operatorname{col}(\mathbf{U})$.  Our adaptive procedure retains the
regret guarantee of the unprojected estimate up to constants when the subspace
is difficult to estimate. When the subspace-estimation cost is
smaller than the sampling error saved by projection, it exploits
the low-rank structure to obtain a sharper guarantee.

To further interpret \eqref{eq:main-adaptive-regret}, consider
the regime in which $n,m\to\infty$, $r_\star$ and $\Gamma$
are bounded, $\sigma_{r_\star}(\mathbf A)\asymp\sqrt{nm}$,
$\log(1/\delta)=O(\log d)$, and $R_{\max}=O(\log d)$.
We then have $\bar L=O(\log^2d)$
and $\Lambda=O(\log d)$.
Under the conditions of \cref{thm:adaptive-projected},
the second term in the minimum yields
\begin{equation}
\Reg_{\mathbf M}(\widehat{\boldsymbol x})
\lesssim\Gamma\left\{
\frac{K_{\Pi,2}(\Lambda)}{\sqrt{pn}}
+\frac{K_{\Pi,\infty}(\Lambda)}{pn}\right\}
+\widetilde O\!\left(
\frac1{p\sqrt{nm}}+\frac1{\sqrt{pm}}\right).
\label{eq:general-canonical-rate}
\end{equation}
This regret bound is of smaller order than that for the
unprojected estimate, so the second term determines the
minimum in \eqref{eq:main-adaptive-regret}, provided that
\[
p\gg\frac{\log^4 d}{nm\,K_{\Pi,2}(\Lambda)^2},
\qquad
m\gg\frac{\log^3 d}{K_{\Pi,2}(\Lambda)^2}.
\]
These conditions make the cost of estimating the action
subspace negligible relative to the error of the unprojected estimate,
allowing the gain from pooling across actions to improve
the regret guarantee.
\begin{remark}[{Projection rank adaptation}]
\label{rem:dimension-adaptation}
The reconstruction ranks \(\check r_f\) determine the diagonal updates,
whereas \(\widehat R\) determines the payoff map and may equal
\(n\). { The procedure chooses the {projection rank} for the decision;
it need not recover the matrix rank. In particular,
\cref{thm:adaptive-projected} evaluates the oracle comparison at
\(R=r_\star\) without requiring \(\widehat R=r_\star\). Other retained {projection ranks}
may offer a better bias--variance trade-off.} When \(R_{\max}=r_\star\), the
subspace-estimation term in \eqref{eq:main-adaptive-regret} can be
replaced by \(C B_\Pi\sqrt {r_\star}\,\varepsilon_{\mathbf M}\)
(\cref{app:signal-cap-proof}).
\end{remark}

\subsection{Sampling error for structured ambiguity sets}
\label{sec:ambiguity-library}

The regret bound in \cref{thm:adaptive-projected} applies to any ambiguity set
whose profile complexities can be bounded, and these complexities determine
its sampling-error terms. We evaluate them for the three classes of ambiguity
sets arising in \cref{subsec:operational-examples}, and examine how the spread
of the profiles across scenarios affects the accuracy of an allocation.

The first class is the convex hull in \eqref{eq:finite-profile-pi}, whose
generating profiles may have overlapping supports of different sizes. This construction is standard
in robust stochastic optimization \citep{shapiro2002minimax,zhu2009worst}.
Its complexities depend on the \emph{effective numbers of scenarios}
\begin{equation}
s_2(\Pi):=\Bigl(\sup_{\boldsymbol q\in\Pi}\|\boldsymbol q\|_2^2\Bigr)^{-1},
\qquad
s_\infty(\Pi):=\Bigl(\sup_{\boldsymbol q\in\Pi}\|\boldsymbol q\|_\infty\Bigr)^{-1},
\label{eq:effective-count-profile}
\end{equation}
both of which equal $s$ when every generating profile is uniform on $s$
scenarios.

The other two classes are the KL and Pearson neighborhoods in
\eqref{eq:kl-mixture-class} and \eqref{eq:pearson-mixture-class}.

\begin{proposition}[Profile complexities of three classes]
\label{prop:profile-library}
Each pair in \cref{tab:profile-complexities} gives profile complexities for
its ambiguity set. The Pearson pair also applies to every compact convex
subset of $\Pi_{\chi^2}(\rho;\mathbf Q)$.
\end{proposition}

\begin{table}[t]
\centering
\caption{Profile complexities of three classes of ambiguity sets, for $t\ge1$
(\cref{prop:profile-library}). Here
$\boldsymbol q_0:=\mathbf Q\boldsymbol\pi_0$. The last column applies when each $\boldsymbol q^{(k)}$ is
uniform on at least $s$ scenarios, with disjoint supports for the two
divergence classes.}
\label{tab:profile-complexities}
\begingroup\small
\renewcommand{\arraystretch}{1.5}
\begin{tabular}{@{}llll@{}}
\toprule
Ambiguity set & & General case & Uniform clusters\\
\midrule
Convex hull \eqref{eq:finite-profile-pi}
 & $K_{\Pi,2}(t)$
 & $\sqrt{(t+\log K)/\{2s_2(\Pi)\}}$
 & $\sqrt{(t+\log K)/(2s)}$\\
 & $K_{\Pi,\infty}(t)$
 & $(t+\log K)/\{4s_\infty(\Pi)\}$
 & $(t+\log K)/(4s)$\\
\addlinespace
KL \eqref{eq:kl-mixture-class}, $\rho\le1$
 & $K_{\Pi,2}(t)$
 & $\sqrt{2t}\,\|\boldsymbol q_0\|_2
    +2\sqrt{\rho t}\,\max_{k\in[K]}\|\boldsymbol q^{(k)}-\boldsymbol q_0\|_2$
 & $(1+2\sqrt\rho)\sqrt{2t/s}$\\
 & $K_{\Pi,\infty}(t)$
 & $\frac t2\|\boldsymbol q_0\|_\infty
    +\sqrt\rho\,t\max_{k\in[K]}\|\boldsymbol q^{(k)}-\boldsymbol q_0\|_\infty$
 & $(\frac12+\sqrt\rho)\,t/s$\\
\addlinespace
Pearson \eqref{eq:pearson-mixture-class}, $\rho\ge0$
 & $K_{\Pi,2}(t)$
 & $\sqrt{2t}\,\{\|\boldsymbol q_0\|_2^2
    +\rho\sum_{k\in[K]}\pi_{0k}\|\boldsymbol q^{(k)}-\boldsymbol q_0\|_2^2\}^{1/2}$
 & $\sqrt{2\max\{1,\rho\}\,t/s}$\\
 & $K_{\Pi,\infty}(t)$
 & $\frac t2\max_{j\in[m]}\{q_{0j}^2
    +\rho\sum_{k\in[K]}\pi_{0k}(q^{(k)}_j-q_{0j})^2\}^{1/2}$
 & $\sqrt{\max\{1,\rho\}}\,t/(2s)$\\
\bottomrule
\end{tabular}
\endgroup
\end{table}

\emph{Effective numbers of scenarios.} For a convex hull, the number of
profiles enters only through $\log K$. The reciprocal of $s_2(\Pi)$ controls
the variance of weighted averages, and the reciprocal of $s_\infty(\Pi)$
controls the contribution of the largest scenario weight. The sampling error
therefore depends on these counts rather than on the total number of
scenarios. It worth noting that the dependence on the first count is unavoidable.
For any pair of profile complexities for $\Pi$, we have $K_{\Pi,2}(\Lambda)^2\ge\Lambda/[16s_2(\Pi)]$
(\cref{lem:variance-complexity-floor} in \cref{app:decision-proofs}). A single profile that concentrates its
weight on few scenarios thus limits the averaging available within each
action, even when the evaluations cover many other scenarios. For crop variety allocation, a
climate forecast that assigns a high probability to a scarce class of hot,
dry trial environments lowers both counts. Adding hot, dry environments raises
them, and trials in the other classes still help estimate the common action
subspace.

\emph{Uncertain proportions.} For both divergence classes, each complexity
combines a term for the reference profile with a term that grows with the
radius and with the departures of the components from the reference mixture.
For uniform components on disjoint clusters, both classes retain the $s^{-1/2}$
and $s^{-1}$ dependence at fixed radii within the ranges in
\cref{tab:profile-complexities}. The KL pair depends on the
largest departure of a component. For staffing configuration, the surge regime has few
recorded days, so its departure from the reference mixture is large even when
its reference frequency is small. Adding distinct surge days to the simulation
record reduces this departure, whereas repeating simulations of recorded days
does not.

\emph{Allocating a question budget.} The Pearson pair instead averages the
squared departures under the reference proportions. For traffic allocation among LLMs, component
$k$ is the uniform distribution on a benchmark of $s_k$ questions, the
benchmarks are disjoint, and the pair becomes
\begin{equation}
 K_{\Pi,2}(t)
 =\sqrt{2t\sum_{k\in[K]}
       \frac{\pi_{0k}^2+\rho\pi_{0k}(1-\pi_{0k})}{s_k}},
 \qquad
 K_{\Pi,\infty}(t)
 =\frac t2\max_{k\in[K]}
 \frac{\sqrt{\pi_{0k}^2+\rho\pi_{0k}(1-\pi_{0k})}}{s_k}.
 \label{eq:routing-complexities}
\end{equation}
A small benchmark with a large reference proportion makes both complexities large.
For a fixed total number of questions, both are minimized over positive real
benchmark sizes by sizes proportional to
$\{\pi_{0k}^2+\rho\pi_{0k}(1-\pi_{0k})\}^{1/2}$
(\cref{app:structured-divergence}). At $\rho=0$, this rule allocates
questions according to the reference proportions. For $\rho>0$, tasks with
smaller reference proportions receive more questions per unit of reference workload.

\subsection{Minimax regret for uniform cluster profiles}
\label{sec:joint-minimax}

We next show that our procedure achieves the minimax regret rate,
up to logarithmic factors, for a class of low-rank allocation
problems whose ambiguity sets are convex hulls of uniform cluster profiles.
To this end, let $n\ge4$ and consider $K$ disjoint
clusters $S_1,\ldots,S_K\subseteq[m]$, each containing $s$
scenarios, where $K\ge2$, $s\ge1$, and $Ks\le m/2$.
Write $S:=\bigcup_{k=1}^K S_k$ and take
\begin{equation}
 \mathcal X=\Delta_n,\qquad h=0,\qquad
 \Pi:=\operatorname{conv}\{\boldsymbol q^{(1)},\ldots,
                            \boldsymbol q^{(K)}\},\qquad
 q_j^{(k)}:=\frac{\ind\{j\in S_k\}}s.
 \label{eq:joint-minimax-decision}
\end{equation}
Each generating profile assigns equal weight to the scenarios in one cluster.
The robust allocation thus maximizes the minimum average payoff
across the $K$ clusters.
The condition $Ks\le m/2$ leaves at least half of the scenarios outside
the clusters. They receive no weight under $\Pi$ but still inform the
action subspace.

Fix a payoff scale $B>0$, a noise proxy $\sigma\ge2B$,
and constants $\bar r\ge1$, $c_0>0$, and $C_0>0$, with
$\bar r$ an integer satisfying $\bar r\le n\wedge m$ and
$c_0$ sufficiently small. Throughout the minimax analysis,
$\bar r,c_0,C_0$ are fixed, and $C$ and the implicit constants
in upper bounds may depend on them. We consider the class of payoff matrices
\begin{equation}
 \begin{split}
 \mathcal M_{\bar r}:=\bigg\{\mathbf M\in\R^{n\times m}:\;&
 1\le\operatorname{rank}(\mathbf M)\le\bar r,\quad
 \|\mathbf M\|_{\max}\le B,\quad
 \sigma_{\operatorname{rank}(\mathbf M)}(\mathbf M)
       \ge c_0B\sqrt{\frac{nm}{\bar r}}\bigg\}.
 \end{split}
 \label{eq:joint-minimax-model-class}
\end{equation}
Let $\mathcal P_{\bar r}$ contain all observation laws satisfying
\eqref{eq:observation-model} and \eqref{eq:subgaussian-noise}, with
$\mathbf M\in\mathcal M_{\bar r}$.  Throughout, $\E_P$ also averages over any internal randomization of
the estimator. We have the following result:

\begin{theorem}[Minimax regret lower bound]
\label{thm:joint-minimax}
On $\mathcal P_{\bar r}$ with the decision problem
\eqref{eq:joint-minimax-decision}, there is a universal constant $c>0$
such that, for every $p\in(0,1]$,
\begin{equation}
 \begin{aligned}
\inf_{\widetilde{\boldsymbol x}}
   \sup_{P\in\mathcal P_{\bar r}}
      \E_P\Reg_{\mathbf M}(\widetilde{\boldsymbol x})\ge c\Bigg[B\wedge\Bigg\{
 \sigma\sqrt{\frac{\log K}{pns}}
 +\sigma\sqrt{\frac{\log n}{pm}}
 +\min\left\{
 \sigma\sqrt{\frac{\log n}{ps}},\
 \frac{\sigma^2}{B}\frac{\sqrt{\log n}}{p\sqrt{nm}}\right\}
 \Bigg\}\Bigg].
 \end{aligned}
 \label{eq:joint-minimax-lower}
\end{equation}
\end{theorem}

The main difficulty in establishing the regret lower bound \eqref{eq:joint-minimax-lower} is
that cluster averages can identify the optimal allocation even
when the action subspace is difficult to estimate.
Our proof uses rank-one payoff matrices with two-point outcomes and a
mixture argument related to \citet{cai2021subspace}, while retaining the information available
from cluster averages. The minimum in
\eqref{eq:joint-minimax-lower} reflects these two ways of learning
the allocation: estimating cluster payoffs or learning the shared
low-rank structure. The first term reflects
uncertainty about the worst-cluster payoff, with $pns$ expected
evaluations in each of the $K$ clusters. The second reflects
uncertainty about the best action, with $pm$ expected evaluations
per action.

Specializing \cref{thm:adaptive-projected} to convex hulls of uniform
cluster profiles yields an upper bound that matches
\eqref{eq:joint-minimax-lower} up to logarithmic factors.

\begin{corollary}[Minimax optimality up to logarithmic factors]
\label{cor:joint-minimax-match}
{ Under the setup of \cref{thm:joint-minimax}, run
\cref{alg:leverage-safe-projection} with}
$\Gamma=B+\sigma$, $\delta=d^{-3}$,
$\bar r\le R_{\max}\le\min\{n,C_0\log d\}$, and the profile
complexities
$K_{\Pi,2}(t)=\sqrt{(t+\log K)/(2s)}$ and
$K_{\Pi,\infty}(t)=(t+\log K)/(4s)$ from the first row of
\cref{tab:profile-complexities}, with $s_2(\Pi)=s_\infty(\Pi)=s$.
For sufficiently large $C$, assume
$n\ge C\log^2d$ and $m\ge C\log^4d$.
Then, for every $p\in(0,1]$,
\begin{equation}
 \begin{aligned}
 &\sup_{P\in\mathcal P_{\bar r}}
       \E_P\Reg_{\mathbf M}(\widehat{\boldsymbol x})\lesssim B\wedge \log^2 d\Bigg[
 \sigma\sqrt{\frac{\log K}{pns}}
 +\sigma\sqrt{\frac{\log n}{pm}}+\min\left\{
 \sigma\sqrt{\frac{\log n}{ps}},\
 \frac{\sigma^2}{B}\frac{\sqrt{\log n}}{p\sqrt{nm}}\right\}
 \Bigg].
 \end{aligned}
 \label{eq:joint-minimax-match}
\end{equation}
\end{corollary}
The dependence on $s$ quantifies the benefit of the structure
of $\Pi$: averaging over $s$ scenarios reduces the first regret
term by a factor of $\sqrt s$ relative to a single-scenario
profile. For comparison, classical noisy matrix completion bounds
scale as $\sigma/\sqrt{p(n\wedge m)}$ in normalized
Frobenius norm, up to logarithmic factors
\citep[Corollary~2]{koltchinskii2011nuclear}.
When $m\ge n$, this rate depends on $pn$, whereas the first
regret term depends on $pns$. Our algorithm can therefore
yield vanishing regret even when the classical matrix completion error
rate does not vanish.

\subsection{Vanishing regret without consistent matrix recovery}
\label{sec:decision-separation}

We next show that our procedure can achieve vanishing expected
regret while the minimax risk for estimating $\mathbf M$ in
normalized squared Frobenius loss remains bounded away from zero.
We use the matrix class $\mathcal M_{\bar r}$ in
\eqref{eq:joint-minimax-model-class} and the corresponding class
$\mathcal P_{\bar r}$ of observation laws satisfying
\eqref{eq:observation-model} and \eqref{eq:subgaussian-noise}.
For the allocation problem, take $\mathcal X=\Delta_n$ and $h=0$,
and let $\Pi\subseteq\Delta_m$ be nonempty, compact, convex,
independent of the evaluation data, and equipped with profile
complexities. We also consider estimation of the submatrix $\mathbf M_{\cdot,S}$,
where
\[
 S:=\bigcup_{\boldsymbol q\in\Pi}\operatorname{supp}(\boldsymbol q)
  =\{j\in[m]:q_j>0\text{ for some }\boldsymbol q\in\Pi\}.
\]
Since $\mathbf M\boldsymbol q=\mathbf M_{\cdot,S}\boldsymbol q_S$
for every $\boldsymbol q\in\Pi$, this submatrix contains all columns
that enter the allocation objective.

\begin{theorem}[Decision consistency without matrix recovery]
\label{thm:decision-separation-main}
Fix $B>0$, $\sigma\ge2B$, $C_0>0$, a positive integer $\bar r$,
and a sufficiently small constant $c_0>0$.
{ Run \cref{alg:leverage-safe-projection} with} $\Gamma=B+\sigma$,
$\delta=d^{-3}$, the profile complexities for $\Pi$, and
$\bar r\le R_{\max}\le\min\{n,C_0\log d\}$.
For sufficiently large $C$, assume
$n\ge C\log^2d$ and $m\ge C\log^4d$.
Consider a regime in which
$n\to\infty$, $K_{\Pi,2}(\Lambda)\to0$, and
$K_{\Pi,\infty}(\Lambda)\to0$.
{ Suppose that
\begin{equation}
 \max\left\{
 \frac{\log^2d}{\sqrt{nm}},
 \frac{K_{\Pi,2}(\Lambda)^2}{n},
 \frac{K_{\Pi,\infty}(\Lambda)}{n}
 \right\}
 \ll p\lesssim\frac1n.
 \label{eq:decision-separation-window}
\end{equation}}
Then the following hold.
\begin{enumerate}[label=(\roman*),leftmargin=*,itemsep=4pt,topsep=4pt,parsep=0pt]
\item \emph{The allocation is learnable.} The procedure satisfies
\[
 \sup_{P\in\mathcal P_{\bar r}}
 \E_P\Reg_{\mathbf M}(\widehat{\boldsymbol x})
 \longrightarrow0.
\]
\item \emph{Uniformly consistent matrix recovery is impossible.}
There exists a constant $c>0$, depending on $B$ and the
constant implicit in $p\lesssim n^{-1}$, such that, for all
sufficiently large $n$,
\begin{equation}
 \inf_{\widetilde{\mathbf M}}
 \sup_{P\in\mathcal P_{\bar r}}
 \frac{\E_P\|\widetilde{\mathbf M}-\mathbf M\|_F^2}{nm}
 \ge c,
 \label{eq:decision-separation-matrix}
\end{equation}
and
\begin{equation}
 \inf_{\widetilde{\mathbf M}_{\cdot,S}}
 \sup_{P\in\mathcal P_{\bar r}}
 \frac{\E_P\|\widetilde{\mathbf M}_{\cdot,S}
                 -\mathbf M_{\cdot,S}\|_F^2}{n|S|}
 \ge c.
 \label{eq:decision-separation-recovery}
\end{equation}
\item \emph{Limits of using either set alone.}
Let $\mathcal D_S$ be the set of randomized allocation rules that depend
on the data only through the mask $\boldsymbol\Omega$ and the evaluations
$\{X_{ij}:i\in[n],\,j\in S\}$. Define $\mathcal D_{S^c}$ in the same way
with $S^c:=[m]\setminus S$ in place of $S$. For every $p\in(0,1]$,
\begin{equation}
 \inf_{\widetilde{\boldsymbol x}\in\mathcal D_S}
 \sup_{P\in\mathcal P_{\bar r}}
 \E_P\Reg_{\mathbf M}(\widetilde{\boldsymbol x})
 \ge\frac B4(1-p)^{2|S|},
 \qquad
 \inf_{\widetilde{\boldsymbol x}\in\mathcal D_{S^c}}
 \sup_{P\in\mathcal P_{\bar r}}
 \E_P\Reg_{\mathbf M}(\widetilde{\boldsymbol x})
 \ge\frac B4.
 \label{eq:decision-separation-restricted}
\end{equation}
If $|S|\lesssim n$, the right-hand side of the first bound stays bounded
away from zero under \eqref{eq:decision-separation-window}.
\end{enumerate}
\end{theorem}

The loss in \eqref{eq:decision-separation-matrix} is the
normalized squared Frobenius loss used in noisy matrix completion
\citep{koltchinskii2011nuclear}.
When $p\lesssim n^{-1}$, each column is completely unobserved
with probability $(1-p)^n$, which stays bounded away from zero.
Even knowledge of the action subspace does not determine the
coordinates of an unobserved column in that subspace.
The lower bounds on $p$ in
\eqref{eq:decision-separation-window} nevertheless allow
estimation of the action subspace and the linear
combinations $\mathbf M\boldsymbol q$ needed for the allocation.
The submatrix bound \eqref{eq:decision-separation-recovery}
shows that consistent estimation remains impossible even when
restricted to the columns entering these linear combinations.

When $|S|\lesssim n$, part (iii) rules out uniformly vanishing
expected regret for rules that use evaluations only from \(S\) or only from \(S^c\).
The allocation rule based on the unprojected estimate belongs to $\mathcal D_S$, as does any rule that
averages each action's evaluations over the scenarios in $S$.
When $|S|\lesssim n$ and $p\lesssim n^{-1}$, an action has no evaluation in
$S$ with probability bounded away from zero. The evaluations of the
remaining scenarios identify the action subspace but not the payoff map
within it: in the proof, they cannot distinguish a payoff map equal to
$\boldsymbol u$ on $\Pi$ from one equal to $-\boldsymbol u$.
The theorem thus separates two tasks, not two methods. An allocation
computed from a completed matrix also uses both sets of evaluations and
may have small regret in this regime. We do not analyze whether such rules attain the rate
in \cref{thm:joint-minimax}.

For the ambiguity set defined in
\eqref{eq:joint-minimax-decision}, the condition
\eqref{eq:decision-separation-window} reduces to
\[
 \max\left\{
 \frac{\log^2d}{\sqrt{nm}},
 \frac{\log d}{ns}
 \right\}
 \ll p\lesssim\frac1n.
\]
This range is nonempty when
$m\gg n\log^4d$ and $s\gg\log d$.
If also $Ks\lesssim n$, then $|S|=Ks\lesssim n$ and part (iii)
applies: no rule in $\mathcal D_S$ has uniformly vanishing expected regret.
Within this range, our procedure achieves vanishing expected
regret with a bounded expected number of observations per
column, while the minimax risks for estimating
$\mathbf M$ and $\mathbf M_{\cdot,S}$ remain bounded away
from zero.
The same range applies when only the cluster proportions are
uncertain. With $\Lambda\asymp\log d$, the last column of
\cref{tab:profile-complexities} gives $K_{\Pi,2}(\Lambda)=O(\sqrt{\log d/s})$
and $K_{\Pi,\infty}(\Lambda)=O(\log d/s)$ for KL and Pearson neighborhoods of
uniform cluster mixtures with a fixed radius ($\rho\le1$ for KL). The weighted
averages needed for allocation can thus be learned even when the individual
scenario payoffs cannot be recovered consistently.

%%% BEGIN numerical study
\section{Numerical experiments}
\label{sec:synthetic}

This section shows what each step of the proposed method contributes and when the method helps. We use synthetic payoff matrices, for which the regret of every allocation can be computed exactly. \Cref{subsec:synthetic-design} describes the base setting, implementation, and benchmarks. \Cref{subsec:synthetic-components} changes one component of the method at a time. \Cref{subsec:synthetic-curves} changes one feature of the problem at a time and compares the method with the benchmarks. \Cref{app:synthetic} lists all settings and gives further results.

\subsection{Experimental design}
\label{subsec:synthetic-design}

The decision problem is that of \cref{sec:joint-minimax}. We take $\mathcal X=\Delta_n$, $h=0$, and $\Pi$ to be the convex hull of the uniform profiles on $K$ disjoint clusters of $s$ scenarios. The robust allocation thus maximizes the smallest cluster mean of the payoff. The payoff matrix is $\mathbf M:=\mathbf L\mathbf C$, where $\mathbf L\in\R^{n\times r_\star}$ has independent standard normal entries. Outside the clusters, coordinate $\ell\in[r_\star]$ of each column of $\mathbf C$ is an independent normal variable with mean zero and standard deviation $\kappa^{-(\ell-1)/(r_\star-1)}$.  In cluster $k$, the column is $\alpha\boldsymbol e_1+\beta\boldsymbol d_k+0.3\boldsymbol z_j$, where $\boldsymbol z_j$ is standard normal and $\boldsymbol d_1,\ldots,\boldsymbol d_K$ are unit vectors equally spaced on the circle spanned by $\boldsymbol e_2$ and $\boldsymbol e_3$. The clusters thus share a level along the strongest direction and differ along two weaker ones. We scale $\mathbf M$ to mean square one, add independent normal noise, and observe each entry independently with probability $p$.

The base setting has $n=50$, $m=20{,}000$, $r_\star=3$, $\kappa=3$, $K=4$, $s=25$, $\alpha=0.5$, $\beta=1$, noise variance one and $p=0.16$. Its signal-to-noise ratio (SNR), the mean square of $\mathbf M$ divided by the noise variance, is thus one. In expectation, a scenario has $pn=8$ evaluations, and an action has $ps=4$ evaluations in a cluster. The other settings change one or more of these features, the noise distribution, or the structure of $\mathbf M$. \Cref{app:synthetic} lists all 94 settings and reports the regret in each of them. Each setting has 100 or 200 data sets, each with a new payoff matrix.

We run \cref{alg:heteropca-reconstruction,alg:leverage-safe-projection} with the reconstruction rank in \eqref{eq:reconstruction-rank}, $T=\lceil5\log d\rceil$ iterations, $R_{\max}=12$, and $\delta=0.05$. The bootstrap uses the 95th percentile of 100 sign draws. We set $\Gamma=B+\sigma$, where $B:=\max_{i\in[n],\,j\in[m]}|M_{ij}|$ and $\sigma$ is the noise standard deviation.

Three benchmarks estimate the payoff map without selecting a projection rank. The unprojected estimate is the identity candidate of \cref{alg:leverage-safe-projection}; it isolates the effect of projection. It divides each action's observed sum in a cluster by the cluster size times the empirical observation rate $\widehat p$. The sample mean divides the same sum by the action's number of observed evaluations in the cluster. Soft-impute completes the matrix by nuclear-norm penalized least squares, and the allocation uses the completed matrix. We tune its penalty in two ways. Entry tuning minimizes the held-out error of the entries, the usual criterion for matrix completion. Payoff-map tuning minimizes the held-out error of the payoff map, the object that determines the allocation. We also report the data-free uniform allocation and the known-subspace estimator. The latter projects the unprojected estimate onto the true action subspace.
For a setting with $N$ data sets, let $D_b$ and $V_b^\star$ denote a method's regret and the optimal robust value on data set $b$. We report normalized regret as $\sum_{b=1}^N D_b/\sum_{b=1}^N V_b^\star$, the mean regret divided by the positive mean optimal value $V^\star:=N^{-1}\sum_{b=1}^N V_b^\star$. Averages across settings give each setting equal weight. All numerical regret values use this normalization. Soft-impute means use its available data sets; paired comparisons use the data sets shared by both methods and the mean optimal value on that subset. A difference is within Monte Carlo error when its 95\% interval contains zero. For an average of paired differences over several settings, we report a 95\% half-width that treats the settings as fixed and their data sets as independent.

The best fixed candidate in a setting is the projection rank among $1,\ldots,12$, or the unprojected estimate, with the lowest mean regret over that setting's data sets. The subspace is estimated separately on each data set. We select this benchmark retrospectively using the true payoffs to assess how our data-driven selection rule compares with the best fixed rank for each setting.

\subsection{Ablation studies}
\label{subsec:synthetic-components}

\begin{figure}[ht]
\centering
\includegraphics[width=\linewidth]{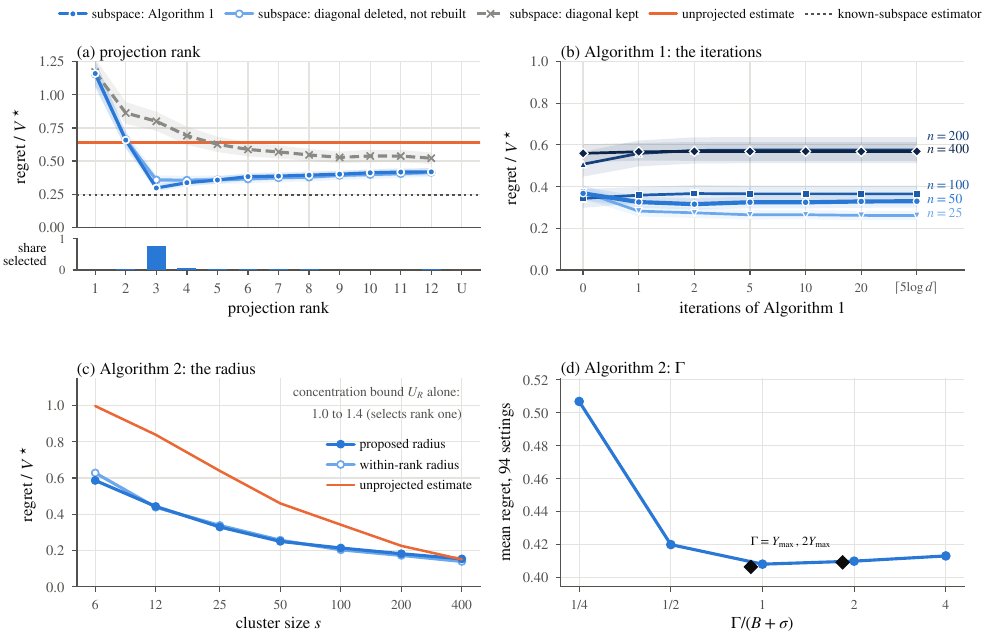}
\caption{What each step contributes. (a) Regret against the projection rank at the base setting for three action subspaces, and the share of data sets in which the proposed method selects each rank (U: the unprojected estimate). (b) Regret against the number of iterations of \cref{alg:heteropca-reconstruction}, with eight expected evaluations per scenario and 25 to 400 actions. (c) Regret against cluster size for the proposed radius and the within-rank radius $\min\{Q_{R,R}/2,U_R\}$. The unprojected estimate provides a benchmark; the annotation reports the range for $U_R$ alone. (d) Mean regret over the 94 settings against $\Gamma/(B+\sigma)$. Black diamonds show $\Gamma=Y_{\max}$ and $2Y_{\max}$, where $Y_{\max}$ is the largest absolute observed evaluation. Bands are 95\% Monte Carlo intervals.}
\label{fig:synthetic-components}
\end{figure}

Three choices in the method matter most for regret: the projection rank, the deletion of the observed Gram diagonal, and the bootstrap calibration of the noise radius. We change one component at a time and keep the data sets and bootstrap sign draws fixed. The column folds also stay fixed, except when we remove cross-fitting. \Cref{fig:synthetic-components} shows the effects on regret. Panel (a) uses the base setting, panel (b) varies its number of actions, and panel (c) varies its cluster size. Panel (d) averages over all 94 settings.

\emph{The projection rank.} At the base setting, a projection rank below that of $\mathbf M$ costs much more than one above it. Regret falls from 1.16 at rank one to 0.30 at rank three, the rank of $\mathbf M$, and then rises to only 0.42 at rank twelve (\cref{fig:synthetic-components}a). A rank that is too small discards a direction along which the clusters differ, while one that is too large only adds noise. The proposed method selects rank three in 76\% of the data sets of the base setting. Its regret there is 0.33, against 0.64 for the unprojected estimate and 0.24 for the known-subspace estimator. Across all 94 settings, it selects the rank of $\mathbf M$ in 58\% of the data sets.

\emph{The action subspace.} Deleting the observed Gram diagonal matters more than rebuilding it. At the base setting and projection rank three, keeping the observed diagonal gives a regret of 0.80, above the 0.64 of the unprojected estimate. Deleting the diagonal without rebuilding it ($T=0$) gives 0.36, and \cref{alg:heteropca-reconstruction} gives 0.30 (\cref{fig:synthetic-components}a). Rebuilding helps most with few actions (\cref{fig:synthetic-components}b). With eight expected evaluations per scenario and 25 actions, it lowers the regret of the proposed method from 0.37 to 0.26. With 50 to 400 actions it changes regret by at most 0.07. In these experiments, the regret under one iteration is comparable on average to that under the default $T=\lceil5\log d\rceil$ over all 94 settings.

\emph{The selection rule.} Without bootstrap calibration of the noise radius, the proposed method does no better on average than the uniform allocation. We compare three radii in the same selection rule: the concentration bound $U_R$; the within-rank radius $\min\{Q_{R,R}/2,U_R\}$, which uses only the half-samples at rank $R$; and the proposed radius \eqref{eq:resampled-radius}, which adds the cross-rank comparisons $Q_{r,R}$ with lower ranks $r<R$.

With the concentration bound $U_R$ alone as its radius, \cref{alg:leverage-safe-projection} selects rank one in every data set. Averaged over all 94 settings, its regret is 1.183, against 1.164 for the uniform allocation. The within-rank radius lowers this average to 0.415, and the proposed radius to 0.408. The cross-rank comparisons thus lower regret by $0.007\pm0.003$ on average. Their effect is within Monte Carlo error at every cluster size in \cref{fig:synthetic-components}(c), where the number of actions is 50. However, the gain averages $0.030\pm0.009$ over the 17 settings with 100 or more actions and $0.071\pm0.024$ over the three settings with 400 actions. The cap $U_R$ never binds.

In our experiments, the method with the proposed radius comes close to the best fixed candidate. Averaged over all 94 settings, its regret is 0.037 higher. The gap exceeds 0.10 in five settings, all with less than one expected evaluation per action in a cluster. One of them has one expected evaluation per scenario and 5{,}000 scenarios. There the proposed method also has higher regret than the unprojected estimate and the uniform allocation (1.43 against 1.21 and 1.11). The unprojected estimate is the best fixed candidate in only two settings, and the proposed method returns it in 14 of the 10,200 data sets.

\emph{Cross-fitting and tuning.} Cross-fitting is used in the analysis, but on average it does not lower regret in our experiments. Estimating one action subspace from all columns instead lowers regret by $0.037\pm0.014$, averaged over the ten settings in which we fit this variant (\cref{app:synthetic}).

On average, the method is not sensitive to $\Gamma$ unless $\Gamma$ is far below $B+\sigma$. Since the cap $U_R$ never binds, $\Gamma$ affects the proposed radius only through the cross-rank comparisons. Averaged over all 94 settings, the factor one gives the lowest regret among the tested multiples of $B+\sigma$ (\cref{fig:synthetic-components}d). Regret is 0.01 higher at half of this value, 0.10 higher at a quarter, and 0.002 and 0.005 higher at two and four times this value. With $\Gamma$ equal to $Y_{\max}$ or $2Y_{\max}$, where $Y_{\max}$ is the largest absolute observed evaluation, the average changes by less than 0.002. Changing the percentile, the number of sign draws, $\delta$, the leverage screen, or $R_{\max}$ within the ranges in \cref{app:synthetic} changes it by less than 0.004.

\subsection{Comparison with benchmarks}
\label{subsec:synthetic-curves}

\begin{figure}[t]
\centering
\includegraphics[width=\linewidth]{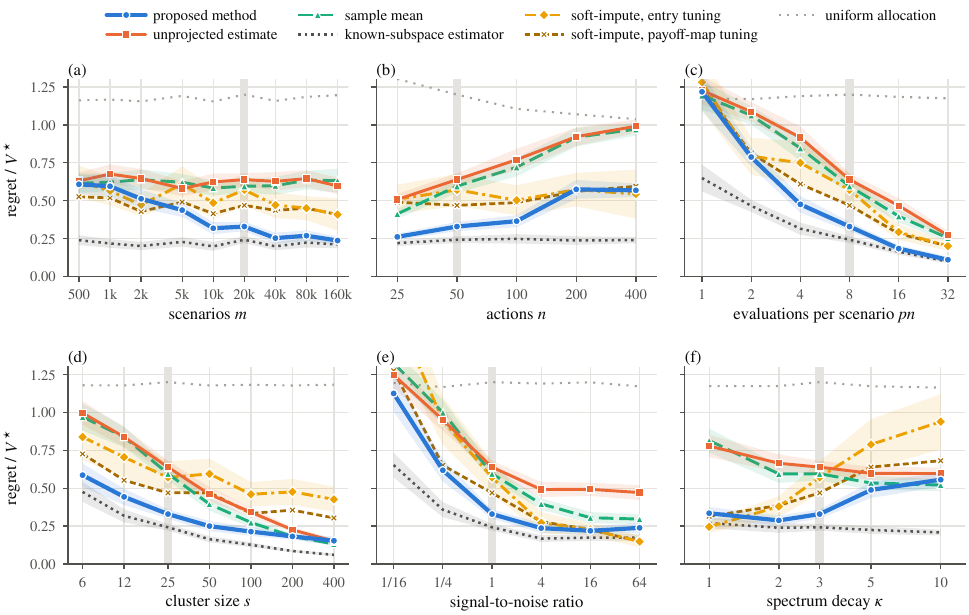}
\caption{Regret as one feature of the base setting changes, with 100 or 200 data sets per point (soft-impute: 20 to 50); the gray line marks the base value. Panel (b) keeps eight expected evaluations per scenario. Soft-impute appears under entry tuning and under payoff-map tuning. Bands are 95\% Monte Carlo intervals; none is drawn for payoff-map tuning or the uniform allocation.}
\label{fig:synthetic-curves}
\end{figure}

Across the settings in \cref{fig:synthetic-curves}, the proposed method
generally improves on the unprojected estimate, the sample mean, and soft-impute.
Projection helps most when each action has few evaluations in a cluster and
enough scenarios are available to estimate the action subspace.
Averaged over the 33 distinct settings in the figure, the regret of the proposed method is $0.245\pm0.012$ lower than that of the unprojected estimate and $0.208\pm0.013$ lower than that of the sample mean. Neither benchmark has lower regret beyond Monte Carlo error in any of these settings. Against soft-impute, the average reduction is $0.160\pm0.023$ under entry tuning and $0.085\pm0.020$ under payoff-map tuning.

\Cref{fig:synthetic-curves} reads most easily through the two branches of the regret bound in \cref{thm:adaptive-projected}. The unprojected branch depends on the evaluations of each action in a cluster. The projection branch reduces this error by up to $\sqrt{n/r_\star}$ but adds the error of the estimated action subspace, which shrinks as scenarios are added.

\emph{Scenarios and actions.} Adding scenarios has little effect on the unprojected estimate's regret. The proposed method's regret falls from 0.61 with 500 scenarios to within 0.05 of the known-subspace estimator with 80{,}000 or more scenarios (\cref{fig:synthetic-curves}a). With eight expected evaluations per scenario, adding actions lowers each action's expected number of evaluations in a cluster. The regret of the unprojected estimate then rises from 0.51 with 25 actions to 0.99 with 400. The known-subspace estimator's regret stays between 0.22 and 0.25 (\cref{fig:synthetic-curves}b). The proposed method lies between them. Its gain over the unprojected estimate is 0.25 with 25 actions and 0.42 with 400, while its gap to the known-subspace estimator widens from 0.04 to 0.33.

\emph{Evaluations, noise and spectrum.} More evaluations per scenario or per cluster generally lower regret for the data-based estimators (\cref{fig:synthetic-curves}c,d). The unprojected estimate gains more from larger clusters than the proposed method does: the gap between them shrinks from 0.41 with clusters of 6 scenarios to less than 0.01 with 400. Projection thus helps most when each action has few evaluations in a cluster. Lower noise also generally reduces their regret (\cref{fig:synthetic-curves}e). A steeper spectrum hurts the proposed method, because the clusters differ along the weakest direction, which is the hardest to estimate. With $\kappa=10$ it is within Monte Carlo error of the unprojected estimate (\cref{fig:synthetic-curves}f).

\emph{Soft-impute.} Soft-impute sets singular values below a threshold to zero and lowers the others by that threshold, so the weakest directions lose the largest share. The clusters differ along these directions, and the regret of soft-impute rises with $\kappa$ (\cref{fig:synthetic-curves}f). Averaged over the settings in the figure, payoff-map tuning gives it a regret $0.075\pm0.016$ lower than entry tuning, and the advantage of the proposed method remains. In the figure, soft-impute has lower regret than the proposed method beyond Monte Carlo error only at a signal-to-noise ratio of 64 and, under entry tuning, at $\kappa=1$ (\cref{fig:synthetic-curves}e,f).

\emph{Other settings.} \Cref{app:synthetic} reports the settings outside the figure. They include a grid of scenario counts and cluster sizes, robustness settings that change the noise or the structure of $\mathbf M$, and sparse designs with one or two expected evaluations per scenario. In each of these three groups, the proposed method has lower average regret than the unprojected estimate and the sample mean. Soft-impute has lower regret than the proposed method on average in the sparse designs, in a dense design with low noise, and under strongly unequal noise variances across actions.

%%% END synthetic study
\FloatBarrier
\section{Conclusion}
\label{sec:conclusion}

We have studied how to learn a robust allocation from incomplete
and noisy payoff evaluations. Even scenarios that carry no weight in the
objective can be essential because they help identify the common action
subspace. In some sparse regimes, neither these evaluations nor those on
the scenarios entering the objective suffice on their own. Combining them
yields uniformly vanishing expected regret even when consistent matrix
recovery is impossible. Our adaptive procedure balances projection bias
and sampling error with a finite-sample regret guarantee. For a class
of low-rank problems with uniform profiles on disjoint scenario clusters,
it achieves the minimax regret rate up to logarithmic factors. In our
synthetic experiments, it achieved lower average regret than the unprojected
estimate, the sample mean, and soft-impute. Pooling helped most when each
action had few evaluations per cluster but the common action subspace
could be estimated accurately.

There are several future research directions. First, extending our regret
guarantees to approximately low-rank payoff matrices would clarify how
departures from exact low rank affect allocation quality. Second, allowing
observation probabilities to vary across entries would let us study optimal
evaluation design. With a limited budget, the challenge is to distribute
evaluations across actions and scenarios to balance learning the common
action subspace against estimating the expected payoffs relevant to the
allocation.

\phantomsection
\addcontentsline{toc}{section}{References}
\bibliographystyle{abbrvnat}
\bibliography{references}

\begin{thebibliography}{84}
\providecommand{\natexlab}[1]{#1}
\providecommand{\url}[1]{\texttt{#1}}
\expandafter\ifx\csname urlstyle\endcsname\relax
  \providecommand{\doi}[1]{doi: #1}\else
  \providecommand{\doi}{doi: \begingroup \urlstyle{rm}\Url}\fi

\bibitem[Ahn and Horenstein(2013)]{ahn2013eigenvalue}
S.~C. Ahn and A.~R. Horenstein.
\newblock Eigenvalue ratio test for the number of factors.
\newblock \emph{Econometrica}, 81\penalty0 (3):\penalty0 1203--1227, 2013.

\bibitem[Atlason et~al.(2004)Atlason, Epelman, and
  Henderson]{atlason2004staffing}
J.~Atlason, M.~A. Epelman, and S.~G. Henderson.
\newblock Call center staffing with simulation and cutting plane methods.
\newblock \emph{Annals of Operations Research}, 127:\penalty0 333--358, 2004.

\bibitem[Ban and Rudin(2019)]{ban2019bignewsvendor}
G.-Y. Ban and C.~Rudin.
\newblock The big data newsvendor: Practical insights from machine learning.
\newblock \emph{Operations Research}, 67\penalty0 (1):\penalty0 90--108, 2019.

\bibitem[Bayati et~al.(2026)Bayati, Cao, and Chen]{bayati2026coldstart}
M.~Bayati, J.~Cao, and W.~Chen.
\newblock Speed up the cold-start learning in two-sided bandits with many arms.
\newblock \emph{Management Science}, 2026.
\newblock {Articles in Advance}, published online June 26, 2026,
  \url{https://doi.org/10.1287/mnsc.2022.03394}.

\bibitem[Ben-Tal et~al.(2013)Ben-Tal, {den Hertog}, {De Waegenaere}, Melenberg,
  and Rennen]{bental2013uncertain}
A.~Ben-Tal, D.~{den Hertog}, A.~{De Waegenaere}, B.~Melenberg, and G.~Rennen.
\newblock Robust solutions of optimization problems affected by uncertain
  probabilities.
\newblock \emph{Management Science}, 59\penalty0 (2):\penalty0 341--357, 2013.

\bibitem[Bertsimas and Kallus(2020)]{bertsimas2020predictive}
D.~Bertsimas and N.~Kallus.
\newblock From predictive to prescriptive analytics.
\newblock \emph{Management Science}, 66\penalty0 (3):\penalty0 1025--1044,
  2020.

\bibitem[Bertsimas et~al.(2018)Bertsimas, Gupta, and
  Kallus]{bertsimas2018datadriven}
D.~Bertsimas, V.~Gupta, and N.~Kallus.
\newblock Data-driven robust optimization.
\newblock \emph{Mathematical Programming}, 167:\penalty0 235--292, 2018.

\bibitem[Borgs et~al.(2022)Borgs, Chayes, Shah, and Yu]{borgs2022iterative}
C.~Borgs, J.~T. Chayes, D.~Shah, and C.~L. Yu.
\newblock Iterative collaborative filtering for sparse matrix estimation.
\newblock \emph{Operations Research}, 70\penalty0 (6):\penalty0 3143--3175,
  2022.

\bibitem[Boucheron et~al.(2013)Boucheron, Lugosi, and
  Massart]{boucheron2013concentration}
S.~Boucheron, G.~Lugosi, and P.~Massart.
\newblock \emph{Concentration Inequalities: A Nonasymptotic Theory of
  Independence}.
\newblock Oxford University Press, Oxford, 2013.

\bibitem[Cai et~al.(2021)Cai, Li, Chi, Poor, and Chen]{cai2021subspace}
C.~Cai, G.~Li, Y.~Chi, H.~V. Poor, and Y.~Chen.
\newblock Subspace estimation from unbalanced and incomplete data matrices:
  {$\ell_{2,\infty}$} statistical guarantees.
\newblock \emph{Annals of Statistics}, 49:\penalty0 944--967, 2021.

\bibitem[Cand{\`e}s and Plan(2010)]{candes2010matrix}
E.~J. Cand{\`e}s and Y.~Plan.
\newblock Matrix completion with noise.
\newblock \emph{Proceedings of the {IEEE}}, 98\penalty0 (6):\penalty0 925--936,
  2010.

\bibitem[Cand{\`e}s and Recht(2009)]{candes2009exact}
E.~J. Cand{\`e}s and B.~Recht.
\newblock Exact matrix completion via convex optimization.
\newblock \emph{Foundations of Computational Mathematics}, 9\penalty0
  (6):\penalty0 717--772, 2009.

\bibitem[Chen et~al.(2024)Chen, Zaharia, and Zou]{chen2024frugalgpt}
L.~Chen, M.~Zaharia, and J.~Zou.
\newblock {FrugalGPT}: How to use large language models while reducing cost and
  improving performance.
\newblock \emph{Transactions on Machine Learning Research}, 2024.
\newblock \url{https://openreview.net/forum?id=cSimKw5p6R}.

\bibitem[Chen(2015)]{chen2015incoherence}
Y.~Chen.
\newblock Incoherence-optimal matrix completion.
\newblock \emph{IEEE Transactions on Information Theory}, 61:\penalty0
  2909--2923, 2015.

\bibitem[Chen and Li(2024)]{chen2024entrywise}
Y.~Chen and X.~Li.
\newblock A note on entrywise consistency for mixed-data matrix completion.
\newblock \emph{Journal of Machine Learning Research}, 25\penalty0
  (343):\penalty0 1--66, 2024.

\bibitem[Chen et~al.(2014)Chen, Bhojanapalli, Sanghavi, and
  Ward]{chen2014coherent}
Y.~Chen, S.~Bhojanapalli, S.~Sanghavi, and R.~Ward.
\newblock Coherent matrix completion.
\newblock In \emph{Proceedings of the 31st International Conference on Machine
  Learning}, volume~32 of \emph{Proceedings of Machine Learning Research},
  pages 674--682, 2014.

\bibitem[Chen et~al.(2020)Chen, Chi, Fan, Ma, and Yan]{chen2020noisy}
Y.~Chen, Y.~Chi, J.~Fan, C.~Ma, and Y.~Yan.
\newblock Noisy matrix completion: Understanding statistical guarantees for
  convex relaxation via nonconvex optimization.
\newblock \emph{SIAM Journal on Optimization}, 30\penalty0 (4):\penalty0
  3098--3121, 2020.

\bibitem[Chen et~al.(2025)Chen, Xi, and Yu]{chen2025networkflows}
Y.~Chen, X.~Xi, and C.~L. Yu.
\newblock Entry-specific matrix estimation under arbitrary sampling patterns
  through the lens of network flows.
\newblock In \emph{16th Innovations in Theoretical Computer Science Conference
  ({ITCS} 2025)}, volume 325 of \emph{Leibniz International Proceedings in
  Informatics}, pages 36:1--36:2, 2025.

\bibitem[Chernozhukov et~al.(2023)Chernozhukov, Hansen, Liao, and
  Zhu]{chernozhukov2023lowrank}
V.~Chernozhukov, C.~Hansen, Y.~Liao, and Y.~Zhu.
\newblock Inference for low-rank models.
\newblock \emph{Annals of Statistics}, 51\penalty0 (3):\penalty0 1309--1330,
  2023.

\bibitem[Csisz{\'a}r and Shields(2004)]{csiszar2004information}
I.~Csisz{\'a}r and P.~C. Shields.
\newblock Information theory and statistics: A tutorial.
\newblock \emph{Foundations and Trends in Communications and Information
  Theory}, 1\penalty0 (4):\penalty0 417--528, 2004.

\bibitem[Dann et~al.(2025)Dann, Mansour, Marinov, and Mohri]{dann2025mixtures}
C.~Dann, Y.~Mansour, T.~V. Marinov, and M.~Mohri.
\newblock Principled model routing for unknown mixtures of source domains.
\newblock In \emph{Advances in Neural Information Processing Systems},
  volume~38, pages 40626--40657, 2025.

\bibitem[Ding et~al.(2024)Ding, Mallick, Wang, Sim, Mukherjee, R{\"u}hle,
  Lakshmanan, and Awadallah]{ding2024hybrid}
D.~Ding, A.~Mallick, C.~Wang, R.~Sim, S.~Mukherjee, V.~R{\"u}hle, L.~V.~S.
  Lakshmanan, and A.~H. Awadallah.
\newblock Hybrid {LLM}: Cost-efficient and quality-aware query routing.
\newblock In \emph{International Conference on Learning Representations}, 2024.

\bibitem[Du et~al.(2021)Du, Yan, Chen, Wang, and Zhang]{du2021alpharank}
Y.~Du, X.~Yan, X.~Chen, J.~Wang, and H.~Zhang.
\newblock Estimating {$\alpha$-Rank} from a few entries with low rank matrix
  completion.
\newblock In \emph{Proceedings of the 38th International Conference on Machine
  Learning}, volume 139 of \emph{Proceedings of Machine Learning Research},
  pages 2870--2879, 2021.

\bibitem[Duan et~al.(2026)Duan, Li, and Xia]{duan2026online}
C.~Duan, J.~Li, and D.~Xia.
\newblock Online policy learning and inference by matrix completion.
\newblock \emph{Journal of the American Statistical Association}, 121\penalty0
  (553):\penalty0 598--611, 2026.

\bibitem[Duchi and Namkoong(2019)]{duchi2016variance}
J.~Duchi and H.~Namkoong.
\newblock Variance-based regularization with convex objectives.
\newblock \emph{Journal of Machine Learning Research}, 20\penalty0
  (68):\penalty0 1--55, 2019.

\bibitem[{El Balghiti} et~al.(2023){El Balghiti}, Elmachtoub, Grigas, and
  Tewari]{elbalghiti2023generalization}
O.~{El Balghiti}, A.~N. Elmachtoub, P.~Grigas, and A.~Tewari.
\newblock Generalization bounds in the predict-then-optimize framework.
\newblock \emph{Mathematics of Operations Research}, 48\penalty0 (4):\penalty0
  2043--2065, 2023.

\bibitem[Elmachtoub and Grigas(2022)]{elmachtoub2022smart}
A.~N. Elmachtoub and P.~Grigas.
\newblock Smart ``{P}redict, then {O}ptimize''.
\newblock \emph{Management Science}, 68:\penalty0 9--26, 2022.

\bibitem[Elmachtoub et~al.(2025)Elmachtoub, Lam, Lan, and
  Zhang]{elmachtoub2025misspecification}
A.~N. Elmachtoub, H.~Lam, H.~Lan, and H.~Zhang.
\newblock Dissecting the impact of model misspecification in data-driven
  optimization.
\newblock In \emph{Proceedings of the 28th International Conference on
  Artificial Intelligence and Statistics}, volume 258 of \emph{Proceedings of
  Machine Learning Research}, pages 1594--1602, 2025.

\bibitem[Fan et~al.(2020)Fan, Hong, and Zhang]{fan2020robustselection}
W.~Fan, L.~J. Hong, and X.~Zhang.
\newblock Distributionally robust selection of the best.
\newblock \emph{Management Science}, 66\penalty0 (1):\penalty0 190--208, 2020.

\bibitem[Fang et~al.(2018)Fang, Liu, Toh, and Zhou]{fang2018maxnorm}
E.~X. Fang, H.~Liu, K.-C. Toh, and W.-X. Zhou.
\newblock Max-norm optimization for robust matrix recovery.
\newblock \emph{Mathematical Programming}, 167:\penalty0 5--35, 2018.

\bibitem[Goldenshluger and Lepski(2011)]{goldenshluger2011bandwidth}
A.~Goldenshluger and O.~Lepski.
\newblock Bandwidth selection in kernel density estimation: Oracle inequalities
  and adaptive minimax optimality.
\newblock \emph{Annals of Statistics}, 39:\penalty0 1608--1632, 2011.

\bibitem[Guan and Mi{\v{s}}i{\'c}(2026)]{guan2026randomized}
X.~Guan and V.~V. Mi{\v{s}}i{\'c}.
\newblock Randomized robust price optimization.
\newblock \emph{Management Science}, 2026.
\newblock {Articles in Advance}, published online June 9, 2026,
  \url{https://doi.org/10.1287/mnsc.2023.01844}.

\bibitem[Guo et~al.(2026)Guo, Jasin, and Lin]{guo2026congestion}
Y.~Guo, S.~Jasin, and C.-A. Lin.
\newblock Congestion-aware static {LLM} cascades: Analysis of a steady-state
  framework.
\newblock Working paper, 2026.
\newblock URL \url{https://doi.org/10.2139/ssrn.6759238}.

\bibitem[Gupta and Kallus(2022)]{gupta2022pooling}
V.~Gupta and N.~Kallus.
\newblock Data pooling in stochastic optimization.
\newblock \emph{Management Science}, 68\penalty0 (3):\penalty0 1595--1615,
  2022.

\bibitem[Gupta and Rusmevichientong(2021)]{gupta2021smalldata}
V.~Gupta and P.~Rusmevichientong.
\newblock Small-data, large-scale linear optimization with uncertain
  objectives.
\newblock \emph{Management Science}, 67\penalty0 (1):\penalty0 220--241, 2021.

\bibitem[Gupta et~al.(2024)Gupta, Huang, and
  Rusmevichientong]{gupta2024debiasing}
V.~Gupta, M.~Huang, and P.~Rusmevichientong.
\newblock Debiasing in-sample policy performance for small-data, large-scale
  optimization.
\newblock \emph{Operations Research}, 72\penalty0 (2):\penalty0 848--870, 2024.

\bibitem[Hastie et~al.(2015)Hastie, Mazumder, Lee, and Zadeh]{hastie2015matrix}
T.~Hastie, R.~Mazumder, J.~D. Lee, and R.~Zadeh.
\newblock Matrix completion and low-rank {SVD} via fast alternating least
  squares.
\newblock \emph{Journal of Machine Learning Research}, 16\penalty0
  (104):\penalty0 3367--3402, 2015.

\bibitem[Ho-Nguyen and K{\i}l{\i}n{\c{c}}-Karzan(2022)]{honguyen2022risk}
N.~Ho-Nguyen and F.~K{\i}l{\i}n{\c{c}}-Karzan.
\newblock Risk guarantees for end-to-end prediction and optimization processes.
\newblock \emph{Management Science}, 68\penalty0 (12):\penalty0 8680--8698,
  2022.

\bibitem[Hoeffding(1963)]{hoeffding1963probability}
W.~Hoeffding.
\newblock Probability inequalities for sums of bounded random variables.
\newblock \emph{Journal of the American Statistical Association}, 58\penalty0
  (301):\penalty0 13--30, 1963.

\bibitem[Hong et~al.(2021)Hong, Huang, and Lam]{hong2021learning}
L.~J. Hong, Z.~Huang, and H.~Lam.
\newblock Learning-based robust optimization: Procedures and statistical
  guarantees.
\newblock \emph{Management Science}, 67\penalty0 (6):\penalty0 3447--3467,
  2021.

\bibitem[Hu et~al.(2024)Hu, Bieker, Li, Jiang, Keigwin, Ranganath, Keutzer, and
  Upadhyay]{hu2024routerbench}
Q.~J. Hu, J.~Bieker, X.~Li, N.~Jiang, B.~Keigwin, G.~Ranganath, K.~Keutzer, and
  S.~K. Upadhyay.
\newblock {RouterBench}: A benchmark for multi-{LLM} routing system.
\newblock In \emph{{ICML} 2024 Workshop on Agentic Markets}, 2024.
\newblock arXiv:2403.12031.

\bibitem[Hu and Hong(2012)]{hu2012kl}
Z.~Hu and L.~J. Hong.
\newblock {K}ullback--{L}eibler divergence constrained distributionally robust
  optimization.
\newblock Working paper, Optimization Online, 2012.
\newblock URL
  \url{https://optimization-online.org/wp-content/uploads/2012/11/3677.pdf}.

\bibitem[Jarqu{\'{\i}}n et~al.(2020)Jarqu{\'{\i}}n, Howard, Crossa, Beyene,
  Gowda, Martini, {Covarrubias Pazaran}, Burgue{\~n}o, Pacheco, Grondona,
  Wimmer, and Prasanna]{jarquin2020sparse}
D.~Jarqu{\'{\i}}n, R.~Howard, J.~Crossa, Y.~Beyene, M.~Gowda, J.~W.~R. Martini,
  G.~{Covarrubias Pazaran}, J.~Burgue{\~n}o, A.~Pacheco, M.~Grondona,
  V.~Wimmer, and B.~M. Prasanna.
\newblock Genomic prediction enhanced sparse testing for multi-environment
  trials.
\newblock \emph{G3: Genes, Genomes, Genetics}, 10\penalty0 (8):\penalty0
  2725--2739, 2020.

\bibitem[Jedra et~al.(2024)Jedra, R{\'e}veillard, Stojanovic, and
  Proutiere]{jedra2024lowrank}
Y.~Jedra, W.~R{\'e}veillard, S.~Stojanovic, and A.~Proutiere.
\newblock Low-rank bandits via tight two-to-infinity singular subspace
  recovery.
\newblock In \emph{Proceedings of the 41st International Conference on Machine
  Learning}, volume 235 of \emph{Proceedings of Machine Learning Research},
  pages 21430--21485, 2024.

\bibitem[Khosravi and Huo(2026)]{khosravi2026budgeted}
H.~Khosravi and X.~Huo.
\newblock Which {LLM} for which work? {B}udgeted model allocation under
  uncertain evaluation.
\newblock Preprint, arXiv:2608.29560, 2026.

\bibitem[Kim and Bayati(2020)]{kim2020recommendation}
C.~Kim and M.~Bayati.
\newblock Recommendation on a budget: Column space recovery from partially
  observed entries with random or active sampling.
\newblock In \emph{Proceedings of the 23rd International Conference on
  Artificial Intelligence and Statistics}, volume 108 of \emph{Proceedings of
  Machine Learning Research}, pages 445--455, 2020.

\bibitem[Kipnis et~al.(2025)Kipnis, Voudouris, {Schulze Buschoff}, and
  Schulz]{kipnis2025metabench}
A.~Kipnis, K.~Voudouris, L.~M. {Schulze Buschoff}, and E.~Schulz.
\newblock metabench -- {A} sparse benchmark of reasoning and knowledge in large
  language models.
\newblock In \emph{International Conference on Learning Representations}, 2025.

\bibitem[Klopp(2014)]{klopp2014noisy}
O.~Klopp.
\newblock Noisy low-rank matrix completion with general sampling distribution.
\newblock \emph{Bernoulli}, 20:\penalty0 282--303, 2014.

\bibitem[Kocuk(2021)]{kocuk2021}
B.~Kocuk.
\newblock Conic reformulations for {K}ullback--{L}eibler divergence constrained
  distributionally robust optimization and applications.
\newblock \emph{An International Journal of Optimization and Control: Theories
  \& Applications}, 11\penalty0 (2):\penalty0 139--151, 2021.

\bibitem[Koltchinskii et~al.(2011)Koltchinskii, Lounici, and
  Tsybakov]{koltchinskii2011nuclear}
V.~Koltchinskii, K.~Lounici, and A.~B. Tsybakov.
\newblock Nuclear-norm penalization and optimal rates for noisy low-rank matrix
  completion.
\newblock \emph{Annals of Statistics}, 39\penalty0 (5):\penalty0 2302--2329,
  2011.

\bibitem[Leh{\'e}ricy(2018)]{lehericy2018state}
L.~Leh{\'e}ricy.
\newblock State-by-state minimax adaptive estimation for nonparametric hidden
  {M}arkov models.
\newblock \emph{Journal of Machine Learning Research}, 19\penalty0
  (39):\penalty0 1--46, 2018.

\bibitem[Lepski(1991)]{lepski1991adaptive}
O.~V. Lepski.
\newblock Asymptotically minimax adaptive estimation. {I}: {U}pper bounds.
  {O}ptimally adaptive estimates.
\newblock \emph{Theory of Probability and Its Applications}, 36:\penalty0
  682--697, 1991.

\bibitem[Liao et~al.(2013)Liao, {van Delft}, and
  Vial]{liao2013distributionally}
S.~Liao, C.~{van Delft}, and J.-P. Vial.
\newblock Distributionally robust workforce scheduling in call centres with
  uncertain arrival rates.
\newblock \emph{Optimization Methods and Software}, 28\penalty0 (3):\penalty0
  501--522, 2013.

\bibitem[Little and Rubin(2019)]{little2019statistical}
R.~J.~A. Little and D.~B. Rubin.
\newblock \emph{Statistical Analysis with Missing Data}.
\newblock Wiley, Hoboken, NJ, 3rd edition, 2019.

\bibitem[Liu(2026)]{liu2026decisionfocused}
M.~Liu.
\newblock Decision-focused learning: When and why traditional prediction models
  fail.
\newblock In \emph{Operations Research and Artificial Intelligence: Better
  Together}, {INFORMS} {TutORials} in Operations Research, pages 213--242.
  {INFORMS}, 2026.

\bibitem[Lyu and Xia(2023)]{lyu2023estimation}
Z.~Lyu and D.~Xia.
\newblock Optimal estimation and computational limit of low-rank {G}aussian
  mixtures.
\newblock \emph{Annals of Statistics}, 51\penalty0 (2):\penalty0 646--667,
  2023.

\bibitem[Lyu and Xia(2026)]{lyu2026clustering}
Z.~Lyu and D.~Xia.
\newblock Optimal clustering by {L}loyd's algorithm for low-rank mixture model.
\newblock \emph{Journal of the Royal Statistical Society Series B: Statistical
  Methodology}, 88\penalty0 (1):\penalty0 43--65, 2026.

\bibitem[Ma et~al.(2020)Ma, Wang, Chi, and Chen]{ma2020implicit}
C.~Ma, K.~Wang, Y.~Chi, and Y.~Chen.
\newblock Implicit regularization in nonconvex statistical estimation: Gradient
  descent converges linearly for phase retrieval, matrix completion, and blind
  deconvolution.
\newblock \emph{Foundations of Computational Mathematics}, 20\penalty0
  (3):\penalty0 451--632, 2020.

\bibitem[{Maia Polo} et~al.(2024){Maia Polo}, Weber, Choshen, Sun, Xu, and
  Yurochkin]{polo2024tiny}
F.~{Maia Polo}, L.~Weber, L.~Choshen, Y.~Sun, G.~Xu, and M.~Yurochkin.
\newblock {tinyBenchmarks}: Evaluating {LLMs} with fewer examples.
\newblock In \emph{Proceedings of the 41st International Conference on Machine
  Learning}, volume 235 of \emph{Proceedings of Machine Learning Research},
  pages 34303--34326, 2024.

\bibitem[Mazumder et~al.(2010)Mazumder, Hastie, and
  Tibshirani]{mazumder2010spectral}
R.~Mazumder, T.~Hastie, and R.~Tibshirani.
\newblock Spectral regularization algorithms for learning large incomplete
  matrices.
\newblock \emph{Journal of Machine Learning Research}, 11:\penalty0 2287--2322,
  2010.

\bibitem[Mohri et~al.(2019)Mohri, Sivek, and Suresh]{mohri2019agnostic}
M.~Mohri, G.~Sivek, and A.~T. Suresh.
\newblock Agnostic federated learning.
\newblock In \emph{Proceedings of the 36th International Conference on Machine
  Learning}, volume~97 of \emph{Proceedings of Machine Learning Research},
  pages 4615--4625, 2019.

\bibitem[Moslem and Kelleher(2026)]{moslem2026dynamic}
Y.~Moslem and J.~Kelleher.
\newblock Dynamic model routing and cascading for efficient {LLM} inference: A
  survey.
\newblock \emph{Transactions on Machine Learning Research}, 2026.
\newblock \url{https://openreview.net/forum?id=ypRg1TvQaM}.

\bibitem[Ong et~al.(2025)Ong, Almahairi, Wu, Chiang, Wu, Gonzalez, Kadous, and
  Stoica]{ong2025routellm}
I.~Ong, A.~Almahairi, V.~Wu, W.-L. Chiang, T.~Wu, J.~E. Gonzalez, M.~W. Kadous,
  and I.~Stoica.
\newblock {RouteLLM}: Learning to route {LLMs} from preference data.
\newblock In \emph{International Conference on Learning Representations}, 2025.

\bibitem[Qi et~al.(2026)Qi, Grigas, and Shen]{qi2026integrated}
M.~Qi, P.~Grigas, and Z.-J.~M. Shen.
\newblock Integrated conditional estimation-optimization.
\newblock \emph{Operations Research}, 74\penalty0 (3):\penalty0 1604--1625,
  2026.

\bibitem[Rowland et~al.(2019)Rowland, Omidshafiei, Tuyls, Perolat, Valko,
  Piliouras, and Munos]{rowland2019multiagent}
M.~Rowland, S.~Omidshafiei, K.~Tuyls, J.~Perolat, M.~Valko, G.~Piliouras, and
  R.~Munos.
\newblock Multiagent evaluation under incomplete information.
\newblock In \emph{Advances in Neural Information Processing Systems},
  volume~32, pages 12270--12282, 2019.

\bibitem[Ruan et~al.(2024)Ruan, Maddison, and Hashimoto]{ruan2024observational}
Y.~Ruan, C.~J. Maddison, and T.~Hashimoto.
\newblock Observational scaling laws and the predictability of language model
  performance.
\newblock In \emph{Advances in Neural Information Processing Systems},
  volume~37, pages 15841--15892, 2024.

\bibitem[Rubin(1976)]{rubin1976inference}
D.~B. Rubin.
\newblock Inference and missing data.
\newblock \emph{Biometrika}, 63\penalty0 (3):\penalty0 581--592, 1976.

\bibitem[Sadana et~al.(2025)Sadana, Chenreddy, Delage, Forel, Frejinger, and
  Vidal]{sadana2025survey}
U.~Sadana, A.~Chenreddy, E.~Delage, A.~Forel, E.~Frejinger, and T.~Vidal.
\newblock A survey of contextual optimization methods for decision-making under
  uncertainty.
\newblock \emph{European Journal of Operational Research}, 320\penalty0
  (2):\penalty0 271--289, 2025.

\bibitem[Sagawa et~al.(2020)Sagawa, Koh, Hashimoto, and Liang]{sagawa2020group}
S.~Sagawa, P.~W. Koh, T.~B. Hashimoto, and P.~Liang.
\newblock Distributionally robust neural networks for group shifts: On the
  importance of regularization for worst-case generalization.
\newblock In \emph{International Conference on Learning Representations}, 2020.

\bibitem[Sen et~al.(2017)Sen, Shanmugam, Kocaoglu, Dimakis, and
  Shakkottai]{sen2017contextual}
R.~Sen, K.~Shanmugam, M.~Kocaoglu, A.~G. Dimakis, and S.~Shakkottai.
\newblock Contextual bandits with latent confounders: An {NMF} approach.
\newblock In \emph{Proceedings of the 20th International Conference on
  Artificial Intelligence and Statistics}, volume~54 of \emph{Proceedings of
  Machine Learning Research}, pages 518--527, 2017.

\bibitem[Shapiro and Kleywegt(2002)]{shapiro2002minimax}
A.~Shapiro and A.~J. Kleywegt.
\newblock Minimax analysis of stochastic problems.
\newblock \emph{Optimization Methods and Software}, 17\penalty0 (3):\penalty0
  523--542, 2002.

\bibitem[Smith et~al.(2001)Smith, Cullis, and Thompson]{smith2001variety}
A.~Smith, B.~Cullis, and R.~Thompson.
\newblock Analyzing variety by environment data using multiplicative mixed
  models and adjustments for spatial field trend.
\newblock \emph{Biometrics}, 57\penalty0 (4):\penalty0 1138--1147, 2001.

\bibitem[Tropp(2012)]{tropp2012user}
J.~A. Tropp.
\newblock User-friendly tail bounds for sums of random matrices.
\newblock \emph{Foundations of Computational Mathematics}, 12:\penalty0
  389--434, 2012.

\bibitem[Tsiourvas et~al.(2025)Tsiourvas, Sun, and
  Perakis]{tsiourvas2025causal}
A.~Tsiourvas, W.~Sun, and G.~Perakis.
\newblock Causal {LLM} routing: End-to-end regret minimization from
  observational data.
\newblock In \emph{Advances in Neural Information Processing Systems},
  volume~38, pages 37289--37314, 2025.

\bibitem[Wang et~al.(2024)Wang, Peura, and Wiesemann]{wang2024randomized}
Z.~Wang, H.~Peura, and W.~Wiesemann.
\newblock Randomized assortment optimization.
\newblock \emph{Operations Research}, 72\penalty0 (5):\penalty0 2042--2060,
  2024.

\bibitem[Xi et~al.(2023)Xi, Yu, and Chen]{xi2023offline}
X.~Xi, C.~L. Yu, and Y.~Chen.
\newblock Matrix estimation for offline reinforcement learning with low-rank
  structure.
\newblock Preprint, arXiv:2305.15621v1, 2023.

\bibitem[Xi et~al.(2024)Xi, Yu, and Chen]{xi2024entryspecific}
X.~Xi, C.~L. Yu, and Y.~Chen.
\newblock Entry-specific bounds for low-rank matrix completion under highly
  non-uniform sampling.
\newblock arXiv:2403.00184, 2024.
\newblock Conference version in \emph{2023 IEEE International Symposium on
  Information Theory}, 2625--2630.

\bibitem[Xia and Yuan(2021)]{xia2021linearforms}
D.~Xia and M.~Yuan.
\newblock Statistical inferences of linear forms for noisy matrix completion.
\newblock \emph{Journal of the Royal Statistical Society Series B: Statistical
  Methodology}, 83:\penalty0 58--77, 2021.

\bibitem[Xia et~al.(2015)Xia, Xu, and Zhu]{xia2015number}
Q.~Xia, W.~Xu, and L.~Zhu.
\newblock Consistently determining the number of factors in multivariate
  volatility modelling.
\newblock \emph{Statistica Sinica}, 25\penalty0 (3):\penalty0 1025--1044, 2015.

\bibitem[Yan et~al.(2024)Yan, Chen, and Fan]{yan2024hetero}
Y.~Yan, Y.~Chen, and J.~Fan.
\newblock Inference for heteroskedastic {PCA} with missing data.
\newblock \emph{Annals of Statistics}, 52\penalty0 (2):\penalty0 729--756,
  2024.

\bibitem[Yu(1997)]{yu1997assouad}
B.~Yu.
\newblock Assouad, {F}ano, and {L}e {C}am.
\newblock In D.~Pollard, E.~Torgersen, and G.~L. Yang, editors,
  \emph{Festschrift for Lucien Le Cam}, pages 423--435. Springer, New York,
  1997.

\bibitem[Zhang et~al.(2022)Zhang, Cai, and Wu]{zhang2022hetero}
A.~R. Zhang, T.~T. Cai, and Y.~Wu.
\newblock Heteroskedastic {PCA}: Algorithm, optimality, and applications.
\newblock \emph{Annals of Statistics}, 50:\penalty0 53--80, 2022.

\bibitem[Zhang et~al.(2026)Zhang, Zhang, Nguyen, and Lan]{zhang2026onesided}
H.~R. Zhang, Z.~Zhang, H.~L. Nguyen, and G.~Lan.
\newblock One-sided matrix completion from ultra-sparse samples.
\newblock \emph{Transactions on Machine Learning Research}, 2026.
\newblock \url{https://openreview.net/forum?id=vYGi4Dj777}.

\bibitem[Zhu and Fukushima(2009)]{zhu2009worst}
S.~Zhu and M.~Fukushima.
\newblock Worst-case conditional value-at-risk with application to robust
  portfolio management.
\newblock \emph{Operations Research}, 57\penalty0 (5):\penalty0 1155--1168,
  2009.

\end{thebibliography}

\clearpage
\appendix
\crefalias{section}{appendix}
\crefalias{subsection}{appendix}
\crefalias{subsubsection}{appendix}

\section{Concentration and projection rank selection}
\label{app:decision-proofs}
\subsection{Notation and preliminary bounds}
\label{app:implementation}

Conditional on the column partition, the fold data generate independent
sigma-fields $\mathcal F_f:=\sigma\{\omega_{ij},X_{ij}:j\in I_f,\ i\in[n]\}$.
In fold $f$ the fitted projectors depend only on $\mathcal F_f$. In particular, their construction does not use the shared estimate $\widehat p$.
For a matrix $\mathbf H$ with $m$ columns, write
$\mathbf H_f:=\mathbf H_{\cdot,I_f}$. For $\mathbf H\in\R^{n\times m}$, set
$(\overline{\mathbf H}_R)_{\cdot,I_f}:=\widehat{\mathbf P}_{f^c,R}\mathbf H_f$ and
$b_R(\mathbf H):=\|\overline{\mathbf H}_R-\mathbf H\|_{\Pi,\infty}$.
For $R\in\mathcal J\subseteq\mathcal R$, let
$\beta_R(\mathbf H;\mathcal J):=\max_{R'\in\mathcal J,\,R'\ge R}b_{R'}(\mathbf H)$
and abbreviate $\beta_R(\mathbf H;\widehat{\mathcal R})$ to $\beta_R(\mathbf H)$.
In particular $b_n(\mathbf H)=0$. The matrix of the fitted map is
$(\widehat{\mathbf M}_R)_{\cdot,I_f}:=\widehat{\mathbf P}_{f^c,R}\mathbf X_f/\widehat p$.
Write $\alpha_p:=p/\widehat p$ and $\overline{\mathbf M}_R^\circ:=\alpha_p\overline{\mathbf M}_R$.
Write $L(\mathbf P):=n\max_{i\in[n]} P_{ii}$ and $\eta:=\sqrt3-1$. For the two terms in \eqref{eq:population-path-radius}, set
\[
 u_R:=\sqrt{\widehat L_R/(pn)}\,K_{\Pi,2}(\Lambda),\qquad
 v_R:=\widehat L_R K_{\Pi,\infty}(\Lambda)/(pn),\qquad
 \widetilde\psi_R:=4\Gamma(u_R+\eta v_R).
\]
Thus $4\eta\psi_R\le\widetilde\psi_R\le4\psi_R$. In \eqref{eq:resampled-radius},
set $\widehat\psi_R:=0$ whenever $U_R=0$. The bounds below are conditional
on any independent column partition and hence hold after averaging over it.
We take $d\ge2$ throughout the concentration argument. If $d=1$, there is
only one allocation and the oracle regret is zero.

\begin{lemma}\label{lem:optimizer-transfer}
A maximizer $\widetilde{\boldsymbol x}$ of $V_{\widetilde{\mathbf M}}$ over $\mathcal X$
satisfies $\Reg_{\mathbf M}(\widetilde{\boldsymbol x})\le2\|\widetilde{\mathbf M}-\mathbf M\|_{\Pi,\infty}$.
\end{lemma}
\phantomsection\label{proof:optimizer-transfer}
\begin{proof}
For any feasible $\boldsymbol x$, the difference of the two infima is bounded by the largest pointwise difference. Since $\|\boldsymbol x\|_1=1$,
\begin{equation*}
 |V_{\widetilde{\mathbf M}}(\boldsymbol x)-V_{\mathbf M}(\boldsymbol x)|
 \le\sup_{\boldsymbol q\in\Pi}|\boldsymbol x^\top(\widetilde{\mathbf M}-\mathbf M)\boldsymbol q|
 \le\|\widetilde{\mathbf M}-\mathbf M\|_{\Pi,\infty}.
\end{equation*}
Apply this at a true maximizer and at $\widetilde{\boldsymbol x}$, using optimality
for the fitted objective between the two comparisons. This also proves
\eqref{eq:score-space-transfer} for linear maps.
\end{proof}

\begin{lemma}\label{lem:mask-calibration}
Let $N:=nm$, $\overline p_\Omega:=N^{-1}\sum_{i\in[n],\,j\in[m]}\omega_{ij}$ and
$\widehat p:=(N\overline p_\Omega\vee1)/N$. For $t\ge1$, set
$\zeta_p(t):=\sqrt{2t/(Np)}+t/(3Np)$.
The event $\mathcal E_p(t):=\{|\overline p_\Omega-p|\le p\zeta_p(t)\}$ has probability at least
$1-2e^{-t}$. On this event, if $\zeta_p(t)\le1/2$, then
$\widehat p\in[p/2,3p/2]$, $\alpha_p\in[2/3,2]$, and $|\alpha_p-1|\le2\zeta_p(t)$.
In particular, $\alpha_p(\sqrt{v/p}+\eta w/p)\le\sqrt{2v/\widehat p}+w/\widehat p$ for
$v,w\ge0$, and every candidate $R$ satisfies
\begin{equation}
 \alpha_p\widetilde\psi_R\le U_R
 \le\max\{\sqrt{2\alpha_p},\alpha_p/\eta\}\widetilde\psi_R
 \le (2/\eta)\widetilde\psi_R.\label{eq:population-radius-bridge}
\end{equation}
\end{lemma}
\phantomsection\label{proof:mask-calibration}
\begin{proof}
By \citet[Theorem~2.10]{boucheron2013concentration}, the Bernoulli count has two-sided
Bernstein threshold $\sqrt{2Npt}+t/3=Np\zeta_p(t)$ at tail probability $2e^{-t}$
(variance proxy $Np$, scale $1/3$). On $\mathcal E_p(t)$ with $\zeta_p(t)\le1/2$
the count is positive, so $\widehat p=\overline p_\Omega\in[p/2,3p/2]$.
Now $\alpha_p\sqrt{v/p}=\sqrt{\alpha_p v/\widehat p}$, and the two terms
of $U_R$ are respectively $\sqrt{2\alpha_p}$ and $\alpha_p/\eta$ times
their counterparts in $\widetilde\psi_R$.
\end{proof}

\subsection{Concentration of the projected estimates}

\begin{lemma}\label{lem:weighted-ipw-bernstein}
Let $(\omega_a,\varepsilon_a)$ be independent pairs, $a\in[N]$, with
$\omega_a\sim\operatorname{Bernoulli}(p)$ independent of the centered noise
$\varepsilon_a$, and deterministic means $\mu_a$.
Set $\xi_a:=\omega_a(\mu_a+\varepsilon_a)/p-\mu_a$ and
$\gamma:=\eta/2$. If $\E e^{\lambda\varepsilon_a}\le e^{\lambda^2\sigma^2/2}$,
$|\mu_a|\le B$ and $\Gamma\ge B+\sigma$, then for any fixed $\boldsymbol w\in\R^N$ and $t>0$,
\begin{equation}
 \Pp\!\left\{\Big|\sum_{a\in[N]} w_a\xi_a\Big|>
 \Gamma\big(\sqrt{2t/p}\,\|\boldsymbol w\|_2+\gamma t\|\boldsymbol w\|_\infty/p\big)\right\}\le2e^{-t}.
 \label{eq:weighted-ipw-bernstein}
\end{equation}
If $|\mu_a+\varepsilon_a|\le Y_{\max}$ almost surely, the same tail probability holds
with threshold $Y_{\max}\big(\sqrt{2t/p}\,\|\boldsymbol w\|_2+t\|\boldsymbol w\|_\infty/(3p)\big)$.
\end{lemma}
\begin{proof}
Suppress the index $a$ and set $F(u,v):=e^{u+v^2/2}-1-u$.
Independence, the noise bound and $\log(1+x)\le x$ give
$\log\E e^{\lambda\xi}\le pF(\lambda\mu/p,|\lambda|\sigma/p)$.
On the triangle $|u|+v\le z:=|\lambda|\Gamma/p$, $v\ge0$, convexity bounds
$F$ by its largest vertex value, $\max\{e^z-1-z,e^{z^2/2}-1\}$ since
$e^z-e^{-z}\ge2z$. For $0\le z<1/\gamma$, both terms are at most
$D(z):=z^2/[2(1-\gamma z)]$. For the first, use
$q!\ge2\cdot3^{q-2}$ for $q\ge2$ and $\gamma\ge1/3$. For the second,
$H(z):=\log(1+D(z))-z^2/2$ satisfies $H(0)=0$ and
$H'(z)=\gamma z^2(z-\sqrt3)^2/[2(1-\gamma z)(1-\gamma z+z^2/2)]\ge0$.
Consequently,
\begin{equation}
 \log\E e^{\lambda\xi}\le\frac{\Gamma^2\lambda^2}{2p(1-\gamma\Gamma|\lambda|/p)},
 \qquad \gamma\Gamma|\lambda|<p.\label{eq:sharp-ipw-mgf}
\end{equation}
Summing this bound at $\lambda w_a$ gives the sub-gamma variance and scale
$V:=\Gamma^2\|\boldsymbol w\|_2^2/p$ and $c:=\gamma\Gamma\|\boldsymbol w\|_\infty/p$.
The two tails at $\sqrt{2Vt}+ct$ give \eqref{eq:weighted-ipw-bernstein}
\citep[Section~2.4]{boucheron2013concentration}. For bounded observations,
$Z_a:=w_a\omega_a(\mu_a+\varepsilon_a)/p$ satisfies $|Z_a|\le M:=Y_{\max}\|\boldsymbol w\|_\infty/p$
and $\sum_{a\in[N]}\E Z_a^2\le V':=Y_{\max}^2\|\boldsymbol w\|_2^2/p$. For $q\ge3$,
$\sum_{a\in[N]}\E|Z_a|^q\le V'M^{q-2}\le(q!/2)V'(M/3)^{q-2}$.
Apply \citet[Theorem~2.10]{boucheron2013concentration} to both signs of $Z_a$.
\end{proof}

\begin{lemma}\label{lem:variance-complexity-floor}
Every pair in \cref{def:profile-complexities} satisfies
\begin{equation*}
 K_{\Pi,2}(t)^2\ge(t/16)\sup_{\boldsymbol q\in\Pi}\|\boldsymbol q\|_2^2
 \ge t/(16m),\qquad t\ge\log32.
\end{equation*}
Consequently $\widetilde\psi_R\ge\Gamma\sqrt{\Lambda/(nmp)}$ for every $R\in\mathcal R$.
\end{lemma}
\begin{proof}
Apply \eqref{eq:profile-complexity-tail-bound} to independent standard normals.
For each fixed $\boldsymbol q$, $\Pp\{|Z|>2K_{\Pi,2}(t)/\|\boldsymbol q\|_2\}\le8e^{-t}$
for $Z\sim N(0,1)$. Integration by parts gives
$\Pp(|Z|>x)\ge\sqrt{2/\pi}\,x e^{-x^2/2}/(1+x^2)$.
At $x=\sqrt t/2$ the lower bound already exceeds $8e^{-t}$ for $t=\log32$.
The ratio of the lower bound to $8e^{-t}$ increases thereafter, with logarithmic derivative $7/8+1/(2t)-1/(t+4)>0$.
Taking the supremum and using $\|\boldsymbol q\|_2^2\ge1/m$ gives the claim.
Finally $\widehat L_R\ge R\ge1$ by the projector trace and $\Lambda\ge\log32$, so
\begin{equation}
 4\Gamma u_R\ge\Gamma\sqrt{\Lambda/(nmp)},\qquad
 \widetilde\psi_R\ge4\Gamma u_R.\label{eq:path-radius-floor}
\end{equation}
\end{proof}

\begin{theorem}\label{thm:projected-score}
Under the observation and scale assumptions and \cref{def:profile-complexities},
suppose $\zeta_p(12\log d)\le1/2$. For
$t_*:=\min\{12\log d,\log[2(R_{\max}+2)/\delta]\}$ there is an event
$\mathcal E_{\rm or}(\delta)\subseteq\mathcal E_p(t_*)$ of conditional probability at least $1-\delta-2d^{-12}$ on which,
writing $\mathbf D_R:=\widehat{\mathbf M}_R-\overline{\mathbf M}_R^\circ$,
simultaneously for all $R,R'\in\mathcal R$,
\begin{align}
 \|\mathbf D_R\|_{\Pi,\infty}&\le\alpha_p\widetilde\psi_R\le U_R\le(2/\eta)\widetilde\psi_R,
 \label{eq:score-individual}\\
 \|\mathbf D_R-\mathbf D_{R'}\|_{\Pi,\infty}&\le U_R+U_{R'}
 \le(2/\eta)(\widetilde\psi_R+\widetilde\psi_{R'}).\label{eq:score-pairwise}
\end{align}
\end{theorem}
\phantomsection\label{proof:projected-score}
\begin{proof}
Fix $f,i,R$ and condition on $\mathcal F_{f^c}$. Write $\mathbf P:=\widehat{\mathbf P}_{f^c,R}$
and $W_j:=\boldsymbol e_i^\top\mathbf P(\mathbf X_{\cdot,j}/p-\mathbf M_{\cdot,j})$ for
$j\in I_f$, zero elsewhere. The coordinates are independent and centered, including
for $\mathbf P=\mathbf I_n$. Since $\sum_{u\in[n]}P_{iu}^2=P_{ii}\le L(\mathbf P)/n$ and
$|P_{iu}|\le\sqrt{P_{ii}P_{uu}}\le L(\mathbf P)/n$, \eqref{eq:sharp-ipw-mgf} yields
\eqref{eq:bernstein-coordinate-model} with
$a:=\Gamma\sqrt{L(\mathbf P)/(pn)}$ and $b:=\eta\Gamma L(\mathbf P)/(pn)$.
Thus the fold contribution $\sup_{\boldsymbol q\in\Pi}|\boldsymbol q^\top\mathbf W|$
is at most $2\{aK_{\Pi,2}(\Lambda)+bK_{\Pi,\infty}(\Lambda)\}$ except with
conditional probability $8e^{-\Lambda}$. Integrate and take the union over two folds,
$n$ rows and at most $R_{\max}+1$ ranks. Adding the two fold contributions, with
$L(\mathbf P)\le\widehat L_R$, gives the event
$\mathcal E_P:=\{\|\widehat{\mathbf M}_R/\alpha_p-\overline{\mathbf M}_R\|_{\Pi,\infty}
\le\widetilde\psi_R\ \forall R\}$ with failure probability at most
$\delta(R_{\max}+1)/(R_{\max}+2)$.

Since $1\le t_*\le\Lambda$, mask calibration applies.
Then $\mathcal E_{\rm or}(\delta):=\mathcal E_P\cap\mathcal E_p(t_*)$ loses at most
another $2e^{-t_*}\le2d^{-12}+\delta/(R_{\max}+2)$. Multiplying the bound
on $\mathcal E_P$ by $\alpha_p$ and applying \eqref{eq:population-radius-bridge}
give \eqref{eq:score-individual}. The triangle inequality gives \eqref{eq:score-pairwise}.
\end{proof}

\subsection{Proof of the adaptive oracle inequality}
\phantomsection\label{proof:pathwise-oracle}
\begin{proof}[Proof of \cref{thm:pathwise-oracle}]
We use the comparison principle of
\citet[Section~4.2, equations~(29)--(32)]{goldenshluger2011bandwidth} on the
retained path. Taking $C\ge112$ in \eqref{eq:oracle-sampling-condition} gives
$\zeta_p(12\log d)\le\sqrt{24/112}+4/112<1/2$. Work on $\mathcal E_{\rm or}(\delta)$.
If $\Gamma=0$, then $\mathbf M=\mathbf X=0$ almost surely. The fitted and true objectives coincide for every allocation, which gives zero regret. For $\Gamma>0$ let
$D_{R,R'}:=\|\widehat{\mathbf M}_R-\widehat{\mathbf M}_{R'}\|_{\Pi,\infty}$.
On the common scale $\alpha_p$, the bias is
$b_R^\circ:=\|\overline{\mathbf M}_R^\circ-\alpha_p\mathbf M\|_{\Pi,\infty}=\alpha_p b_R(\mathbf M)$
and its envelope is $\beta_R^\circ:=\alpha_p\beta_R(\mathbf M)$.
For retained $R<R'$, the two resampled maps have midpoint $\widehat{\mathcal T}_{R'}$.
Convexity gives $D_{R,R'}\le Q_{R,R'}$ for every realization and quantile level.
If $\widehat\psi_{R'}<U_{R'}$, the defining constraint in \eqref{eq:resampled-radius} gives
\begin{equation}
 D_{R,R'}-\widehat\psi_{R'}\le U_R\sqrt{\widehat\psi_{R'}/U_{R'}}\le U_R.
 \label{eq:bootstrap-comparison-proof}
\end{equation}
If $\widehat\psi_{R'}=U_{R'}$, \eqref{eq:score-pairwise} bounds the same
difference by $U_R+b_R^\circ+b_{R'}^\circ\le U_R+2\beta_R^\circ$.
Hence the selection score obeys
\begin{equation}
 S_R:=\widehat\phi_R+\widehat\psi_R
 =\max\{\widehat\psi_R,\max_{R'\in\widehat{\mathcal R},\,R'\ge R}
 (D_{R,R'}-\widehat\psi_{R'})\}\le U_R+2\beta_R^\circ.
 \label{eq:discrepancy-upper-proof}
\end{equation}
Fix retained $R$. If $\widehat R\le R$, its score gives
$D_{\widehat R,R}\le S_{\widehat R}+\widehat\psi_R\le S_R+U_R$.
If $\widehat R>R$ and $\widehat\psi_{\widehat R}<U_{\widehat R}$,
\eqref{eq:bootstrap-comparison-proof} gives the same bound since
$\widehat\psi_{\widehat R}\le S_{\widehat R}\le S_R$.
In both cases \eqref{eq:score-individual} at $R$ bounds the error relative to
$\alpha_p\mathbf M$ by $S_R+2U_R+b_R^\circ$. Otherwise $\widehat R>R$ and
$U_{\widehat R}=\widehat\psi_{\widehat R}\le S_R$. Applying
\eqref{eq:score-individual} at $\widehat R$ bounds that error by $S_R+\beta_R^\circ$.
With $J:=\inf_{R\in\widehat{\mathcal R}}(\alpha_p\beta_R(\mathbf M)+U_R)$,
\eqref{eq:discrepancy-upper-proof} thus gives
$\|\widehat{\mathbf M}_{\widehat R}-\alpha_p\mathbf M\|_{\Pi,\infty}\le3J$.
The triangle inequality yields
\[
 \|\widehat{\mathbf M}_{\widehat R}-\mathbf M\|_{\Pi,\infty}
 \le3J+|\alpha_p-1|\,\|\mathbf M\|_{\Pi,\infty}.
\]
Set $s_*:=\sqrt{2t_*/(nmp)}\le1/2$. Then $\zeta_p(t_*)=s_*+s_*^2/6\le13s_*/12$.
Since $t_*\le\Lambda$ and $\|\mathbf M\|_{\Pi,\infty}\le B\le\Gamma$, \eqref{eq:path-radius-floor} gives
\begin{equation*}
 |\alpha_p-1|\,\|\mathbf M\|_{\Pi,\infty}\le(13B/6)\sqrt{2\Lambda/(nmp)}
 \le4\Gamma(13\sqrt2/6)u_R.
\end{equation*}
Now $U_R=4\Gamma(\sqrt{2\alpha_p}\,u_R+\alpha_p v_R)\le8\Gamma(u_R+v_R)$.
Combining the last two bounds yields error at most
$6\beta_R(\mathbf M)+4\Gamma(C_{\rm or}u_R+6v_R)
\le C_{\rm or}(\beta_R(\mathbf M)+\widetilde\psi_R)$, since
$C_{\rm or}:=6+13\sqrt2/6\ge6/\eta$.
Take the infimum, use $\widetilde\psi_R\le4\psi_R$ and apply \cref{lem:optimizer-transfer}.
At $R=n$, $\beta_n=0$ and $\widehat L_n=n$, giving the unprojected term.
\end{proof}

\section{From subspace estimation to regret}
\label{app:pca-proofs}

We control the HeteroPCA reconstruction rank and leading eigenspace, extend the
coordinate error along the retained path, and evaluate the oracle at \(r_\star\)
and the identity before averaging over the split.

\subsection{General subspace conditions and regret}
\label{app:general-subspace}

For a rank-\(r_\star\) matrix \(\mathbf H\in\R^{n\times m'}\), write its
compact singular value decomposition as
\(\mathbf H=\mathbf U_H\boldsymbol\Sigma_H\mathbf V_H^\top\).
The quantities in \eqref{eq:full-matrix-geometry} have the equivalent
singular-vector representation
\begin{equation*}
\mu(\mathbf H)=\max\left\{
\frac n{r_\star}\|\mathbf U_H\|_{2,\infty}^2,
\frac{m'}{r_\star}\|\mathbf V_H\|_{2,\infty}^2,
\frac{nm'\|\mathbf H\|_{\max}^2}{\|\mathbf H\|_F^2}\right\},\qquad
\kappa(\mathbf H)=\frac{\sigma_1(\mathbf H)}{\sigma_{r_\star}(\mathbf H)}.
\end{equation*}
Indeed, writing \(\mathbf A=\mathbf W\boldsymbol\Sigma\mathbf V^\top\)
with \(\mathbf W\in\mathbb O_{r_\star,r_\star}\) and
\(\mathbf V\in\mathbb O_{m,r_\star}\) gives
\(\mathbf M=(\mathbf U\mathbf W)\boldsymbol\Sigma\mathbf V^\top\).
We have
\begin{equation*}
\|\mathbf U\mathbf W\|_{2,\infty}=\|\mathbf U\|_{2,\infty},\qquad
\mathbf A^\top(\mathbf A\mathbf A^\top)^{-1}\mathbf A
=\mathbf V\mathbf V^\top,\qquad
\|\mathbf M\|_F=\|\mathbf A\|_F.
\end{equation*}
Together with \(\sigma_\ell(\mathbf M)=\sigma_\ell(\mathbf A)\),
\(1\le\ell\le r_\star\), these identities show that the two representations
agree exactly. We use the singular-vector representation for
\(\mathbf H\) and the fold submatrices below.

Write \(m_f:=|I_f|\) and \(d_f:=n\vee m_f\), \(f\in\{1,2\}\).
Condition on a split for which both fold matrices have rank \(r_\star\).
In the compact decomposition \(\mathbf M_f=\mathbf U_f\boldsymbol\Sigma_f\mathbf V_f^\top\),
the frames \(\mathbf U_f\) and \(\mathbf V_f\) have \(r_\star\) columns and
\(n\) and \(m_f\) rows, respectively. Both folds span the full column space,
so \(\mathbf U_f\mathbf U_f^\top=\mathbf U\mathbf U^\top\).
Write \(\mu_f:=\mu(\mathbf M_f)\) and \(\kappa_f:=\kappa(\mathbf M_f)\),
and let \(\mu:=\max_{f\in\{1,2\}}\mu_f\) and \(\kappa:=\max_{f\in\{1,2\}}\kappa_f\).

We impose the sampling, signal, and dimension conditions below on both folds,
together with the last inequality for the incoherence screen.
\begin{align}
p&\ge C_1\max\left\{
\frac{\mu_f\kappa_f^4r_\star\log^2 d}{\sqrt{nm_f}},
\frac{\mu_f\kappa_f^8r_\star\log^3 d}{m_f}\right\},
\label{eq:pca-sampling}\\
\frac{\sigma}{\sigma_{r_\star}(\mathbf M_f)}
&\le c_1\min\left\{
\frac{\sqrt p}{\kappa_f(nm_f)^{1/4}\log d},
\frac1{\kappa_f^3}\sqrt{\frac p{n\log^3 d}}\right\},
\label{eq:pca-snr}\\
n&\ge C_1\{\kappa_f^4\mu_f r_\star+\mu_f^2r_\star\log^2 d\},\qquad
m_f\ge C_1r_\star\log^4 d,
\label{eq:pca-rank}\\
C_2\mu\kappa^4r_\star&\le\bar L,\qquad \bar L:=\min\{n,R_{\max}\Lambda\}.
\label{eq:true-rank-admission}
\end{align}
Here \(C_1\) is sufficiently large and \(c_1\) is sufficiently small.
The first two conditions control fluctuations caused by missing entries
and observation noise. The dimension bounds control the loss of signal
on the deleted diagonal and ensure accuracy of its reconstruction.
In \eqref{eq:true-rank-admission}, \(C_2\) is the universal constant of
\cref{lem:leading-prefix-pca}. This condition ensures that the screen retains \(r_\star\).

For the matrix \(\mathbf H\) above, define the subspace error bound
\begin{align}
\varepsilon(\mathbf H):={}&
\frac{\mu(\mathbf H)\kappa(\mathbf H)^2r_\star\log d}{p\sqrt{nm'}}
+\sqrt{\frac{\mu(\mathbf H)\kappa(\mathbf H)^4r_\star\log d}{pm'}}
\notag\\
&+\frac{\sigma^2}{\sigma_{r_\star}^2(\mathbf H)}
 \frac{\sqrt{nm'}\log d}{p}
+\frac{\sigma\kappa(\mathbf H)}{\sigma_{r_\star}(\mathbf H)}
 \sqrt{\frac{n\log d}{p}},
\qquad \varepsilon_0:=\max_{f\in\{1,2\}}\varepsilon(\mathbf M_f).
\label{eq:pca-error}
\end{align}
Under \eqref{eq:pca-sampling} and \eqref{eq:pca-snr}, the constants can
be chosen so that \(\varepsilon(\mathbf M_f)\) is a sufficiently small
multiple of \((\kappa_f^2\log d)^{-1}\); see
\eqref{eq:pca-smallness-implication}.

The effective number of actions is \(n_*:=n/(\mu\kappa^4r_\star)\),
where the denominator bounds the product of rank and subspace incoherence for the
estimated rank-\(r_\star\) projector up to a universal constant.
The subspace-estimation term \(G_\Pi:=B_\Pi\varepsilon_0\sqrt{\bar L}\)
combines the payoff amplitude, the subspace error bound, and the factor
\(\sqrt{\bar L}\) by which a retained projector can amplify one action's error. Under
\eqref{eq:true-rank-admission}, \(\kappa^2\sqrt{\mu r_\star}\le\sqrt{\bar L}\),
so \(G_\Pi\) also bounds the projection bias at projection rank \(r_\star\). The next
theorem evaluates the oracle inequality at \(R=r_\star\) and at the identity.

\begin{theorem}
\label{thm:adaptive-projected-general}
Assume \(n,m\ge2\), the observation and decision model of
\cref{sec:problem} with \(\Gamma\ge B+\sigma\), the factorization
\eqref{eq:factor-model}, and \(r_\star\le R_{\max}\le n\). Let
\(\widehat{\boldsymbol x}\) be the allocation from \cref{alg:leverage-safe-projection}
with profile complexities satisfying \cref{def:profile-complexities}.
Conditional on any column split for which both fold submatrices have rank
\(r_\star\) and \eqref{eq:pca-sampling}, \eqref{eq:pca-snr},
\eqref{eq:pca-rank}, and \eqref{eq:true-rank-admission}
hold, with probability at least
\(1-\delta-C(d_1^{-10}+d_2^{-10}),\)
both reconstruction ranks satisfy \(\check r_f=r_\star\), projection rank \(r_\star\) is retained,
\(r_\star\in\widehat{\mathcal R}\), and
\begin{equation}
\begin{split}
\Reg_{\mathbf M}(\widehat{\boldsymbol x})
\le C\min\Bigg\{&
 \Gamma\left[\frac{K_{\Pi,2}(\Lambda)}{\sqrt p}
                  +\frac{K_{\Pi,\infty}(\Lambda)}p\right],\Gamma\left[\frac{K_{\Pi,2}(\Lambda)}{\sqrt{p n_*}}
                  +\frac{K_{\Pi,\infty}(\Lambda)}{p n_*}\right]
 +G_\Pi\Bigg\}.
\end{split}
\label{eq:unified-adaptive-regret}
\end{equation}
The HeteroPCA conditions imply the sampling condition of
\cref{thm:pathwise-oracle}.
\end{theorem}

When \(R_{\max}=r_\star\), \cref{app:signal-cap-proof} shows that
\(B_\Pi\kappa^2\sqrt{\mu r_\star}\,\varepsilon_0\) can replace \(G_\Pi\)
in \eqref{eq:unified-adaptive-regret}.

\subsection{Reconstruction rank and subspace accuracy}

The four terms in \eqref{eq:pca-error} satisfy
\begin{equation}
\varepsilon(\mathbf M_f)
\le\frac1{\kappa_f^2\log d}
 \left\{C_1^{-1}+C_1^{-1/2}+c_1^2+c_1\right\}.
\label{eq:pca-smallness-implication}
\end{equation}
Indeed, the sampling inequalities control the first two terms, and the
signal inequalities control the two noise terms. Choosing \(C_1\) large
and \(c_1\) small makes this bound an arbitrarily small multiple of
\((\kappa_f^2\log d)^{-1}\).

We first state the fixed-rank HeteroPCA bound, then verify its hypotheses
for the incomplete observations and prove that the reconstruction rank equals \(r_\star\).

\begin{lemma}[Fixed-rank HeteroPCA bound]
\label{lem:heteropca-input}
Let \(\mathbf Y=\mathbf F+\mathbf E\in\R^{n_1\times n_2}\), where
\(\mathbf F=\mathbf U_F\boldsymbol\Sigma_F\mathbf V_F^\top\) is a
deterministic rank-\(r_\star\) matrix in compact singular value decomposition,
with smallest singular value
\(s_{r_\star}>0\), largest singular value \(s_1\), condition number \(\kappa:=s_1/s_{r_\star}\),
and the three-part incoherence bound \(\mu\) used in \eqref{eq:full-matrix-geometry}.
The entries of \(\mathbf E\) are independent, centered, have variances
at most \(v^2\) for \(v>0\), and are bounded in magnitude by \(b_0\).
With \(d':=n_1\vee n_2\), set
\(Z:=v^2\sqrt{n_1n_2}\,\log d'+v s_1\sqrt{n_1\log d'}\). Suppose
\[
\begin{gathered}
 b_0\le C_b\,v
 \frac{\min\{\sqrt{n_2},(n_1n_2)^{1/4}\}}{\sqrt{\log d'}},\qquad
 n_1\ge C\{\kappa^4\mu r_\star+\mu^2r_\star\log^2 d'\},\quad
\\
 n_2\ge Cr_\star\log^4 d',\qquad
 Z\le c\,s_{r_\star}^2/\kappa^2.
\end{gathered}
\]
Run rank-\(r_\star\) HeteroPCA on \(\mathbf Y\), starting with its
diagonal-deleted Gram matrix, for at least
\(C\log_+(s_1^2/Z)\) iterations, where \(\log_+(x):=\max\{1,\log x\}\).
With probability at least \(1-C(d')^{-10}\), its final Gram estimate
\(\mathbf G\) satisfies \(\|\mathbf G-\mathbf F\mathbf F^\top\|_{\rm op}\le CZ\).
For its leading frame \(\widehat{\mathbf U}\) and Procrustes rotation \(\mathbf O\),
the error \(\mathbf D:=\widehat{\mathbf U}\mathbf O-\mathbf U_F\) satisfies
\[
 \|\mathbf D\|_{\rm op}\le CZ/s_{r_\star}^2,\qquad
 \|\mathbf D\|_{2,\infty}\le C\sqrt{\mu r_\star/n_1}\,Z/s_{r_\star}^2 .
\]
The constants are universal once the numerical tail constant \(C_b\)
is fixed.
\end{lemma}

\begin{proof}
Under the conditions of their Theorem~5, \citet{yan2024hetero} derive
the Gram and frame bounds in \href{https://doi.org/10.1214/24-AOS2366SUPP}{Appendix~C of their supplementary material}.
Their equation~(6.14) gives the rowwise bound (Lemma~6 of the supplement).
For the variance
notation in their Assumption~3, put $s:=\max\{1,b_0\}$ and apply the
result to $\mathbf Y/s$. Each rescaled noise entry $e:=E_{ij}/s$
satisfies $|e|\le1$, so both $\operatorname{Var}(e)$ and
$\operatorname{Var}(e^2)$ are bounded by $\mathbb E e^2\le(v/s)^2$.
Use $v/s$ as every row bound. Rescaling divides each Gram iterate and
$Z$ by $s^2$ and preserves the fitted eigenspaces.
\end{proof}

The observation noise need not be bounded or symmetric. The following
mean-preserving coupling allows the bounded-noise result to be applied
to the centered sub-Gaussian model.

\begin{lemma}[Mean-preserving noise coupling]
\label{lem:mean-preserving-coupling}
If \(\E e^{\lambda X}\le e^{\lambda^2\sigma^2/2}\), then for \(d\ge2\)
there is a centered \(\widetilde X\) on an enlarged probability space with
\begin{equation*}
|\widetilde X|\le t_d:=\sigma\sqrt{32\log d},\qquad
\E\widetilde X^2\le2\sigma^2,\qquad
\Pp(\widetilde X\ne X)\le6d^{-16}.
\end{equation*}
Independent variables can be coupled independently.
\end{lemma}

\begin{proof}
The claim is immediate if \(\sigma=0\). Otherwise put
\(A:=\{|X|\le t_d\}\) and \(m_t:=\E[X\ind\{A\}]\). Tail integration gives
\(\Pp(A^c)\le2d^{-16}\) and \(|m_t|\le2(t_d+\sigma^2/t_d)d^{-16}\).
Independently of \(X\), draw a Bernoulli variable with success probability
\(q:=|m_t|/(t_d+|m_t|)\). On success set
\(\widetilde X:=-\operatorname{sign}(m_t)t_d\); otherwise set
\(\widetilde X:=X\ind\{A\}\). Its mean is zero, and
\[
\Pp(\widetilde X\ne X)\le2d^{-16}+q\le6d^{-16},\qquad
\E\widetilde X^2\le\sigma^2+|m_t|t_d\le2\sigma^2.
\]
Coordinatewise independent auxiliary draws preserve independence.
\end{proof}

\begin{lemma}[Observable noise bound]
\label{lem:observable-noise-edge}
Under \eqref{eq:pca-sampling} and \eqref{eq:pca-snr}, conditional on a
fold of rank $r_\star$, with probability at least $1-Cd^{-12}$ we have
\[
 p/2\le\widehat p_f\le2p,\qquad
 a_{f,r_\star+1}\le C \widehat p_f\sqrt{n d_f}\,\|\mathbf X_f\|_{\max}^2\log d .
\]
\end{lemma}
\begin{proof}
By \eqref{eq:pca-sampling}, $pnm_f\ge C\log^2 d$. A binomial tail
bound gives the claim for $\widehat p_f$ with failure probability
$Cd^{-15}$. Assume $r_\star<n$, as $a_{f,n+1}=0$.

Write $L:=\log d$, $s:=p\sqrt{nm_f}$ and $\mathbf F:=p\mathbf M_f$.
By \cref{lem:mean-preserving-coupling}, the observed block agrees,
except with probability $6d^{-14}$, with a block $\mathbf X\in\R^{n\times m_f}$ of mean
$\mathbf F$ whose largest absolute entry $Y$ is bounded by
$B_0:=\|\mathbf M_f\|_{\max}+\sigma\sqrt{32L}$.
Entry incoherence, \eqref{eq:pca-sampling} and \eqref{eq:pca-snr} give
\[
 s\ge C_1\mu_f\kappa_f^4 r_\star L^2,\qquad
 \frac{B_0^2L}{\|\mathbf F\|_{\rm op}^2}
 \le\frac{2\mu_f r_\star L}{s^2}+\frac{64c_1^2}{\kappa_f^4s}
 \le\frac{c}{s}
\]
for sufficiently small $c$.

For $X^u_{ij}:=X_{ij}\ind\{|X_{ij}|\le u\}$, write
$\mathbf F_u:=\E\mathbf X^u$ and $\boldsymbol\Delta_u:=\mathbf F_u-\mathbf F$.
Summing the discarded expectations, with $q(u):=\sum_{i\in[n],\,j\in[m_f]}\Pp(|X_{ij}|>u)$, gives
\[
 \sum_{i\in[n],\,j\in[m_f]}|(\Delta_u)_{ij}|\le B_0q(u),\qquad
 \|\boldsymbol\Delta_u\|_F^2\le B_0^2q(u).
\]
At $u_0:=\|\mathbf F\|_{\rm op}/(2s)$, the bound $|(F_{u_0})_{ij}|\le pu_0$
gives $\|\mathbf F_{u_0}\|_{\rm op}\le\|\mathbf F\|_{\rm op}/2$.
Hence $q(u_0)\ge\|\mathbf F\|_{\rm op}^2/(4B_0^2)\ge20L$.

Double the level from $u_0$ until it reaches $B_0$. This takes $O(1+L)$
levels since $B_0^2/u_0^2\le4cs/L$. By independence,
$\Pp(Y\le u)\le e^{-q(u)}$. A union bound at $u_0$ and at levels
with $q(u)>20L$ gives, for the first $u\ge Y$ and except with
probability $C(1+L)d^{-20}$,
\[
 u_0<Y\le u\le2Y,\qquad \mathbf X^u=\mathbf X,\qquad q(u)\le20L .
\]

At each fixed level let $\boldsymbol w_j$ be the columns of
$\mathbf W:=\mathbf X^u-\mathbf F_u$. For
$\mathbf D_j:=\operatorname{offdiag}(\boldsymbol w_j\boldsymbol w_j^\top)$,
independence gives $\E\mathbf D_j=0$ and makes $\E\mathbf D_j^2$ diagonal.
Its $i$th diagonal entry is $\sum_{\ell\in[n],\,\ell\ne i}\E W_{ij}^2\,\E W_{\ell j}^2$,
which is at most $np^2u^4$ since $\E W_{ij}^2\le pu^2$.
Restrict column $j$ to the event $A_j$ of at most $C(pn+L)$ observations.
Then $\Pp(A_j^c)\le d^{-18}$ and $\|\boldsymbol w_j\|_2\le Cu\sqrt{pn+L}$
on $A_j$. The centered summands $\mathbf D_j\ind_{A_j}-\E(\mathbf D_j\ind_{A_j})$
have norms at most $Cu^2(pn+L)$ and total variance at most $nm_fp^2u^4$.
The total centering correction is at most $8nm_f u^2d^{-18}$ since
$\|\mathbf D_j\|_{\rm op}\le8nu^2$ everywhere.

Apply matrix Bernstein to these summands \citep[Theorem~1.4]{tropp2012user}
and scalar Bernstein to the row sums $\sum_{j\in[m_f]} W_{ij}(F_u)_{ij}$, using
$|(F_u)_{ij}|\le pu$. A union bound over the grid and the column events gives,
except with probability $C(1+L)d^{-15}$,
\begin{align*}
 \|\operatorname{offdiag}(\mathbf W\mathbf W^\top)\|_{\rm op}
 &\le Cu^2\{p\sqrt{nm_f L}+(pn+L)L\},\\*
 \|\operatorname{diag}(\mathbf W\mathbf F_u^\top)\|_{\rm op}
 &\le Cu^2\{p^{3/2}\sqrt{m_f L}+pL\}.
\end{align*}
At the selected level, $q(u)\le20L$ gives
\[
 \|\mathbf W\boldsymbol\Delta_u^\top\|_{\rm op}
 \le \max_{j\in[m_f]}\|\boldsymbol w_j\|_2\sum_{i\in[n],\,j\in[m_f]}|(\Delta_u)_{ij}|
 \le C\{u^2(pn+L)L+B_0^2L\}.
\]

For any unit $v\perp\operatorname{col}(\mathbf F)$,
$\mathbf F_u^\top v=\boldsymbol\Delta_u^\top v$.
Expand $\mathbf X=\mathbf F_u+\mathbf W$ and drop the nonpositive
quadratic form from $-\operatorname{diag}(\mathbf F_u\mathbf F_u^\top)$.
The preceding bounds give
\begin{align*}
 v^\top\operatorname{offdiag}(\mathbf X\mathbf X^\top)v
 &\le \|\operatorname{offdiag}(\mathbf W\mathbf W^\top)\|_{\rm op}
      +2\|\operatorname{diag}(\mathbf W\mathbf F_u^\top)\|_{\rm op}
      +2\|\mathbf W\boldsymbol\Delta_u^\top\|_{\rm op}
      +\|\boldsymbol\Delta_u\|_F^2\\
 &\le CpY^2\sqrt{n d_f}\,L ,
\end{align*}
where $B_0^2L\le4csu_0^2$, $s\ge C L^2$ and
$n\vee\sqrt{nm_f}=\sqrt{n d_f}$. The min--max principle and
$p\le2\widehat p_f$ give the claim after summing the failure probabilities.
\end{proof}

\begin{lemma}[Reconstruction rank and subspace error]
\label{lem:leading-prefix-pca}
Assume \(r_\star\le R_{\max}\le n\) and
\cref{eq:pca-sampling,eq:pca-snr,eq:pca-rank}. There is an event
\(\mathcal E_U\) with \(\Pp(\mathcal E_U^c)\le C(d_1^{-10}+d_2^{-10})\)
on which each fold has \(\check r_f=r_\star\) and admits a rotation
\(\mathbf O_f\in\mathbb O_{r_\star,r_\star}\) such that both the frame error
\(\boldsymbol\Delta_f:=\widehat{\mathbf U}_{f,1:r_\star}\mathbf O_f-\mathbf U_f\)
and the projection residual \((\mathbf I_n-\widehat{\mathbf P}_{f,r_\star})\mathbf U\)
obey the same two bounds. Writing \(\mathbf D\) for either matrix, we have
\begin{equation}
 \|\mathbf D\|_{\rm op}\le C\varepsilon(\mathbf M_f),\qquad
 \|\mathbf D\|_{2,\infty}\le C\kappa_f^2\sqrt{\frac{\mu_f r_\star}{n}}\,\varepsilon(\mathbf M_f).
 \label{eq:pca-rowwise}
\end{equation}
Moreover, \(L(\widehat{\mathbf P}_{f,R})\le C_2\mu_f\kappa_f^4r_\star\)
for every \(1\le R\le r_\star\), with a universal \(C_2\ge1\).
\end{lemma}

\begin{proof}
Fix a fold and write \(\mathbf H:=\mathbf M_f\), \(m':=m_f\),
\(b:=\|\mathbf H\|_{\max}\), and \(d':=n\vee m'\). Couple its
observation noises using \cref{lem:mean-preserving-coupling}. The
coupled block \(\widetilde{\mathbf X}\) equals \(\mathbf X_f\) except
on an event of probability at most
\(6nm'(d')^{-16}\le6(d')^{-14}\). It has the representation
\[
\widetilde{\mathbf X}=p\mathbf H+\mathbf E,\qquad
E_{ij}:=(\omega_{ij}-p)H_{ij}+\omega_{ij}\widetilde\varepsilon_{ij}.
\]
The entries of \(\mathbf E\) are independent and centered, with
\begin{equation}
\E E_{ij}^2\le p(b^2+2\sigma^2)=:v^2,\qquad
|E_{ij}|\le b+\sigma\sqrt{32\log d'}=:b_0.
\label{eq:heteropca-noise-envelope}
\end{equation}
These are upper bounds only; no lower bound on the variances is needed.
Since $b_0^2/v^2\le C\log d'/p$ and \eqref{eq:pca-sampling} gives
$p\min\{\sqrt{nm'},m'\}\ge C\log^2 d$, the magnitude condition of
\cref{lem:heteropca-input} holds.

The singular values of the mean \(p\mathbf H\) are \(p\sigma_a(\mathbf H)\).
By entry incoherence,
\[
b^2\le\frac{\mu(\mathbf H)\|\mathbf H\|_F^2}{nm'}
\le\frac{\mu(\mathbf H)\kappa(\mathbf H)^2r_\star\,
                 \sigma_{r_\star}^2(\mathbf H)}{nm'}.
\]
Using this inequality and \eqref{eq:heteropca-noise-envelope}, the quantity
\(Z\) of \cref{lem:heteropca-input} for this fold satisfies
\begin{equation}
Z_f:=v^2\sqrt{nm'}\log d'+vp\sigma_1(\mathbf H)\sqrt{n\log d'},
\qquad \frac{Z_f}{p^2\sigma_{r_\star}^2(\mathbf H)}\le C\varepsilon(\mathbf H).
\label{eq:heteropca-noise-comparison}
\end{equation}
The two summands in \(Z_f\) give, respectively, the first and third
terms, and the second and fourth terms, of \eqref{eq:pca-error}.
The dimension and signal requirements of \cref{lem:heteropca-input}
now follow from \eqref{eq:pca-rank} and
\eqref{eq:pca-smallness-implication}.

Positive rank gives $b>0$. Dividing $p^2\sigma_1^2(\mathbf H)\le p^2nm'b^2$
by $Z_f\ge pb^2\sqrt{nm'}\log d'$ gives
$p^2\sigma_1^2(\mathbf H)/Z_f\le p\sqrt{nm'}/\log d'\le d'$.
Thus $T=\lceil C\log d\rceil$ suffices for a large universal $C$, including
when the observation noise is zero.

For the analysis, fix the reconstruction rank at the population value
\(r_\star\) before applying \cref{lem:heteropca-input}. Run this HeteroPCA on
\(\widetilde{\mathbf X}\), and call its final matrix
\(\mathbf G^\circ\). On the event in \cref{lem:heteropca-input},
\(\|\mathbf G^\circ-\mathbf S\|_{\rm op}\le CZ_f\) for
\(\mathbf S:=p^2\mathbf M_f\mathbf M_f^\top\).
Write \(\widetilde{\mathbf G}^{(0)}:=
\operatorname{offdiag}(\widetilde{\mathbf X}\widetilde{\mathbf X}^\top)\).
Every update keeps these off-diagonal entries, so
\begin{align*}
\|\widetilde{\mathbf G}^{(0)}-\mathbf S\|_{\rm op}
&\le2CZ_f+\|\operatorname{diag}(\mathbf S)\|_{\rm op}
\le2CZ_f+\frac{\mu_f r_\star}{n}\|\mathbf S\|_{\rm op}.
\end{align*}
Put $b_S:=\|\mathbf S\|_{\rm op}$, $K:=\kappa_f^2$ and $L:=\log d$.
The calculation in \eqref{eq:heteropca-noise-comparison}, using $L$
in place of $\log d'$, and \eqref{eq:pca-smallness-implication} give
\[
 \frac{v^2\sqrt{nm'}L+v\sqrt{b_S nL}}{b_S}
 \le \frac{\eta_0}{K^2 L}.
\]
Here and below $\eta_0$ can be taken arbitrarily small by increasing
$C_1$ and decreasing $c_1$. Since
$\mu_f r_\star/n\le1/(C_1 K^2)$ and $\lambda_{r_\star}(\mathbf S)=b_S/K$,
Weyl's inequality gives $b_S/2\le a_{f,1}\le2b_S$ and
$a_{f,r_\star}\ge b_S/(2K)$ on the event where the coupled and
observed blocks agree. There is a sharper upper bound beyond the
signal. The initial matrix equals $\mathbf S-\operatorname{diag}(\mathbf S)
+\operatorname{offdiag}(\mathbf G^\circ-\mathbf S)$, so
$a_{f,r_\star+1}\le2CZ_f$ by the min--max principle.

Let $h:=2\widehat p_f\sqrt{n d_f}\,\|\mathbf X_f\|_{\max}^2/b_S$ and
$z:=a_{f,r_\star+1}/b_S$. On the event in \cref{lem:observable-noise-edge},
$p/2\le\widehat p_f\le2p$. On the coupling event
$p\|\mathbf X_f\|_{\max}^2\le C v^2 L$. Using
$\sqrt{n d_f}=n\vee\sqrt{nm'}$ and the preceding bound on $v$ gives
\[
 h\le C\max\!\left\{\frac{v^2\sqrt{nm'}L}{b_S},
                         \left(\frac{v\sqrt{b_S n L}}{b_S}\right)^2\right\}
 \le \frac{C\eta_0}{K^2L}.
\]
The one-sided bound $a_{f,r_\star+1}\le2CZ_f$ and
\cref{lem:observable-noise-edge} together give
$z\le\min\{C\eta_0/(K^2L),CLh\}$.

Write $x_j:=a_{f,j}/b_S$ and $\tau:=t_f/b_S=\min\{x_1/(16L^2),h\}>0$.
The ratios $Q_j:=(x_j+\tau)/(x_{j+1}+\tau)$ equal one plus the
criterion in \eqref{eq:reconstruction-rank}. On either side of the true rank,
\[
 Q_j\le \frac{x_1}{x_{r_\star}}\le4K \quad(j<r_\star),\qquad
 Q_j\le1+\frac z\tau=1+\max\!\left\{\frac{16L^2z}{x_1},\frac zh\right\}
     \le C L \quad(j>r_\star).
\]
At $r_\star$, $Q_{r_\star}\ge x_{r_\star}/(z+\tau)
\ge K L/(C\eta_0)$. Taking $\eta_0$ sufficiently small makes this
larger than both competing bounds. Thus $\check r_f=r_\star$.

We also check that the algebraic eigenvalue ordering in
\cref{alg:heteropca-reconstruction} agrees with the rank truncation in
\cref{lem:heteropca-input}. Set
\[
\nu:=\|\operatorname{offdiag}
 (\widetilde{\mathbf X}\widetilde{\mathbf X}^\top-\mathbf S)\|_{\rm op},
\quad h_U:=\|\mathbf U_f\|_{2,\infty}^2,
\quad \lambda:=\lambda_{r_\star}(\mathbf S).
\]
For the rank-\(r_\star\) iterates \(\mathbf N^{(t)}\), let
\(d_t:=\|\operatorname{diag}(\mathbf N^{(t)}-\mathbf S)\|_{\rm op}\)
and \(e_t:=\nu+d_t\). If \(e_t\le c_0\lambda\) for a sufficiently
small numerical \(c_0\), spectral perturbation gives
\[
\|\mathcal H_{r_\star}(\mathbf N^{(t)})-\mathbf S\|_{\rm op}\le2e_t,
\qquad
\|\mathbf U_t\|_{2,\infty}\le\sqrt{h_U}+Ce_t/\lambda,
\]
where \(\mathbf U_t\) spans the leading
\(r_\star\)-dimensional eigenspace of \(\mathbf N^{(t)}\).
For symmetric low-rank matrices \(\mathbf F\) and \(\mathbf S\),
with column-space projectors \(\mathbf P_F\) and \(\mathbf P_U\),
\[
\mathbf F-\mathbf S
=\mathbf P_F(\mathbf F-\mathbf S)
 +(\mathbf I_n-\mathbf P_F)(\mathbf F-\mathbf S)\mathbf P_U.
\]
Taking a diagonal entry and applying Cauchy--Schwarz bounds its absolute
value by
\((\|\mathbf U_F\|_{2,\infty}+\|\mathbf U_f\|_{2,\infty})
\|\mathbf F-\mathbf S\|_{\rm op}\). Thus
\(d_{t+1}\le(4\sqrt{h_U}+Ce_t/\lambda)e_t\).
Here \(\nu\le2CZ_f\) and
\(d_0\le h_U\|\mathbf S\|_{\rm op}\). The dimension and smallness
conditions make \(e_0\le c_0\lambda\), \(\nu\le c_0\lambda/2\),
and \(4\sqrt{h_U}+Cc_0\le1/2\). Induction gives
\(e_t\le c_0\lambda\) for every iteration. The largest \(r_\star\)
eigenvalues of \(\mathbf N^{(t)}\) are at least \((1-c_0)\lambda>0\), while all remaining
eigenvalues have absolute value at most \(c_0\lambda\). Thus the
algebraic and largest-magnitude truncations agree throughout.

On the intersection of this event with
\(\{\widetilde{\mathbf X}=\mathbf X_f\}\), the actual reconstruction rank
is \(r_\star\) and the two routines coincide at every iteration. Applying \cref{lem:heteropca-input} and
\eqref{eq:heteropca-noise-comparison} gives the operator bound in
\eqref{eq:pca-rowwise} for \(\boldsymbol\Delta_f\) and the stronger rowwise
bound \(C\sqrt{\mu_f r_\star/n}\,\varepsilon(\mathbf M_f)\).
The stated rowwise bound follows since \(\kappa_f\ge1\).

The frame bounds give
\(\|\widehat{\mathbf U}_{f,1:r_\star}\|_{2,\infty}
\le C\kappa_f^2\sqrt{\mu_f r_\star/n}\), proving the leverage bound for
each prefix. Since \((\mathbf I_n-\widehat{\mathbf P}_{f,r_\star})\mathbf U_f
=-(\mathbf I_n-\widehat{\mathbf P}_{f,r_\star})\boldsymbol\Delta_f\),
the same operator bound holds for the residual. The inequality
\[
\|(\mathbf I_n-\widehat{\mathbf P}_{f,r_\star})\mathbf U_f\|_{2,\infty}
\le\|\boldsymbol\Delta_f\|_{2,\infty}
+\|\widehat{\mathbf U}_{f,1:r_\star}\|_{2,\infty}
 \|\boldsymbol\Delta_f\|_{\rm op}
\]
gives the rowwise bound. Replacing \(\mathbf U_f\) by \(\mathbf U\)
only changes its orthogonal basis. Adding the coupling failure
probabilities and taking a union bound over the two folds gives the
stated bound on \(\Pp(\mathcal E_U^c)\).
\end{proof}

\subsection{Projection bias across retained ranks}

\begin{lemma}
\label{lem:overspecified-prefix}
Under \eqref{eq:true-rank-admission}, on \(\mathcal E_U\),
\(r_\star\in\widehat{\mathcal R}\) and every retained candidate \(R'\ge r_\star\) satisfies
\begin{equation*}
\sqrt n\max_{f\in\{1,2\}}
\|(\mathbf I_n-\widehat{\mathbf P}_{f,R'})\mathbf U\|_{2,\infty}
\le C\varepsilon_0\sqrt{\bar L}.
\end{equation*}
In particular, \(\beta_{r_\star}(\mathbf M)\le C B_\Pi\varepsilon_0\sqrt{\bar L}=C G_\Pi\).
\end{lemma}

\begin{proof}
The bound on $L(\widehat{\mathbf P}_{f,r_\star})$ and the admission condition ensure that rank \(r_\star\) is retained.
For $R'=n$, the residual is zero. For a retained candidate
\(r_\star\le R'<n\), the difference
\(\mathbf D:=\widehat{\mathbf P}_{f,R'}-\widehat{\mathbf P}_{f,r_\star}\)
is an orthogonal projector orthogonal to \(\widehat{\mathbf P}_{f,r_\star}\).
With \(\mathbf E:=(\mathbf I_n-\widehat{\mathbf P}_{f,r_\star})\mathbf U\),
the residual is \((\mathbf I_n-\widehat{\mathbf P}_{f,R'})\mathbf U
=(\mathbf I_n-\mathbf D)\mathbf E\).
Since \(\|\boldsymbol e_i^\top\mathbf D\|_2^2
\le(\widehat{\mathbf P}_{f,R'})_{ii}\le\bar L/n\),
\[
\sqrt n\|(\mathbf I_n-\widehat{\mathbf P}_{f,R'})\mathbf U\|_{2,\infty}
\le\sqrt n\|\mathbf E\|_{2,\infty}
+\sqrt{\bar L}\|\mathbf E\|_{\rm op}
\le C\varepsilon_0\sqrt{\bar L}.
\]
Here the two residual bounds in \eqref{eq:pca-rowwise} and
\(\kappa^2\sqrt{\mu r_\star}\le\sqrt{\bar L}\) give the last step.
Apply the residual for the projector fitted on fold $f^c$ to
$\mathbf A_f\boldsymbol q_f$. Summing over $f$ and taking the supremum over
$\Pi$ gives the bias bound by the definition of $B_\Pi$.
\end{proof}

\subsection{Proof of the conditional regret bound}

\phantomsection\label{proof:adaptive-projected-general}
\begin{proof}[Proof of \cref{thm:adaptive-projected-general}]
A block with \(m_f\ge m/2\) has \(d_f\ge d/2\), so its first subspace error
term gives \(\varepsilon_0\ge c(\log d)/(p\sqrt{nm})\).
For \(p\le1\) and \(nm\ge4\), the calibration error
\(\zeta_p(12\log d)\le C(\log d)/(p\sqrt{nm})\) is therefore at most \(C\varepsilon_0\).
Taking the small-error constant sufficiently small also ensures
$nmp\ge112\log d$, so the oracle's sampling condition holds.
On the intersection of the event of \cref{thm:projected-score} with \(\mathcal E_U\),
rank \(r_\star\) is retained and
\[
\psi_{r_\star}\le C\Gamma\left\{
\frac{K_{\Pi,2}(\Lambda)}{\sqrt{pn_*}}
+\frac{K_{\Pi,\infty}(\Lambda)}{pn_*}\right\},
\qquad \beta_{r_\star}(\mathbf M)\le CG_\Pi.
\]
Evaluate \eqref{eq:pathwise-regret-oracle} at both $r_\star$ and
$n$. The identity has zero projection bias and its sampling bound
$\psi_n$ is given by \eqref{eq:population-path-radius} with
$\widehat L_n=n$, giving the minimum in
\eqref{eq:unified-adaptive-regret}. The union bound gives
failure probability \(\delta+C(d_1^{-10}+d_2^{-10})\), absorbing
\(2d^{-12}\) into the polynomial term.
\end{proof}

\subsubsection{The signal-rank cap}
\label{app:signal-cap-proof}
For \(R_{\max}=r_\star\), admission gives
\(\widehat{\mathcal R}=\{1,\ldots,r_\star\}\cup\{n\}\).
The maximum in \(\beta_{r_\star}(\mathbf M)\) ranges over retained
projection ranks \(R'\ge r_\star\), hence over \(\{r_\star,n\}\).
Since the identity has zero bias, \(\beta_{r_\star}(\mathbf M)=b_{r_\star}(\mathbf M)\).
On \(\mathcal E_U\), the rowwise bound in \eqref{eq:pca-rowwise} and the definition
of \(B_\Pi\) bound this bias by \(C B_\Pi\kappa^2\sqrt{\mu r_\star}\,\varepsilon_0\).
Evaluating \eqref{eq:pathwise-regret-oracle} at \(r_\star\) gives this sharper bias
term in \eqref{eq:unified-adaptive-regret} on the event of
\cref{thm:adaptive-projected-general}, with the same stochastic term.

\subsection{Subspace preservation under random splitting}

Let $\mathbf S_A:=\mathbf A\mathbf A^\top\succ0$ and let $\boldsymbol a_j$ be column $j$ of
$\mathbf A$. Write $\nu:=(m/r_\star)\|\mathbf V\|_{2,\infty}^2\le\mu(\mathbf M)$.
Since $\mathbf A^\top\mathbf S_A^{-1}\mathbf A=\mathbf V\mathbf V^\top$,
$\nu=(m/r_\star)\max_{j\in[m]}\boldsymbol a_j^\top\mathbf S_A^{-1}\boldsymbol a_j$.

\begin{proposition}[Subspace preservation under a random split]
\label{prop:random-split-excitation}
For the partition in \cref{subsec:heteropca-construction}, with probability
at least
\(1-4r_\star\exp\{-cm/(\nu r_\star)\}-2e^{-m/18},\)
both folds satisfy $\tfrac14\mathbf S_A\preceq\mathbf A_f\mathbf A_f^\top
\preceq\tfrac34\mathbf S_A$ and $m/3\le m_f\le2m/3$. Equivalently,
\begin{equation*}
\frac14\mathbf M\mathbf M^\top
\preceq\mathbf M_f\mathbf M_f^\top
\preceq\frac34\mathbf M\mathbf M^\top,
\qquad \frac m3\le m_f\le\frac{2m}3.
\end{equation*}
In particular, both have rank \(r_\star\), and
\begin{align*}
\sigma_{r_\star}^2(\mathbf M_f)&\ge\tfrac14\sigma_{r_\star}^2(\mathbf M),
&\sigma_1^2(\mathbf M_f)&\le\tfrac34\sigma_1^2(\mathbf M),\\
\kappa(\mathbf M_f)&\le\sqrt3\,\kappa(\mathbf M),
&\mu(\mathbf M_f)&\le4\mu(\mathbf M).
\end{align*}
\end{proposition}

\phantomsection\label{proof:random-split-excitation}
\begin{proof}
The independent column assignments give
\(\xi_j:=\ind\{j\in I_1\}\stackrel{\rm ind}{\sim}\operatorname{Bernoulli}(1/2)\).
Let
\(\mathbf B_j:=\mathbf S_A^{-1/2}\boldsymbol a_j\boldsymbol a_j^\top
\mathbf S_A^{-1/2}\). Then
\(\sum_{j\in[m]}\mathbf B_j=\mathbf I_{r_\star}\),
\(\|\mathbf B_j\|_{\rm op}\le\nu r_\star/m\), and
\(\E\sum_{j\in[m]}\xi_j\mathbf B_j=\mathbf I_{r_\star}/2\).
Matrix Chernoff at relative deviation \(1/2\)
\citep[Corollary~5.2]{tropp2012user} puts this sum between
\(\mathbf I_{r_\star}/4\) and \(3\mathbf I_{r_\star}/4\), except with probability at most
\(4r_\star e^{-cm/(\nu r_\star)}\). Conjugate by \(\mathbf S_A^{1/2}\);
subtracting from \(\mathbf S_A\) gives the second fold. The fold-size
bound follows from Hoeffding's inequality
\citep[Theorem~2]{hoeffding1963probability}, since
\(\Pp\{|m_1-m/2|>m/6\}\le2e^{-m/18}\) and \(m_2=m-m_1\).
Both folds are nonempty on this event.

The covariance bounds give the singular-value comparisons. For $j\in I_f$,
the squared norm of the corresponding right singular row is
$\boldsymbol a_j^\top(\mathbf A_f\mathbf A_f^\top)^{-1}\boldsymbol a_j$.
It is at most $4\boldsymbol a_j^\top\mathbf S_A^{-1}\boldsymbol a_j\le4\nu r_\star/m$.
Multiplying by $m_f/r_\star$ and using $m_f\le2m/3$ bounds the column term
in $\mu(\mathbf M_f)$ by $8\nu/3$.
The row term is unchanged, since the two left singular bases have the
same action subspace. Finally,
\(\|\mathbf M_f\|_F^2\ge\|\mathbf M\|_F^2/4\) and
\(\|\mathbf M_f\|_{\max}\le\|\mathbf M\|_{\max}\) bound the entry term by
\(8\mu(\mathbf M)/3\). Combining the three bounds proves
\(\mu(\mathbf M_f)\le4\mu(\mathbf M)\).
\end{proof}

\begin{corollary}[Regret under a random split]
\label{cor:full-library-guarantee}
Let \(\mu(\mathbf M),\kappa(\mathbf M)\) and \(\varepsilon(\mathbf M)\)
be defined in \eqref{eq:full-matrix-geometry} and \eqref{eq:pca-error}.
Assume the observation, decision, scale, rank, and complexity assumptions
of \cref{thm:adaptive-projected-general}. Suppose $m\ge C_\star r_\star\log^4d$ and
$n\ge C_\star\{\mu(\mathbf M)\kappa(\mathbf M)^4r_\star+\mu(\mathbf M)^2r_\star\log^2d\}$.
If
\begin{align*}
p&\ge C_\star\max\left\{
\frac{\mu(\mathbf M)\kappa(\mathbf M)^4r_\star\log^2 d}{\sqrt{nm}},
\frac{\mu(\mathbf M)\kappa(\mathbf M)^8r_\star\log^3 d}{m}\right\},\\
\frac{\sigma}{\sigma_{r_\star}(\mathbf M)}
&\le c_\star\min\left\{
\frac{\sqrt p}{\kappa(\mathbf M)(nm)^{1/4}\log d},
\frac1{\kappa(\mathbf M)^3}\sqrt{\frac p{n\log^3 d}}\right\},
\end{align*}
and $C_\star\mu(\mathbf M)\kappa(\mathbf M)^4r_\star\le\min\{n,R_{\max}\Lambda\}$
for sufficiently large universal $C_\star$ and sufficiently small universal $c_\star>0$,
the theorem holds unconditionally with probability
at least
\(1-\delta-Cd^{-10}-4r_\star\exp\{-cm/(\nu r_\star)\}-2e^{-m/18}.\)
A deterministic bound uses \(\mu(\mathbf M),\kappa(\mathbf M),
\varepsilon(\mathbf M),B\) in place of \(\mu,\kappa,
\varepsilon_0,B_\Pi\), with a larger universal constant.
\end{corollary}

\phantomsection\label{proof:full-library-guarantee}
\begin{proof}
On the event in \cref{prop:random-split-excitation}, $m_f\ge m/3$ gives $d_f\ge d/3$.
The same proposition bounds $\sigma_{r_\star}(\mathbf M_f)$ from below by
$\sigma_{r_\star}(\mathbf M)/2$ and bounds $\mu(\mathbf M_f),\kappa(\mathbf M_f)$
from above by $4\mu(\mathbf M),\sqrt3\,\kappa(\mathbf M)$, respectively.
These comparisons imply the block conditions for sufficiently large
\(C_\star\) and sufficiently small \(c_\star\). Termwise comparison gives
\(\varepsilon_0\le C\varepsilon(\mathbf M)\).
Conditional on this
split, the observation model is unchanged and the theorem's failure is
at most \(\delta+Cd^{-10}\). Integrate over these splits and add their
failure probability. The deterministic bound also uses \(B_\Pi\le B\).
\end{proof}

\subsection{Proof of the low-rank regret bound}
\label{app:main-subspace-proof}

\phantomsection\label{proof:adaptive-projected}
\begin{proof}[Proof of \cref{thm:adaptive-projected}]
Let \(\mathcal E_I\) be the event in
\cref{prop:random-split-excitation}.
On $\mathcal E_I$, both folds have rank $r_\star$ and $d_f\ge d/3$.
Their incoherence, condition numbers and smallest singular values obey the
comparisons in \cref{prop:random-split-excitation}.
Since \(\mu(\mathbf M)\) and \(\kappa(\mathbf M)\) are bounded,
\eqref{eq:main-pca-sampling} bounds the missing-data and observation-noise
contributions separately. Together with the dimension conditions, it
implies \eqref{eq:pca-sampling}--\eqref{eq:pca-rank} for both folds,
after adjusting constants.
Increasing the dimension constant \(C\) also ensures
\(n\ge C_2\mu\kappa^4r_\star\) and
\(\Lambda\ge C_2\mu\kappa^4\), since the block geometry is bounded
and \(\Lambda\ge\log(16n)\).
Together with \(r_\star\le R_{\max}\), these inequalities imply
\eqref{eq:true-rank-admission} for the fixed \(\bar L\).
Termwise comparison of \eqref{eq:pca-error} with
\eqref{eq:main-pca-error} gives $\varepsilon_0\le C\varepsilon_{\mathbf M}$.
Bounded fold geometry also gives $n/(\mu\kappa^4r_\star)\asymp n/r_\star$.
Conditional on this split, \cref{thm:adaptive-projected-general} therefore
gives \eqref{eq:main-adaptive-regret}, and retains projection rank \(r_\star\), except
with probability at most \(\delta+Cd^{-10}\).

It remains to bound the split probability using the same assumptions.
The dimension condition gives \(m\ge Cr_\star\log^4 d\).
With \(\nu\le\mu(\mathbf M)=O(1)\), \(r_\star\le d\), and \(d\ge2\),
increasing $C$ if necessary gives
$4r_\star\exp\{-cm/(\nu r_\star)\}+2e^{-m/18}\le Cd^{-10}$. Integrating the
conditional guarantee over these splits and adding
\(\Pp(\mathcal E_I^c)\) proves the probability assertion of
\cref{thm:adaptive-projected}. The rank-cap refinement follows
from \cref{app:signal-cap-proof} and the same parameter comparisons.
\end{proof}

\section{Bounds for profile complexities}
\label{app:support-library}

We prove \cref{prop:profile-library}. Throughout, $\boldsymbol w\in\R^m$ has independent
centered coordinates satisfying \eqref{eq:bernstein-coordinate-model}. For deterministic $\boldsymbol v$, independence gives the first bound
below. The two-sided Chernoff bound used in \cref{lem:weighted-ipw-bernstein}
then gives the second with probability at least $1-2e^{-t}$ for every $t>0$.
\begin{align}
 \log\E e^{\lambda\boldsymbol v^\top\boldsymbol w}
 &\le\frac{a^2\|\boldsymbol v\|_2^2\lambda^2}{2(1-b\|\boldsymbol v\|_\infty|\lambda|/2)}
 \quad\text{for } b\|\boldsymbol v\|_\infty|\lambda|<2,
 \label{eq:profile-weighted-mgf}\\
 |\boldsymbol v^\top\boldsymbol w|
 &\le a\sqrt{2t}\,\|\boldsymbol v\|_2+(bt/2)\|\boldsymbol v\|_\infty.
 \label{eq:reference-support-envelope}
\end{align}

\subsection{Convex hulls of finitely many profiles}

The supremum of $|\boldsymbol q^\top\boldsymbol w|$ over the hull is its
maximum over the $K$ generators. The same holds for each norm in
\eqref{eq:effective-count-profile}. Applying \eqref{eq:reference-support-envelope}
at level $t+\log K$ and taking a union bound gives the threshold
$2(aK_{\Pi,2}(t)+bK_{\Pi,\infty}(t))$ with failure probability at most $2e^{-t}$, for
\begin{equation}
 K_{\Pi,2}(t):=\sqrt{(t+\log K)/(2s_2(\Pi))},\qquad
 K_{\Pi,\infty}(t):=(t+\log K)/(4s_\infty(\Pi)).
 \label{eq:finite-complexity-pair}
\end{equation}
The simplex inequalities $\|\boldsymbol q\|_\infty^2\le
\|\boldsymbol q\|_2^2\le\|\boldsymbol q\|_\infty$ imply
$s_\infty(\Pi)\le s_2(\Pi)\le s_\infty(\Pi)^2$. Both counts are at least $s$ when each generator is uniform on at
least $s$ scenarios. Increasing either
complexity preserves \eqref{eq:profile-complexity-tail-bound}, giving the
uniform bounds in \cref{tab:profile-complexities}.

\subsection{A Hilbert-space Bernstein bound}

\begin{lemma}\label{lem:hilbert-bernstein}
Let $w_j$ satisfy the conditions above and let $\boldsymbol f_j$ be deterministic
Euclidean vectors. With $T:=\sum_{j\in[m]}\|\boldsymbol f_j\|_2^2$ and
$J:=\max_{j\in[m]}\|\boldsymbol f_j\|_2$, for every $t>0$,
\[
 \Pp\left\{\left\|\sum_{j\in[m]}\boldsymbol f_jw_j\right\|_2>
 2a\sqrt{Tt}+(bJ/2)t\right\}\le 2e^{-t}.
\]
\end{lemma}
\begin{proof}
Let $D_j:=w_j-w'_j$ for an independent copy $\boldsymbol w'$. These differences
are independent and symmetric. For fixed norms of $\boldsymbol x,\boldsymbol y$,
convexity of $u\mapsto\cosh\sqrt u$ shows that the average of
$\cosh\|\boldsymbol x\pm\boldsymbol y\|_2$ is largest for collinear vectors,
where it equals $\cosh\|\boldsymbol x\|_2\cosh\|\boldsymbol y\|_2$.
Jensen's inequality over $\boldsymbol w'$, followed by conditioning successively
on the symmetric differences, therefore gives
\[
 \begin{aligned}
 \E\cosh\Bigl(\lambda\bigl\|\textstyle\sum_{j\in[m]}\boldsymbol f_jw_j\bigr\|_2\Bigr)
 &\le\E\cosh\Bigl(\lambda\bigl\|\textstyle\sum_{j\in[m]}\boldsymbol f_jD_j\bigr\|_2\Bigr)
 \\
 &\le\prod_{j\in[m]}\E\cosh(\lambda\|\boldsymbol f_j\|_2D_j)
 \le\exp\!\left(\frac{a^2T\lambda^2}{1-bJ\lambda/2}\right).
 \end{aligned}
\]
The last inequality follows by applying \eqref{eq:bernstein-coordinate-model}
to both copies for $\lambda>0$ with $bJ\lambda<2$. Since $e^u\le2\cosh u$,
Markov's inequality at $\lambda=\sqrt t/(a\sqrt T+bJ\sqrt t/2)$ gives the
claim for $a\sqrt T>0$. Otherwise the sum vanishes almost surely.
\end{proof}

\subsection{KL and Pearson neighborhoods of cluster mixtures}
\label{app:structured-divergence}

Write $\boldsymbol d_k:=\boldsymbol q^{(k)}-\boldsymbol q_0$ and
$D_\nu:=\max_{k\in[K]}\|\boldsymbol d_k\|_\nu$ for $\nu=2,\infty$. For
$D\in\{\KL,\chi^2\}$, the joint laws $\pi_k q_j^{(k)}$ and
$\pi_{0k}q_j^{(k)}$ have divergence $D(\boldsymbol\pi\Vert\boldsymbol\pi_0)$.
Marginalizing over $k$ gives
$D(\mathbf Q\boldsymbol\pi\Vert\mathbf Q\boldsymbol\pi_0)
\le D(\boldsymbol\pi\Vert\boldsymbol\pi_0)$
by \citet[Lemma~4.1]{csiszar2004information}. For disjoint component supports,
$j$ determines $k$, so applying the same contraction in reverse gives equality.
For either divergence, the support function is the maximum of
$\boldsymbol\pi^\top\mathbf Q^\top\boldsymbol z$ over feasible mixture weights.
The Pearson constraint is second-order conic. The KL dual is given in
\cref{app:kl-proofs}.

\paragraph{KL neighborhoods.}
For $0\le\rho\le1$, the second row of \cref{tab:profile-complexities} is
\begin{equation}
 K_{\Pi,2}(t):=\sqrt{2t}\|\boldsymbol q_0\|_2+2\sqrt{\rho t}\,D_2,
 \qquad K_{\Pi,\infty}(t):=(t/2)\|\boldsymbol q_0\|_\infty+\sqrt\rho\,tD_\infty.
 \label{eq:kl-local-complexities}
\end{equation}
If $\rho D_2=0$, apply \eqref{eq:reference-support-envelope} to $\boldsymbol q_0$.
If $a=0$, then $\boldsymbol w=0$ almost surely. Otherwise let
$X_k:=\boldsymbol d_k^\top\boldsymbol w$, $A:=aD_2$, $B':=bD_\infty/2$ and
$s:=A\sqrt t+B't$. The centering identity $\sum_{k\in[K]}\pi_{0k}X_k=0$ holds for every
realization. With $F:=\sum_{k\in[K]}\pi_{0k}e^{|X_k|/s}$, Jensen's inequality for $t\ge1$
and \eqref{eq:profile-weighted-mgf} for both signs give
\[
 \E F^t\le\sum_{k\in[K]}\pi_{0k}\E e^{t|X_k|/s}
 \le2\exp\!\left(\frac{A^2(t/s)^2}{2(1-B't/s)}\right)
 =2\exp\!\left(\frac{At^{3/2}}{2s}\right)\le2e^{t/2}.
\]
Hence $F\le e^{3/2}$ except on an event of probability $2e^{-t}$ or less.
For $|\lambda|s\le1$, the exponential series gives
$e^{\lambda x}-1-\lambda x\le(\lambda s)^2(e^{|x|/s}-1-|x|/s)$.
Averaging with $\boldsymbol\pi_0$ and using centering yields
$\log\sum_{k\in[K]}\pi_{0k}e^{\lambda X_k}\le c(\lambda s)^2$ on this event,
where $c:=e^{3/2}-1$. Apply the KL dual \eqref{eq:kl-support-dual} to each
of $\pm(X_k)_{k\in[K]}$ with reference weights $\boldsymbol\pi_0$. For
$\lambda=s^{-1}\sqrt{\rho/c}\le s^{-1}$, this bounds
$|\sum_{k\in[K]}\pi_k X_k|$ by $\rho/\lambda+c\lambda s^2=2\sqrt{c\rho}\,s$
simultaneously over all feasible weights.
Adding the fixed-profile bound \eqref{eq:reference-support-envelope} for
$\boldsymbol q_0$ and using $\sqrt c<2$ yields
$2(aK_{\Pi,2}(t)+bK_{\Pi,\infty}(t))$ with failure probability at most $4e^{-t}$.

\paragraph{Pearson neighborhoods.}
Let $\boldsymbol h_j:=(q_{0j},\sqrt\rho\,\boldsymbol f_j)$, where
$\boldsymbol f_j:=(\sqrt{\pi_{0k}}\,d_{kj})_{k=1}^K$. The third row is
\begin{equation}
 K_{\Pi,2}(t):=\sqrt{2t\sum_{j\in[m]}\|\boldsymbol h_j\|_2^2},\qquad
 K_{\Pi,\infty}(t):=(t/2)\max_{j\in[m]}\|\boldsymbol h_j\|_2,\qquad
 \|\boldsymbol h_j\|_2^2=q_{0j}^2+\rho\sum_{k\in[K]}\pi_{0k}d_{kj}^2.
 \label{eq:pearson-dictionary-pair}
\end{equation}
\begingroup
\spaceskip=0.333em plus 0.18em minus 0.16em
\noindent
For every feasible $\boldsymbol\pi$, weighted Cauchy--Schwarz bounds
$|\sum_{k\in[K]}(\pi_k-\pi_{0k})\boldsymbol d_k^\top\boldsymbol w|$ by
$\sqrt\rho\,\|\sum_{j\in[m]}\boldsymbol f_jw_j\|_2$. Adding
$|\boldsymbol q_0^\top\boldsymbol w|$ gives at most
$\sqrt2\,\|\sum_{j\in[m]}\boldsymbol h_jw_j\|_2$. By \cref{lem:hilbert-bernstein} this
is at most $2(aK_{\Pi,2}(t)+bK_{\Pi,\infty}(t))$ except with probability $2e^{-t}$.
The same event works for every compact convex subset.
\par\endgroup

\paragraph{Uniform clusters.}
If the components are uniform on disjoint clusters of sizes $s_k\ge s$,
then $\|\boldsymbol q_0\|_2\le1/\sqrt s$, $D_2\le\sqrt{2/s}$, and both
supremum norms in \eqref{eq:kl-local-complexities} are at most $1/s$.
For $j$ in cluster $k$, \eqref{eq:pearson-dictionary-pair} gives
$\|\boldsymbol h_j\|_2^2=[\pi_{0k}^2+\rho\pi_{0k}(1-\pi_{0k})]/s_k^2
\le\max\{1,\rho\}\pi_{0k}/s_k^2$. Summing over $j$ or taking the largest
coordinate gives the respective uniform-cluster bounds in
\cref{tab:profile-complexities}. This proves \cref{prop:profile-library}.

For \eqref{eq:routing-complexities}, put
$\theta_k:=\{\pi_{0k}^2+\rho\pi_{0k}(1-\pi_{0k})\}^{1/2}>0$.
For $s_k>0$ with $\sum_{k\in[K]} s_k=m$, Cauchy--Schwarz and summation give
\[
 \sum_{k\in[K]}\frac{\theta_k^2}{s_k}\ge\frac{(\sum_{k\in[K]} \theta_k)^2}{m},
 \qquad
 \max_{k\in[K]}\frac{\theta_k}{s_k}\ge\frac{\sum_{k\in[K]} \theta_k}{m}.
\]
Choosing $s_k:=m\theta_k/\sum_{h\in[K]}\theta_h$ attains both bounds.

\subsection{Support function of a KL neighborhood}
\label{app:kl-proofs}

Let $S_0:=\{j\in[m]:q_{0j}>0\}$ and let $\Pi_{\rm KL}(\rho)$ consist of distributions
on $S_0$ with $\KL(\boldsymbol q\Vert\boldsymbol q_0)\le\rho$. For $\rho>0$,
\citet[Theorems~1--2, equation~(14)]{hu2012kl} apply since $\boldsymbol z$
is bounded on this finite support, giving
\begin{equation}
 \vartheta_{\Pi_{\rm KL}(\rho)}(\boldsymbol z)
 =\inf_{\eta>0}\left\{\eta\rho+\eta\log\sum_{j\in S_0}q_{0j}e^{z_j/\eta}\right\}.
 \label{eq:kl-support-dual}
\end{equation}
By their Proposition~2, the limiting value $\max_{j\in S_0}z_j$ at $\eta\downarrow0$ is attained by a feasible profile exactly when $\rho\ge-\log q_0(A)$ for
$A:=\argmax_{j\in S_0}z_j$. For $\rho=0$, the feasible profile is
$\boldsymbol q_0$. Jensen's inequality bounds the dual expression below by $\boldsymbol q_0^\top\boldsymbol z$, and it approaches this value as
$\eta\to\infty$. See \citet{kocuk2021} for conic formulations.

\section{Minimax optimality and separation from matrix recovery}
\label{app:separation-proofs}

\subsection{Minimax lower and upper bounds}
\label{app:joint-minimax-proof}

\paragraph{Geometry and testing subfamily.}
Let $\mathbf U\boldsymbol\Sigma\mathbf V^\top$ be the compact SVD of
$\mathbf M\in\mathcal M_{\bar r}$, with rank $r$ and smallest nonzero
singular value $\sigma_r$. Since
$\sigma_r^2\|\boldsymbol e_i^\top\mathbf U\|_2^2\le
\|\boldsymbol e_i^\top\mathbf M\|_2^2\le mB^2$ and the analogous
column bound is $nB^2$, the first two terms in \eqref{eq:full-matrix-geometry}
are at most $nmB^2/(r\sigma_r^2)$. The same holds for the third by
$\|\mathbf M\|_F^2\ge r\sigma_r^2$. Since $\sigma_1\le B\sqrt{nm}$,
\eqref{eq:joint-minimax-model-class} gives
\begin{equation}
 \mu(\mathbf M)\le\bar r/(c_0^2r),\qquad
 \kappa(\mathbf M)\le\sqrt{\bar r}/c_0.
 \label{eq:joint-minimax-inherited-geometry}
\end{equation}
For \eqref{eq:joint-minimax-decision}, take the following rank-one family.
Conditional on each fixed parameter, draw all masks and outcomes independently
according to the second line.
\begin{align}
 \mathbf M&:=\boldsymbol u\boldsymbol v^\top,\qquad
 \boldsymbol u\in[B/2,B]^n,\quad \boldsymbol v\in[-1,1]^m,\quad
 |v_j|=1\ (j\notin S),
 \label{eq:joint-minimax-class}\\
 Y_{ij}&\in\{-\sigma,\sigma\},\quad
 \Pp(Y_{ij}=\sigma)=(1+M_{ij}/\sigma)/2,\quad
 \omega_{ij}\sim\mathrm{Bernoulli}(p),\quad X_{ij}:=\omega_{ij}Y_{ij}.
 \label{eq:joint-minimax-outcomes}
\end{align}
All outcome probabilities lie in $[1/4,3/4]$ since $\sigma\ge2B$.
The two-point law has mean $M_{ij}$ and range $2\sigma$, so Hoeffding's
lemma gives the required $\sigma$-sub-Gaussian bound on $Y_{ij}-M_{ij}$.
Every matrix has rank one and $\|\mathbf M\|_{\max}\le B$.
Since $m-Ks\ge m/2$ and $\sigma_1=\|\boldsymbol u\|_2\|\boldsymbol v\|_2$,
we have $B\sqrt{nm/8}\le\sigma_1\le B\sqrt{nm}$. For $c_0\le1/\sqrt8$,
these laws therefore belong to $\mathcal P_{\bar r}$. Positivity of the loadings
gives $V_{\mathbf M}(\boldsymbol x)=(\boldsymbol u^\top\boldsymbol x)
\min_{k\in[K]} s^{-1}\sum_{j\in S_k}v_j$.
Each draw of the signs below selects a fixed matrix, conditional on which
the outcomes are independent. For a randomized rule, include its independent seed.

\paragraph{Information from one column with an unknown sign.}
Give its coefficient $Z$ a uniform sign prior. Compare the resulting
masked-column laws $Q_h,Q_0$ with loadings $u_*\mathbf1_n-\epsilon\boldsymbol e_h$
and $u_*\mathbf1_n$, respectively, where $u_*:=3B/4$ and $0<\epsilon\le B/4$.
We show that
\begin{equation}
 \KL(Q_h\Vert Q_0)\le C(\epsilon/\sigma)^2p
                  \bigl(1\wedge pnB^2/\sigma^2\bigr).
 \label{eq:joint-minimax-column-kl}
\end{equation}
Condition on the mask. If row $h$ is unobserved, the two laws coincide.
Otherwise, let $W$ be the $N_{\mathrm{obs}}$ other observed signs $Y_i/\sigma$ and set
$b(W):=\E[Z\mid W]$ under their common law. Given $W$, the success probability under $Q_0$ is
$y:=(1+u_*b(W)/\sigma)/2$ and under $Q_h$ it is
$x:=y-\epsilon b(W)/(2\sigma)$.
Both lie in $[1/4,3/4]$, so the Bernoulli divergence is at most
$(x-y)^2/[y(1-y)]\le C(\epsilon/\sigma)^2b(W)^2$.

Write $d(t):=\tfrac12[(1+t)\log(1+t)+(1-t)\log(1-t)]$ and let $U_{N_{\mathrm{obs}}}$ be
the uniform law on $\{-1,1\}^{N_{\mathrm{obs}}}$. Conditional independence and the KL chain
rule give
\[
 \E d(b(W))=I(Z;W)\le I(Z;W)+\KL(P_W\Vert U_{N_{\mathrm{obs}}})
 =\E_Z\KL(P_{W\mid Z}\Vert U_{N_{\mathrm{obs}}})=N_{\mathrm{obs}}\,d(u_*/\sigma).
\]
From $d(0)=d'(0)=0$ and $d''(t)=(1-t^2)^{-1}$,
$d(t)\ge t^2/2$ throughout $[-1,1]$ and $d(t)\le t^2$ on $[-1/2,1/2]$.
Hence $\E b(W)^2\le1\wedge(2N_{\mathrm{obs}}B^2/\sigma^2)$. Averaging over
$N_{\mathrm{obs}}\sim\mathrm{Binomial}(n-1,p)$ using concavity of $1\wedge x$, multiplying
by the independent probability $p$ of observing row $h$, and applying the KL
chain rule proves \eqref{eq:joint-minimax-column-kl}.

\begin{proof}[Proof of \cref{thm:joint-minimax}]
Let $\mathfrak R$ denote the minimax risk in \eqref{eq:joint-minimax-lower}.
Denote the four terms in the lower and upper bounds by
\[
 t_G:=\sigma\sqrt{\frac{\log K}{pns}},\quad
 t_A:=\sigma\sqrt{\frac{\log n}{pm}},\quad
 t_I:=\sigma\sqrt{\frac{\log n}{ps}},\quad
 t_P:=\frac{\sigma^2}{B}\frac{\sqrt{\log n}}{p\sqrt{nm}}.
\]

\emph{Unknown cluster coefficients.}
Fix loadings $\boldsymbol u^\star$ attaining $B/2$ and $B$, set $v_j:=1$
outside $S$, and take $v_j:=\delta_0$ on $S$ under $P_0$.
Under $P_k$, change the sign only on $S_k$. Let
$\overline P:=K^{-1}\sum_{k\in[K]} P_k$. In a changed cell, the two success
probabilities differ by $u_i^\star\delta_0/\sigma$ when observed. The
chi-square divergence including its mask is at most $CpB^2\delta_0^2/\sigma^2$.
Tensorizing over $ns$ cells bounds $1+\chi^2(P_k\Vert P_0)$ by
$\exp(CpnsB^2\delta_0^2/\sigma^2)$. Under $P_0$ the cluster likelihood
ratios are independent with mean one, so
\[
 \chi^2(\overline P\Vert P_0)=K^{-2}\sum_{k\in[K]}\chi^2(P_k\Vert P_0)
 \le K^{-1}\{\exp(CpnsB^2\delta_0^2/\sigma^2)-1\}.
\]
With $\delta_0:=c\min\{1,t_G/B\}$, take $c$ so the exponent is at most
$(\log K)/16$. Concavity gives $(K^{1/16}-1)/K\le1/16$, hence
$\TV(P_0,\overline P)\le1/8$. The null and alternative regrets are
$\delta_0(B-(\boldsymbol u^\star)^\top\boldsymbol x)$ and
$\delta_0((\boldsymbol u^\star)^\top\boldsymbol x-B/2)$.
Their sum at any allocation is $B\delta_0/2$. Integrating over the
common part of $P_0$ and $\overline P$ yields
\begin{equation}
 \mathfrak R\ge(B\delta_0/4)\{1-\TV(P_0,\overline P)\}\ge c(B\wedge t_G).
 \label{eq:joint-minimax-group-lb}
\end{equation}

\emph{Unknown action loadings.}
For $h\in[n]$, let $\boldsymbol u^{(h)}:=u_*\mathbf1_n-\epsilon\boldsymbol e_h$,
set $v_j:=-1$ on $S_1$, and assign independent uniform signs to all
$m-s$ other columns, including the other target clusters. Every cluster
average is at least $-1$, and $S_1$ attains $-1$ for every sign vector. Thus
$V_{\mathbf M^{(h)}}(\boldsymbol x)=-(\boldsymbol u^{(h)})^\top\boldsymbol x$,
and the regret for this allocation is $\epsilon(1-x_h)$.
Let $Q_h$ be the full data law after mixing over these signs and $Q_0$
its counterpart with all loadings $u_*$. The columns remain independent.
For $j\in S_1$ only row $h$ changes, contributing at most
$Cp\epsilon^2/\sigma^2$ to the divergence. Using
\eqref{eq:joint-minimax-column-kl} for every other column gives
\begin{equation}
 \KL(Q_h\Vert Q_0)\le C(\epsilon/\sigma)^2 L,\qquad
 L:=ps+p(m-s)\bigl(1\wedge pnB^2/\sigma^2\bigr).
 \label{eq:joint-minimax-action-kl}
\end{equation}
We have $L\le pm$ and $L\le ps+p^2nmB^2/\sigma^2$. Hence
$Lt_A^2\le\sigma^2\log n$ and
$L(t_I\wedge t_P)^2\le2\sigma^2\log n$, the latter by
$(x+y)\min\{1/x,1/y\}\le2$. Take
$\epsilon:=c[B\wedge\{t_A+(t_I\wedge t_P)\}]$. With $c\le1/4$ sufficiently
small, $\epsilon\le B/4$ and \eqref{eq:joint-minimax-action-kl} is at most
$(\log n)/8$ by $(x+y)^2\le2(x^2+y^2)$.

Given a uniform index $H$ and data $\mathcal D\sim Q_H$, draw
$\widehat H$ from the allocation returned by any rule. Its expected regret
is exactly $\epsilon\Pp(\widehat H\ne H)$. For $\bar Q:=n^{-1}\sum_{h\in[n]} Q_h$,
the KL chain rule decomposes $n^{-1}\sum_{h\in[n]}\KL(Q_h\Vert Q_0)$ into
$I(H;\mathcal D)+\KL(\bar Q\Vert Q_0)$, so $I(H;\mathcal D)\le (\log n)/8$.
Appending the independent random seed leaves this information unchanged.
The entropy form of Fano's inequality
\citep[p.~428, proof of Lemma~3]{yu1997assouad} bounds the error probability
below by $1-[I(H;\mathcal D)+\log2]/\log n\ge3/8$ for $n\ge4$. Consequently
\begin{equation}
 \mathfrak R\ge c[B\wedge\{t_A+(t_I\wedge t_P)\}].
 \label{eq:joint-minimax-action-lb}
\end{equation}
Both priors are supported on \eqref{eq:joint-minimax-class}.
Combining \eqref{eq:joint-minimax-group-lb} and \eqref{eq:joint-minimax-action-lb}
using $\max\{B\wedge x,B\wedge y\}\ge[B\wedge(x+y)]/2$ proves the theorem.
\end{proof}

\begin{proof}[Proof of \cref{cor:joint-minimax-match}]
Write $\ell:=\log d$. Uniformly over $P\in\mathcal P_{\bar r}$, regret is at
most $2B$ since $\|\mathbf M\|_{\max}\le B$, $h=0$ and
$\mathcal X=\Delta_n$. We have $\Gamma\le3\sigma/2$,
$\Lambda+\log K\lesssim\ell$ and $\sqrt{\bar L}\lesssim\ell$ by the
choices of $\delta,R_{\max}$ and $K\le d$.

If $nmp<128\ell$, then $\ell^2t_A>\sigma\sqrt{n\log n}\,\ell^{3/2}/\sqrt{128}
\gtrsim B$, so $2B$ suffices. Otherwise $\zeta_p(12\ell)\le1/2$.
Applying \cref{thm:pathwise-oracle} at the always-retained identity gives
regret at most $C\sigma(\sqrt{\ell/(ps)}+\ell/(ps))$ except with
probability $d^{-3}+Cd^{-12}$. When $\sigma\sqrt{\ell/(ps)}<B$,
$\sqrt{\ell/(ps)}<B/\sigma\le1/2$ absorbs the linear term. Using the cap in the other case and on the failure event yields
$\sup_{P\in\mathcal P_{\bar r}}\E_P\Reg_{\mathbf M}(\widehat{\boldsymbol x})
\le C\min\{B,\sigma\sqrt{\ell/(ps)}\}+CBd^{-3}$.
All failure contributions $CBd^{-3}$ below are absorbed by
$t_A\ge2B\sqrt{\log(4)/d}$. For $p\le\sigma^2s/(B^2nm)$, we have
$t_I\le t_P$ and $\sigma\sqrt{\ell/(ps)}=\sqrt{\ell/\log n}\,t_I$,
which proves \eqref{eq:joint-minimax-match} in this case.

Now $p>\sigma^2s/(B^2nm)$ and $t_P<t_I$. By
\eqref{eq:joint-minimax-inherited-geometry},
$r+nm\sigma^2/\sigma_r^2\le\bar r(1+\sigma^2/(c_0B)^2)
\lesssim\bar r\sigma^2/B^2$. Thus the stated dimension assumptions give
\eqref{eq:true-rank-admission} and suffice for \cref{thm:adaptive-projected}
whenever
\begin{equation}
 p\ge C_*\bar r(\sigma/B)^2
 \max\{\ell^2/\sqrt{nm},\,\ell^3/m\}.
 \label{eq:joint-minimax-upper-conditions}
\end{equation}
If the first threshold fails, $\ell^2t_P>B\sqrt{\log n}/(C_*\bar r)$.
If the second fails, $\ell^2t_A>B\sqrt{\ell\log n/(C_*\bar r)}$.
In either case $2B$ suffices. If \eqref{eq:joint-minimax-upper-conditions}
holds, substitute $B_\Pi\le B$, the signal lower bound, and the cluster
complexities into the projected branch of \eqref{eq:main-adaptive-regret}.
Because $\sigma\ge2B$, the corresponding noise terms absorb the missingness
terms. Except with probability $d^{-3}+Cd^{-10}$,
\[
 \Reg_{\mathbf M}(\widehat{\boldsymbol x})\lesssim
 \sigma\left(\sqrt{\frac{\bar r\ell}{pns}}+\frac{\bar r\ell}{pns}\right)
 +\sqrt{\bar L}\left(\frac{\bar r\sigma^2\ell}{Bp\sqrt{nm}}
                  +\sigma\sqrt{\frac{\bar r\ell}{pm}}\right).
\]
If $t_G\ge B$, use the deterministic cap. Otherwise
$1/\sqrt{pns}< B/(\sigma\sqrt{\log K})\le1/(2\sqrt{\log2})$,
so the linear term is $O(\ell t_G)$. The square-root aggregation term
is $O(\sqrt\ell\,t_G)$, and the last two terms are $O(\ell^2t_P+
\ell^{3/2}t_A)$ since $\bar r$ is fixed. Integrating and taking the
minimum with $2B$ proves \eqref{eq:joint-minimax-match} for every $p$.
\end{proof}

\subsection{Decision consistency without matrix recovery}
\label{app:decision-separation-proof}

\begin{proof}[Proof of \cref{thm:decision-separation-main}]
\emph{(i) Uniform decision consistency.}
Here $B,\sigma,\bar r,c_0,C_0$ are fixed, and
\eqref{eq:joint-minimax-inherited-geometry} is independent of $\Pi$.
We have $\Lambda\asymp\ell:=\log d$, $\bar L\lesssim\ell^2$ and
\eqref{eq:true-rank-admission} eventually holds uniformly.
By \eqref{eq:decision-separation-window},
$pm/\ell^3=(p\sqrt{nm}/\ell^2)^2\ell/(pn)\to\infty$, so the signal
lower bound and dimension conditions give \eqref{eq:main-pca-sampling}.
As $B_\Pi\le B$, \cref{thm:adaptive-projected} gives, except with
probability $d^{-3}+Cd^{-10}$,
\[
 \Reg_{\mathbf M}(\widehat{\boldsymbol x})\lesssim
 \frac{K_{\Pi,2}(\Lambda)}{\sqrt{pn}}+
 \frac{K_{\Pi,\infty}(\Lambda)}{pn}+
 \frac{\ell^2}{p\sqrt{nm}}+\frac{\ell^{3/2}}{\sqrt{pm}} .
\]
The first three terms vanish by the window assumption and the last by
$pm/\ell^3\to\infty$. Regret is bounded by $2B$ on the failure event.

\emph{(ii) Matrix and submatrix recovery at any exact rank.}
Fix $1\le r\le\bar r$. Use the orthonormal cosine frame $\mathbf U$ with
$U_{i1}:=n^{-1/2}$ and $U_{ia}:=\sqrt{2/n}\cos(\pi(a-1)(i-1/2)/n)$ for
$2\le a\le r$ (orthogonality follows by summing the finite cosine series).
Partition $[m]$ into $r$ sets $J_a$ whose sizes differ by at most one. For
$j\in J_a$, let $\mathbf M_{\cdot,j}:=B\sqrt{n/2}\,z_j\mathbf U\boldsymbol e_a$
with independent uniform sign priors. For every sign vector, the resulting matrix has
$\|\mathbf M\|_{\max}\le B$, exact rank $r$ and squared nonzero singular
values $B^2 n|J_a|/2$. Since $\lfloor m/r\rfloor\ge m/(2r)$,
$\sigma_r^2\ge B^2nm/(4r)\ge c_0^2B^2nm/\bar r$ for $c_0\le1/2$.
With \eqref{eq:joint-minimax-outcomes} the prior is supported on the model.
If column $j$ is unobserved, its posterior sign is still uniform even given
the full data, frame and partition. Its conditional Bayes squared error is
$B^2n/2$. For either $T=[m]$ or $T=S$, summing these contributions and
dividing by $n|T|$ bounds normalized minimax risk below by
$(B^2/2)(1-p)^n$. Under $p\lesssim1/n$ this has positive limit inferior,
since $(1-p)^n\ge e^{-2pn}$ eventually.

\emph{(iii) Decisions based on only one set of columns.}
First take $\mathbf M^{(a)}:=\boldsymbol u^{(a)}\mathbf1_m^\top$, with
$\boldsymbol u^{(a)}:=\tfrac B2(\mathbf1_n+\boldsymbol e_a)$, $a=1,2$.
These matrices satisfy the signal bound since $\sigma_1\ge B\sqrt{nm}/2$.
With \eqref{eq:joint-minimax-outcomes}, the two regrets are $B(1-x_a)/2$,
whose sum is at least $B/2$. With probability $(1-p)^{2|S|}$ neither of
the first two rows is observed in $S$. On this mask event the data available
to $\mathcal D_S$ have the same law in both experiments, including the
whole mask, since all other rows coincide. Equal prior weights yield Bayes
risk at least $(B/4)(1-p)^{2|S|}$.

For $\mathcal D_{S^c}$, fix $\boldsymbol u\in[B/2,B]^n$ attaining both
endpoints and take $\mathbf M:=\boldsymbol u\boldsymbol v^\top$, with
$v_j:=1$ on $S^c$ and common sign $+1$ or $-1$ on $S$. Both models satisfy
the same bounds. The whole mask and all evaluations in $S^c$ have identical
laws, while the payoff maps on $\Pi$ are $\pm\boldsymbol u$. Their regrets
sum to $B/2$ for each allocation, yielding Bayes risk at least $B/4$.
Each equal-prior Bayes risk lower-bounds the corresponding worst-case risk.
Both arguments allow independent randomization and hold for every $p\in(0,1]$.
If $|S|\le C_1n$ and $p\le C_2/n$, then eventually
$(1-p)^{2|S|}\ge e^{-4p|S|}\ge e^{-4C_1C_2}$.
\end{proof}

%%% BEGIN synthetic study, appendix

\section{Experimental details and additional results}
\label{app:synthetic}

\begin{figure}[htbp]
\centering
\includegraphics[width=0.62\linewidth]{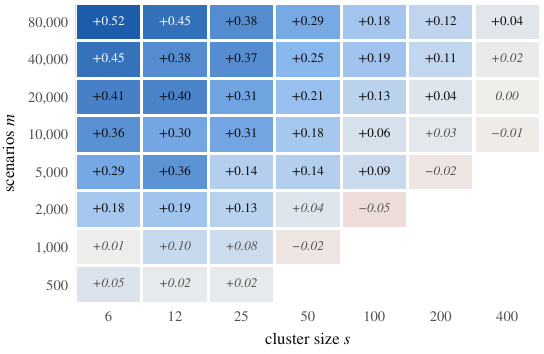}
\caption{Regret of the unprojected estimate minus that of the proposed method across scenario counts and cluster sizes, as a share of $V^\star$. Gray italics: within Monte Carlo error.}
\label{fig:synthetic-map}
\end{figure}

\paragraph{The settings.}
\Cref{tab:synthetic-design} lists the 94 settings. Group C contains the six parameter sweeps of \cref{fig:synthetic-curves} and two further sweeps over the number of actions. Group P is the grid of \cref{fig:synthetic-map}, in which the clusters cover at most a fifth of all scenarios. Group A contains the ablation settings, group S the sparse designs, and group R the robustness settings. The settings in group A have 200 data sets each, and all others have 100. This gives 10,200 data sets. All settings use $\alpha=0.5$, $\beta=1$, and the factor 0.3 for the spread within a cluster.

\begin{table}[htbp]
\centering
\caption{The settings of the study. A feature that a row does not mention keeps its value in the base setting: $n=50$, $m=20{,}000$, $pn=8$, $s=25$, $\mathrm{SNR}=1$, $\kappa=3$, $r_\star=3$, $K=4$, and normal noise with equal variances. The groups overlap; together they contain 94 settings.}
\label{tab:synthetic-design}
\begingroup\footnotesize
\setlength{\tabcolsep}{4pt}
\begin{tabularx}{\linewidth}{@{}l>{\raggedright\arraybackslash}Xr@{}}
\toprule
Feature & Values & Settings \\
\midrule
\multicolumn{3}{@{}l}{\emph{C. Parameter sweeps}: 40 settings, each sweep including the base setting} \\
Scenarios & $m\in\{500,\ 1{,}000,\ 2{,}000,\ 5{,}000,\ 10{,}000,\ 20{,}000,\ 40{,}000,\ 80{,}000,\ 160{,}000\}$ & 9 \\
Actions, $pn=8$ & $n\in\{25,\ 50,\ 100,\ 200,\ 400\}$ & 5 \\
Evaluations per scenario & $pn\in\{1,\ 2,\ 4,\ 8,\ 16,\ 32\}$ & 6 \\
Cluster size & $s\in\{6,\ 12,\ 25,\ 50,\ 100,\ 200,\ 400\}$ & 7 \\
Signal-to-noise ratio & $\mathrm{SNR}\in\{1/16,\ 1/4,\ 1,\ 4,\ 16,\ 64\}$ & 6 \\
Spectrum & $\kappa\in\{1,\ 2,\ 3,\ 5,\ 10\}$ & 5 \\
Actions, $p=0.16$ & $n\in\{25,\ 50,\ 100,\ 200,\ 400\}$, so that $pn\in\{4,\ 8,\ 16,\ 32,\ 64\}$ & 5 \\
Actions, $pn=8$ & $n\in\{50,\ 100,\ 200,\ 400\}$, with $m=400n$ and $s=n/2$ & 4 \\
\addlinespace
\multicolumn{3}{@{}l}{\emph{P. Grid of scenario counts and cluster sizes}: 46 settings, 14 of them in group C} \\
Scenarios & $m\in\{500,\ 1{,}000,\ 2{,}000,\ 5{,}000,\ 10{,}000,\ 20{,}000,\ 40{,}000,\ 80{,}000\}$ &  \\
Cluster size & $s\in\{6,\ 12,\ 25,\ 50,\ 100,\ 200,\ 400\}$, subject to $4s\le m/5$ & 46 \\
\addlinespace
\multicolumn{3}{@{}l}{\emph{A. Ablation settings}: 8 settings, 6 of them in group C} \\
From group C & Base setting; $n=25$; $n=400$; $pn=2$; $s=200$; $\kappa=10$ & 6 \\
Dense design & $m=2{,}500$, $pn=25$, $\mathrm{SNR}=16$ & 1 \\
Unequal noise variances & Noise standard deviations proportional to $e^{z_i}$ & 1 \\
\addlinespace
\multicolumn{3}{@{}l}{\emph{S. Sparse designs}: 8 settings} \\
Scenarios, evaluations & $m\in\{5{,}000,\ 20{,}000,\ 80{,}000,\ 320{,}000\}$, $pn\in\{1,\ 2\}$, with $n=100$, $\kappa=1$, $s=m/100$ & 8 \\
\addlinespace
\multicolumn{3}{@{}l}{\emph{R. Robustness settings}: 12 settings} \\
Number of clusters & $K\in\{2,\ 8,\ 16\}$ & 3 \\
Rank, spectrum & $(r_\star,\kappa)\in\{(5,3),\ (5,9),\ (8,3)\}$ & 3 \\
Student-$t$ noise & Three degrees of freedom & 1 \\
Unequal noise variances & Noise standard deviations proportional to $e^{z_i/2}$ & 1 \\
Concentrated direction & Weakest direction carried by four or two actions & 2 \\
Perturbation & Rank 30, with about 10\% or 30\% of the squared Frobenius norm & 2 \\
\bottomrule
\end{tabularx}
\endgroup
\end{table}

Two settings have unequal noise variances across actions: \texttt{het1} in group A and \texttt{het0p5} in group R. In the two unequal-noise settings, we draw independent standard normal variables $z_i$, one per action, for each data set. The noise standard deviations are proportional to $e^{z_i}$ in the ablation setting and $e^{z_i/2}$ in the robustness setting; we rescale them so that the action variances average one. Conditional on these variances, the observation noises are independent centered Gaussians. Both settings use $\sigma=1$ in $\Gamma=B+\sigma$. Student-$t$ noise (\texttt{noiset3}) is also scaled to variance one.

Four robustness settings change the structure of $\mathbf M$. Two of them concentrate the weakest direction on four (\texttt{leveragespecialist}) or two (\texttt{leveragespecialist\_n\_specialists2}) actions. We multiply the last column of $\mathbf L$ by 0.05 and then replace its entries for these randomly chosen actions by $\pm\sqrt{n/4}$ or $\pm\sqrt{n/2}$, with random signs. The other two add a perturbation to $\mathbf M$, the product of an $n\times30$ and a $30\times m$ matrix with independent standard normal entries, scaled to hold about 10\% or 30\% of the squared Frobenius norm of $\mathbf M$ (\texttt{tail\_energy0p1}, \texttt{tail\_energy0p3}), which then has rank 33. The listed $r_\star$, $\kappa$, and SNR are those of $\mathbf L\mathbf C$, which keeps mean square one; the known-subspace estimator uses the column space of $\mathbf L\mathbf C$.

\paragraph{Variants of the method.}
All 94 settings include $T\in\{0,1\}$, the three noise radii of \cref{subsec:synthetic-components}, and the following changes to one constant at a time: $\Gamma/(B+\sigma)\in\{1/4,1/2,2,4\}$; $\Gamma\in\{Y_{\max},2Y_{\max}\}$; the 90th or 99th percentile; 50 sign draws; $\delta\in\{0.01,0.2\}$; $R_{\max}=6$; and no leverage screen. Ten settings also include $T\in\{2,5,10,20\}$, the variant that keeps the observed Gram diagonal, and the variant without cross-fitting. They are the eight ablation settings and the settings with 100 and 200 actions in the sweep over $n$ at $pn=8$.

\paragraph{Benchmark implementation.}
Soft-impute fits a decreasing path of at most 20 penalties, with rank at most 60, after holding out each observed entry with probability 0.2. Entry tuning chooses the penalty with the smallest squared error on the held-out entries. Payoff-map tuning chooses the penalty with the smallest squared distance between the cluster means of the fit and the unprojected estimate computed from the held-out entries. Under either tuning, we refit on all observed entries at $1/0.8$ times the chosen penalty to account for the larger sample, and the allocation uses the cluster means of the completed matrix. A fit that is identically zero receives the uniform allocation. The two tunings choose the same penalty in 24\% of the fits. Soft-impute uses the first data sets of a setting: 50 in group C (20 with 400 actions or 160{,}000 scenarios), 30 in group R, in the dense design, and in \texttt{het1}, and 20 in group S. We do not fit it in the 32 settings that belong only to the grid, which compares the proposed method with the unprojected estimate. For an action with no evaluation in a cluster, the sample mean uses the mean of all the action's observed evaluations.

\paragraph{Averages over settings.}
For a group of $G$ settings, let $\bar\Delta_g$ denote the mean paired difference in normalized regret in setting $g$, and let $\mathrm{se}_g$ denote its standard error. We report $G^{-1}\sum_{g}\bar\Delta_g$ with the half-width $1.96\,G^{-1}(\sum_{g}\mathrm{se}_g^2)^{1/2}$.

\begin{figure}[htbp]
\centering
\includegraphics[width=\linewidth]{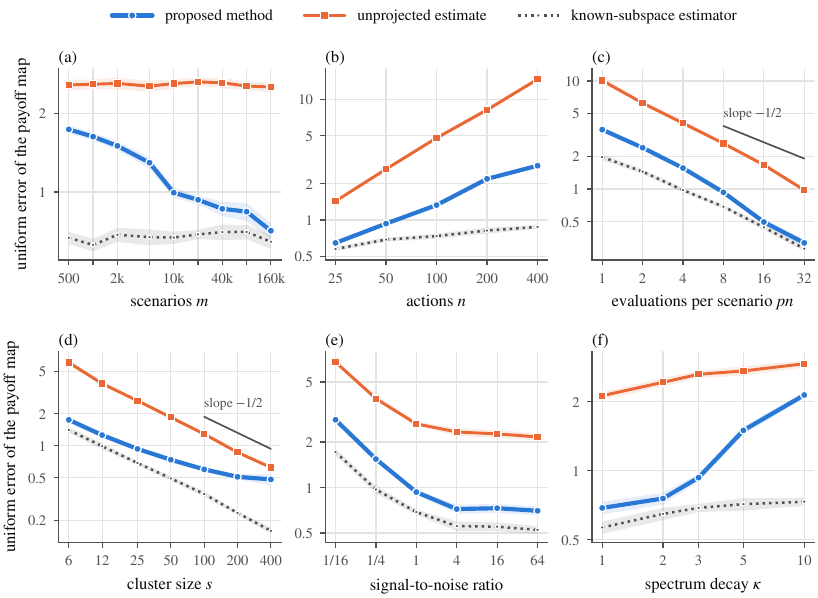}
\caption{The uniform error of the payoff map along the six parameter sweeps of \cref{fig:synthetic-curves}, on logarithmic scales.}
\label{fig:synthetic-errors}
\end{figure}

\paragraph{Scenario counts and cluster sizes.}
\Cref{fig:synthetic-map} shows the gain of the proposed method over the unprojected estimate when scenario counts and cluster sizes change together. Averaged over the 46 settings of the grid, the proposed method lowers regret by $0.179\pm0.011$ relative to the unprojected estimate and by $0.142\pm0.011$ relative to the sample mean. The unprojected estimate has lower regret beyond Monte Carlo error in none of these settings. The sample mean does in four, all with at most 10{,}000 scenarios and clusters of 100 or more.

\paragraph{The payoff map and the bound.}
\Cref{fig:synthetic-errors} shows the uniform error of the payoff map, the quantity controlled in the proof of \cref{thm:pathwise-oracle}. As cluster size increases, the errors of the unprojected estimate and the known-subspace estimator fall with log--log slopes $-0.53$ and $-0.51$, close to the $-1/2$ in the $K_{\Pi,2}$ terms of the bound. At the base setting their ratio is 3.8, close to $\sqrt{n/r_\star}=4.1$. The error of the proposed method falls more slowly (slope $-0.31$), consistent with an additional cost of estimating the subspace.

\paragraph{The reconstruction rank.}
The rule \eqref{eq:reconstruction-rank} returns the rank of $\mathbf M$ in 43\% of all folds. The share is 54\% at the base setting and at least 92\% when its number of scenarios rises to 40{,}000 or more. The sizes studied do not satisfy the conditions under which \cref{lem:leading-prefix-pca} guarantees this rank.

\paragraph{Robustness and sparse evaluations.}
The proposed method has lower regret than the unprojected estimate, the sample mean, and the uniform allocation in all twelve robustness settings. Averaged over these settings, its regret is $0.348\pm0.020$ lower than that of the unprojected estimate and $0.323\pm0.022$ lower than that of the sample mean. Against soft-impute, the average reduction is $0.180\pm0.039$ under entry tuning and $0.111\pm0.034$ under payoff-map tuning. Soft-impute has lower regret beyond Monte Carlo error in only one of these settings, in which two actions carry the weakest direction, and only under payoff-map tuning.

With unequal noise variances, the comparison with soft-impute depends on their spread. In \texttt{het0p5}, the regret of the proposed method is $0.089\pm0.070$ lower than that of soft-impute under entry tuning and $0.083\pm0.071$ lower under payoff-map tuning. In \texttt{het1}, which has the larger spread, the reconstruction rank exceeds the rank of $\mathbf M$ in 34\% of the folds. Under either tuning, the regret of soft-impute there is $0.225\pm0.170$ lower than that of the proposed method. Soft-impute also has lower regret under both tunings in the dense design.

Averaged over the eight sparse designs, the regret of the proposed method is $0.099\pm0.028$ lower than that of the unprojected estimate and $0.113\pm0.029$ lower than that of the sample mean. Soft-impute has lower average regret than the proposed method, by $0.070\pm0.056$ under entry tuning and $0.097\pm0.057$ under payoff-map tuning. With one expected evaluation per scenario and 5{,}000 scenarios, the proposed method has higher regret than the unprojected estimate (\cref{subsec:synthetic-components}).

\FloatBarrier
\paragraph{A spectral diagnostic.}
We use sign randomization to assess the observed spectral signal. For each of 100 draws, we multiply every observed evaluation by an independent random sign. We compare the largest eigenvalue of the original off-diagonal Gram matrix with the 95th percentile of its randomized values. In the setting with one expected evaluation per scenario and 5{,}000 scenarios, the eigenvalue does not exceed this threshold in 58\% of data sets. It exceeds the threshold in every data set of the other 93 settings. Returning the unprojected estimate at or below the threshold lowers regret from 1.43 to 1.26 in the first setting. No other setting changes. We report this diagnostic separately from the proposed method.

\paragraph{Computing time.}
The runs took 36 hours of computation in total, including 33 hours for soft-impute. On one processor core, with eight expected evaluations per scenario, the proposed method alone took a median of 0.03 seconds per data set with 25 actions and 3.9 seconds with 400. Soft-impute under entry tuning took 3.8 and 35 seconds.

\paragraph{Every setting.}
\Cref{tab:synthetic-settings-1,tab:synthetic-settings-2} report all 94 settings, their parameters, mean regrets, and the most frequently selected projection rank. The group letters are those of \cref{tab:synthetic-design}. A label lists the features that differ from the base setting, with the letter p in place of a decimal point. Soft-impute is reported under entry tuning and payoff-map tuning; a blank entry means that it was not fitted in that setting.

% Keep the page number upright on landscape pages.
\begin{landscape}
\pagestyle{empty}
\AddToHook{shipout/foreground}[tablepages]{%
  \put(\dimexpr\paperwidth-42pt\relax,-0.5\paperheight){%
    \rotatebox[origin=c]{90}{\makebox[0pt]{\normalfont\normalsize\thepage}}}}

\begin{table}[p]
\centering
\caption{Every setting (1 of 2): normalized regret.}\label{tab:synthetic-settings-1}
\begingroup\scriptsize\linespread{1}\selectfont\setlength{\tabcolsep}{2pt}
\renewcommand{\arraystretch}{0.92}
\begin{tabular*}{\linewidth}{@{\extracolsep{\fill}}w{l}{144pt}l*{14}{r}@{}}
\toprule
 & & & & & & & & & & Sample & \multicolumn{2}{c}{Soft-impute} & & & \\
\cmidrule(lr){12-13}
Setting & Group & $n$ & $m$ & $pn$ & $s$ & $\kappa$ & SNR & Uniform & Unproj. & mean & entry & map & Proposed & Known & Rank \\
\midrule
\texttt{base} & A,C,P & 50 & 20,000 & 8 & 25 & 3 & 1 & 1.20 & 0.64 & 0.60 & 0.57 & 0.47 & 0.33 & 0.24 & 3 \\
\texttt{het1} & A & 50 & 20,000 & 8 & 25 & 3 & 1 & 1.17 & 0.71 & 0.59 & 0.31 & 0.31 & 0.44 & 0.23 & 3 \\
\texttt{kappa10} & A,C & 50 & 20,000 & 8 & 25 & 10 & 1 & 1.16 & 0.60 & 0.52 & 0.94 & 0.68 & 0.56 & 0.21 & 12 \\
\texttt{m2500\_pn25\_snr16} & A & 50 & 2,500 & 25 & 25 & 3 & 16 & 1.19 & 0.20 & 0.11 & 0.05 & 0.04 & 0.11 & 0.07 & 3 \\
\texttt{n25} & A,C & 25 & 20,000 & 8 & 25 & 3 & 1 & 1.30 & 0.51 & 0.41 & 0.51 & 0.49 & 0.26 & 0.22 & 3 \\
\texttt{n400} & A,C & 400 & 20,000 & 8 & 25 & 3 & 1 & 1.04 & 0.99 & 0.97 & 0.54 & 0.60 & 0.57 & 0.24 & 2 \\
\texttt{pn2} & A,C & 50 & 20,000 & 2 & 25 & 3 & 1 & 1.17 & 1.09 & 1.06 & 0.79 & 0.81 & 0.79 & 0.47 & 2 \\
\texttt{s200} & A,C,P & 50 & 20,000 & 8 & 200 & 3 & 1 & 1.18 & 0.23 & 0.18 & 0.48 & 0.36 & 0.18 & 0.09 & 3 \\
\texttt{kappa1} & C & 50 & 20,000 & 8 & 25 & 1 & 1 & 1.17 & 0.78 & 0.82 & 0.25 & 0.32 & 0.33 & 0.27 & 3 \\
\texttt{kappa2} & C & 50 & 20,000 & 8 & 25 & 2 & 1 & 1.17 & 0.66 & 0.59 & 0.38 & 0.39 & 0.29 & 0.24 & 3 \\
\texttt{kappa5} & C & 50 & 20,000 & 8 & 25 & 5 & 1 & 1.17 & 0.60 & 0.53 & 0.79 & 0.64 & 0.49 & 0.22 & 3 \\
\texttt{m1000} & C,P & 50 & 1,000 & 8 & 25 & 3 & 1 & 1.17 & 0.68 & 0.62 & 0.56 & 0.52 & 0.60 & 0.22 & 4 \\
\texttt{m10000} & C,P & 50 & 10,000 & 8 & 25 & 3 & 1 & 1.16 & 0.62 & 0.58 & 0.49 & 0.41 & 0.32 & 0.20 & 3 \\
\texttt{m160000} & C & 50 & 160,000 & 8 & 25 & 3 & 1 & 1.20 & 0.60 & 0.63 & 0.41 & 0.41 & 0.24 & 0.21 & 3 \\
\texttt{m160000\_n400\_s200} & C & 400 & 160,000 & 8 & 200 & 3 & 1 & 1.04 & 0.53 & 0.51 & 0.23 & 0.23 & 0.18 & 0.09 & 3 \\
\texttt{m2000} & C,P & 50 & 2,000 & 8 & 25 & 3 & 1 & 1.16 & 0.65 & 0.64 & 0.47 & 0.43 & 0.51 & 0.20 & 4 \\
\texttt{m40000} & C,P & 50 & 40,000 & 8 & 25 & 3 & 1 & 1.16 & 0.63 & 0.60 & 0.47 & 0.44 & 0.25 & 0.20 & 3 \\
\texttt{m40000\_n100\_s50} & C & 100 & 40,000 & 8 & 50 & 3 & 1 & 1.10 & 0.62 & 0.59 & 0.42 & 0.41 & 0.29 & 0.17 & 3 \\
\texttt{m500} & C,P & 50 & 500 & 8 & 25 & 3 & 1 & 1.16 & 0.63 & 0.62 & 0.63 & 0.53 & 0.61 & 0.24 & 4 \\
\texttt{m5000} & C,P & 50 & 5,000 & 8 & 25 & 3 & 1 & 1.19 & 0.58 & 0.62 & 0.61 & 0.49 & 0.44 & 0.23 & 3 \\
\texttt{m80000} & C,P & 50 & 80,000 & 8 & 25 & 3 & 1 & 1.19 & 0.65 & 0.64 & 0.45 & 0.45 & 0.27 & 0.22 & 3 \\
\texttt{m80000\_n200\_s100} & C & 200 & 80,000 & 8 & 100 & 3 & 1 & 1.07 & 0.56 & 0.61 & 0.38 & 0.38 & 0.21 & 0.12 & 3 \\
\texttt{n100} & C & 100 & 20,000 & 8 & 25 & 3 & 1 & 1.11 & 0.77 & 0.72 & 0.50 & 0.49 & 0.36 & 0.25 & 3 \\
\texttt{n100\_pn16} & C & 100 & 20,000 & 16 & 25 & 3 & 1 & 1.11 & 0.60 & 0.56 & 0.35 & 0.33 & 0.23 & 0.16 & 3 \\
\texttt{n200} & C & 200 & 20,000 & 8 & 25 & 3 & 1 & 1.07 & 0.92 & 0.92 & 0.57 & 0.56 & 0.57 & 0.24 & 3 \\
\texttt{n200\_pn32} & C & 200 & 20,000 & 32 & 25 & 3 & 1 & 1.07 & 0.53 & 0.53 & 0.19 & 0.19 & 0.15 & 0.12 & 3 \\
\texttt{n25\_pn4} & C & 25 & 20,000 & 4 & 25 & 3 & 1 & 1.27 & 0.70 & 0.69 & 0.82 & 0.67 & 0.47 & 0.38 & 3 \\
\texttt{n400\_pn64} & C & 400 & 20,000 & 64 & 25 & 3 & 1 & 1.04 & 0.53 & 0.51 & 0.11 & 0.11 & 0.12 & 0.08 & 3 \\
\texttt{pn1} & C & 50 & 20,000 & 1 & 25 & 3 & 1 & 1.18 & 1.23 & 1.19 & 1.28 & 1.24 & 1.22 & 0.65 & 12 \\
\texttt{pn16} & C & 50 & 20,000 & 16 & 25 & 3 & 1 & 1.19 & 0.47 & 0.40 & 0.29 & 0.28 & 0.18 & 0.16 & 3 \\
\texttt{pn32} & C & 50 & 20,000 & 32 & 25 & 3 & 1 & 1.18 & 0.27 & 0.25 & 0.20 & 0.20 & 0.11 & 0.10 & 3 \\
\texttt{pn4} & C & 50 & 20,000 & 4 & 25 & 3 & 1 & 1.19 & 0.92 & 0.85 & 0.75 & 0.61 & 0.48 & 0.32 & 3 \\
\texttt{s100} & C,P & 50 & 20,000 & 8 & 100 & 3 & 1 & 1.18 & 0.34 & 0.27 & 0.46 & 0.33 & 0.21 & 0.13 & 3 \\
\texttt{s12} & C,P & 50 & 20,000 & 8 & 12 & 3 & 1 & 1.18 & 0.84 & 0.84 & 0.70 & 0.55 & 0.44 & 0.32 & 3 \\
\texttt{s400} & C,P & 50 & 20,000 & 8 & 400 & 3 & 1 & 1.18 & 0.15 & 0.13 & 0.43 & 0.30 & 0.15 & 0.06 & 3 \\
\texttt{s50} & C,P & 50 & 20,000 & 8 & 50 & 3 & 1 & 1.18 & 0.46 & 0.40 & 0.59 & 0.47 & 0.25 & 0.16 & 3 \\
\texttt{s6} & C,P & 50 & 20,000 & 8 & 6 & 3 & 1 & 1.18 & 1.00 & 0.97 & 0.84 & 0.73 & 0.59 & 0.48 & 3 \\
\texttt{snr0p0625} & C & 50 & 20,000 & 8 & 25 & 3 & 0.0625 & 1.19 & 1.25 & 1.33 & 1.69 & 1.28 & 1.13 & 0.65 & 4 \\
\texttt{snr0p25} & C & 50 & 20,000 & 8 & 25 & 3 & 0.25 & 1.17 & 0.95 & 1.00 & 0.95 & 0.65 & 0.62 & 0.36 & 3 \\
\texttt{snr16} & C & 50 & 20,000 & 8 & 25 & 3 & 16 & 1.20 & 0.49 & 0.31 & 0.23 & 0.23 & 0.22 & 0.17 & 3 \\
\texttt{snr4} & C & 50 & 20,000 & 8 & 25 & 3 & 4 & 1.19 & 0.49 & 0.40 & 0.27 & 0.28 & 0.24 & 0.17 & 3 \\
\texttt{snr64} & C & 50 & 20,000 & 8 & 25 & 3 & 64 & 1.17 & 0.47 & 0.30 & 0.15 & 0.15 & 0.24 & 0.17 & 3 \\
\texttt{m10000\_s100} & P & 50 & 10,000 & 8 & 100 & 3 & 1 & 1.17 & 0.32 & 0.26 &  &  & 0.26 & 0.13 & 3 \\
\texttt{m10000\_s12} & P & 50 & 10,000 & 8 & 12 & 3 & 1 & 1.18 & 0.84 & 0.83 &  &  & 0.54 & 0.35 & 3 \\
\texttt{m10000\_s200} & P & 50 & 10,000 & 8 & 200 & 3 & 1 & 1.18 & 0.25 & 0.18 &  &  & 0.22 & 0.09 & 3 \\
\texttt{m10000\_s400} & P & 50 & 10,000 & 8 & 400 & 3 & 1 & 1.18 & 0.15 & 0.13 &  &  & 0.16 & 0.05 & 3 \\
\texttt{m10000\_s50} & P & 50 & 10,000 & 8 & 50 & 3 & 1 & 1.18 & 0.45 & 0.40 &  &  & 0.28 & 0.16 & 3 \\
\bottomrule
\end{tabular*}
\endgroup
\end{table}

\begin{table}[p]
\centering
\caption{Every setting (2 of 2): normalized regret.}\label{tab:synthetic-settings-2}
\begingroup\scriptsize\linespread{1}\selectfont\setlength{\tabcolsep}{2pt}
\renewcommand{\arraystretch}{0.92}
\begin{tabular*}{\linewidth}{@{\extracolsep{\fill}}w{l}{144pt}l*{14}{r}@{}}
\toprule
 & & & & & & & & & & Sample & \multicolumn{2}{c}{Soft-impute} & & & \\
\cmidrule(lr){12-13}
Setting & Group & $n$ & $m$ & $pn$ & $s$ & $\kappa$ & SNR & Uniform & Unproj. & mean & entry & map & Proposed & Known & Rank \\
\midrule
\texttt{m10000\_s6} & P & 50 & 10,000 & 8 & 6 & 3 & 1 & 1.19 & 0.97 & 0.98 &  &  & 0.61 & 0.49 & 3 \\
\texttt{m1000\_s12} & P & 50 & 1,000 & 8 & 12 & 3 & 1 & 1.20 & 0.85 & 0.85 &  &  & 0.75 & 0.34 & 4 \\
\texttt{m1000\_s50} & P & 50 & 1,000 & 8 & 50 & 3 & 1 & 1.18 & 0.44 & 0.41 &  &  & 0.46 & 0.16 & 4 \\
\texttt{m1000\_s6} & P & 50 & 1,000 & 8 & 6 & 3 & 1 & 1.20 & 1.02 & 1.04 &  &  & 1.02 & 0.44 & 2 \\
\texttt{m2000\_s100} & P & 50 & 2,000 & 8 & 100 & 3 & 1 & 1.17 & 0.31 & 0.24 &  &  & 0.36 & 0.12 & 3 \\
\texttt{m2000\_s12} & P & 50 & 2,000 & 8 & 12 & 3 & 1 & 1.18 & 0.85 & 0.82 &  &  & 0.66 & 0.31 & 3 \\
\texttt{m2000\_s50} & P & 50 & 2,000 & 8 & 50 & 3 & 1 & 1.17 & 0.46 & 0.39 &  &  & 0.42 & 0.16 & 4 \\
\texttt{m2000\_s6} & P & 50 & 2,000 & 8 & 6 & 3 & 1 & 1.20 & 1.10 & 1.07 &  &  & 0.93 & 0.55 & 2 \\
\texttt{m40000\_s100} & P & 50 & 40,000 & 8 & 100 & 3 & 1 & 1.20 & 0.35 & 0.29 &  &  & 0.16 & 0.13 & 3 \\
\texttt{m40000\_s12} & P & 50 & 40,000 & 8 & 12 & 3 & 1 & 1.15 & 0.79 & 0.81 &  &  & 0.41 & 0.33 & 3 \\
\texttt{m40000\_s200} & P & 50 & 40,000 & 8 & 200 & 3 & 1 & 1.17 & 0.24 & 0.19 &  &  & 0.13 & 0.08 & 3 \\
\texttt{m40000\_s400} & P & 50 & 40,000 & 8 & 400 & 3 & 1 & 1.18 & 0.15 & 0.12 &  &  & 0.13 & 0.05 & 3 \\
\texttt{m40000\_s50} & P & 50 & 40,000 & 8 & 50 & 3 & 1 & 1.16 & 0.46 & 0.39 &  &  & 0.21 & 0.17 & 3 \\
\texttt{m40000\_s6} & P & 50 & 40,000 & 8 & 6 & 3 & 1 & 1.21 & 1.06 & 1.03 &  &  & 0.60 & 0.48 & 3 \\
\texttt{m5000\_s100} & P & 50 & 5,000 & 8 & 100 & 3 & 1 & 1.18 & 0.35 & 0.29 &  &  & 0.26 & 0.12 & 3 \\
\texttt{m5000\_s12} & P & 50 & 5,000 & 8 & 12 & 3 & 1 & 1.19 & 0.84 & 0.80 &  &  & 0.48 & 0.30 & 3 \\
\texttt{m5000\_s200} & P & 50 & 5,000 & 8 & 200 & 3 & 1 & 1.15 & 0.24 & 0.19 &  &  & 0.26 & 0.08 & 3 \\
\texttt{m5000\_s50} & P & 50 & 5,000 & 8 & 50 & 3 & 1 & 1.20 & 0.47 & 0.39 &  &  & 0.33 & 0.17 & 3 \\
\texttt{m5000\_s6} & P & 50 & 5,000 & 8 & 6 & 3 & 1 & 1.19 & 1.04 & 1.02 &  &  & 0.74 & 0.47 & 3 \\
\texttt{m500\_s12} & P & 50 & 500 & 8 & 12 & 3 & 1 & 1.17 & 0.87 & 0.82 &  &  & 0.85 & 0.34 & 6 \\
\texttt{m500\_s6} & P & 50 & 500 & 8 & 6 & 3 & 1 & 1.18 & 1.13 & 1.11 &  &  & 1.07 & 0.47 & 12 \\
\texttt{m80000\_s100} & P & 50 & 80,000 & 8 & 100 & 3 & 1 & 1.16 & 0.32 & 0.24 &  &  & 0.13 & 0.12 & 3 \\
\texttt{m80000\_s12} & P & 50 & 80,000 & 8 & 12 & 3 & 1 & 1.17 & 0.85 & 0.78 &  &  & 0.40 & 0.32 & 3 \\
\texttt{m80000\_s200} & P & 50 & 80,000 & 8 & 200 & 3 & 1 & 1.14 & 0.23 & 0.19 &  &  & 0.11 & 0.08 & 3 \\
\texttt{m80000\_s400} & P & 50 & 80,000 & 8 & 400 & 3 & 1 & 1.16 & 0.15 & 0.12 &  &  & 0.12 & 0.06 & 3 \\
\texttt{m80000\_s50} & P & 50 & 80,000 & 8 & 50 & 3 & 1 & 1.19 & 0.47 & 0.40 &  &  & 0.18 & 0.15 & 3 \\
\texttt{m80000\_s6} & P & 50 & 80,000 & 8 & 6 & 3 & 1 & 1.16 & 1.10 & 1.04 &  &  & 0.58 & 0.47 & 3 \\
\texttt{K16} & R & 50 & 20,000 & 8 & 25 & 3 & 1 & 1.20 & 0.47 & 0.43 & 0.65 & 0.50 & 0.26 & 0.19 & 3 \\
\texttt{K2} & R & 50 & 20,000 & 8 & 25 & 3 & 1 & 1.12 & 0.62 & 0.72 & 0.29 & 0.32 & 0.20 & 0.16 & 2 \\
\texttt{K8} & R & 50 & 20,000 & 8 & 25 & 3 & 1 & 1.20 & 0.57 & 0.54 & 0.56 & 0.47 & 0.27 & 0.19 & 3 \\
\texttt{het0p5} & R & 50 & 20,000 & 8 & 25 & 3 & 1 & 1.15 & 0.65 & 0.59 & 0.40 & 0.39 & 0.29 & 0.24 & 3 \\
\texttt{kappa9\_r5} & R & 50 & 20,000 & 8 & 25 & 9 & 1 & 1.20 & 0.63 & 0.65 & 0.55 & 0.46 & 0.35 & 0.30 & 3 \\
\texttt{leveragespecialist} & R & 50 & 20,000 & 8 & 25 & 3 & 1 & 1.17 & 0.70 & 0.60 & 0.53 & 0.38 & 0.29 & 0.19 & 3 \\
\texttt{leveragespecialist\_n\_specialists2} & R & 50 & 20,000 & 8 & 25 & 3 & 1 & 1.18 & 0.66 & 0.52 & 0.30 & 0.25 & 0.36 & 0.19 & 3 \\
\texttt{noiset3} & R & 50 & 20,000 & 8 & 25 & 3 & 1 & 1.19 & 0.64 & 0.61 & 0.59 & 0.45 & 0.29 & 0.22 & 3 \\
\texttt{r5} & R & 50 & 20,000 & 8 & 25 & 3 & 1 & 1.17 & 0.71 & 0.72 & 0.45 & 0.42 & 0.31 & 0.25 & 3 \\
\texttt{r8} & R & 50 & 20,000 & 8 & 25 & 3 & 1 & 1.16 & 0.80 & 0.88 & 0.44 & 0.52 & 0.41 & 0.41 & 4 \\
\texttt{tail\_energy0p1} & R & 50 & 20,000 & 8 & 25 & 3 & 1 & 1.19 & 0.73 & 0.67 & 0.57 & 0.52 & 0.32 & 0.23 & 3 \\
\texttt{tail\_energy0p3} & R & 50 & 20,000 & 8 & 25 & 3 & 1 & 1.21 & 0.70 & 0.68 & 0.77 & 0.59 & 0.38 & 0.28 & 3 \\
\texttt{kappa1\_m320000\_n100\_pn1\_s3200} & S & 100 & 320,000 & 1 & 3200 & 1 & 1 & 1.12 & 0.29 & 0.26 & 0.20 & 0.18 & 0.17 & 0.08 & 3 \\
\texttt{kappa1\_m320000\_n100\_pn2\_s3200} & S & 100 & 320,000 & 2 & 3200 & 1 & 1 & 1.10 & 0.17 & 0.15 & 0.19 & 0.18 & 0.14 & 0.05 & 3 \\
\texttt{kappa1\_m5000\_n100\_pn1\_s50} & S & 100 & 5,000 & 1 & 50 & 1 & 1 & 1.11 & 1.21 & 1.28 & 1.42 & 1.12 & 1.43 & 0.66 & 12 \\
\texttt{kappa1\_m5000\_n100\_pn2\_s50} & S & 100 & 5,000 & 2 & 50 & 1 & 1 & 1.11 & 1.04 & 1.19 & 0.64 & 0.81 & 0.99 & 0.37 & 12 \\
\texttt{kappa1\_m80000\_n100\_pn1\_s800} & S & 100 & 80,000 & 1 & 800 & 1 & 1 & 1.12 & 0.58 & 0.54 & 0.32 & 0.27 & 0.36 & 0.15 & 12 \\
\texttt{kappa1\_m80000\_n100\_pn2\_s800} & S & 100 & 80,000 & 2 & 800 & 1 & 1 & 1.10 & 0.41 & 0.33 & 0.22 & 0.21 & 0.19 & 0.11 & 3 \\
\texttt{kappa1\_n100\_pn1\_s200} & S & 100 & 20,000 & 1 & 200 & 1 & 1 & 1.12 & 0.88 & 0.90 & 0.63 & 0.60 & 0.79 & 0.28 & 12 \\
\texttt{kappa1\_n100\_pn2\_s200} & S & 100 & 20,000 & 2 & 200 & 1 & 1 & 1.12 & 0.76 & 0.80 & 0.30 & 0.32 & 0.49 & 0.20 & 3 \\
\bottomrule
\end{tabular*}
\endgroup
\end{table}
\end{landscape}
\RemoveFromHook{shipout/foreground}[tablepages]

\end{document}